\pdfoutput=1
\documentclass{article}

\usepackage{microtype}
\usepackage{graphicx}
\usepackage{subcaption}
\usepackage{booktabs}
\usepackage{array}
\PassOptionsToPackage{hyphens}{url}
\usepackage{hyperref}
\makeatletter
\g@addto@macro{\UrlBreaks}{\UrlOrds}
\makeatother

\usepackage[preprint]{icml2026}
\hypersetup{pdfsubject={Preprint}}

\usepackage{amsmath}
\usepackage{amssymb}
\usepackage{mathtools}
\usepackage{amsthm}
\usepackage[capitalize,noabbrev]{cleveref}

\usepackage{xspace}
\usepackage{multirow}
\usepackage{enumitem}
\usepackage{xcolor}
\usepackage{array}
\usepackage{colortbl}

\definecolor{rowhi}{HTML}{F5EEF8}
\definecolor{rowgray}{HTML}{F8F9F9}

\newcommand{\method}{HY-VLA-Geo\xspace}
\newcommand{\basemodel}{HY-VLA\xspace}

\newcommand{\SEthree}{\mathrm{SE}(3)}
\newcommand{\SOthree}{\mathrm{SO}(3)}
\newcommand{\GLtwo}{\mathrm{GL}_2^+}
\newcommand{\R}{\mathbb{R}}
\newcommand{\E}{\mathbb{E}}
\newcommand{\N}{\mathcal{N}}
\newcommand{\Var}{\mathrm{Var}}
\newcommand{\tr}{\mathrm{tr}}
\newcommand{\PES}{\mathrm{PES}_{30}}
\newcommand{\PESprec}{\mathrm{PES}_{30}^{\mathrm{prec}}}
\newcommand{\zcomp}{z_{\mathrm{comp}}}
\newcommand{\PiGS}{\Pi_{\mathrm{GS}}}
\newcommand{\Stwo}{\mathcal{S}_2}
\newcommand{\Sthree}{\mathcal{S}_3}
\newcommand{\pp}{\ensuremath{\,\mathrm{pp}}}
\newcommand{\up}{$\uparrow$}
\newcommand{\down}{$\downarrow$}

\theoremstyle{plain}
\newtheorem{theorem}{Theorem}[section]
\newtheorem{proposition}[theorem]{Proposition}

\newtheorem{corollary}[theorem]{Corollary}
\theoremstyle{definition}

\theoremstyle{remark}

\AddToHook{env/proposition/begin}{\crefalias{theorem}{proposition}}
\AddToHook{env/lemma/begin}{\crefalias{theorem}{lemma}}
\AddToHook{env/corollary/begin}{\crefalias{theorem}{corollary}}
\AddToHook{env/definition/begin}{\crefalias{theorem}{definition}}
\AddToHook{env/assumption/begin}{\crefalias{theorem}{assumption}}
\AddToHook{env/remark/begin}{\crefalias{theorem}{remark}}

\icmltitlerunning{What Clean Demonstrations Cannot Teach}

\AtBeginDocument{%
  \setlength{\abovedisplayskip}{5.5pt plus 1.5pt minus 2pt}%
  \setlength{\belowdisplayskip}{5.5pt plus 1.5pt minus 2pt}%
  \setlength{\abovedisplayshortskip}{3pt plus 1pt minus 1pt}%
  \setlength{\belowdisplayshortskip}{3pt plus 1pt minus 1pt}%
}

\begin{document}

\twocolumn[
  \icmltitle{What Clean Demonstrations Cannot Teach: Identifiability, Variance,\texorpdfstring{\\}{ }and Contact Stability in Source-Only Bimanual Manipulation}

  \icmlsetsymbol{corr}{*}
  \icmlsetsymbol{lead}{\dag}

  \begin{icmlauthorlist}
    \icmlauthor{Shaokai Wu}{sjtu,trx,lead}
    \icmlauthor{Yong Deng}{trx,corr,lead}
    \icmlauthor{Zeyu Huang}{trx}
    \icmlauthor{Yubo Dong}{trx}
    \icmlauthor{Yue Ding}{sjtu}
    \icmlauthor{He Zhang}{trx,futian}
    \icmlauthor{Hongtao Lu}{sjtu,corr}
  \end{icmlauthorlist}

  \icmlaffiliation{sjtu}{Department of Computer Science and Engineering, Shanghai Jiao Tong University, Shanghai, China}
  \icmlaffiliation{trx}{Tencent Robotics X, Shenzhen, China}
  \icmlaffiliation{futian}{Futian Laboratory, Shenzhen, China}

  \icmlcorrespondingauthor{Yong Deng}{astrodeng@tencent.com}
  \icmlcorrespondingauthor{Hongtao Lu}{htlu@sjtu.edu.cn}

  \icmlkeywords{Vision-Language-Action Models, Bimanual Robotic Manipulation, Source-Only Domain Generalization, Flow Matching, Stereo Vision, Receding-Horizon Control}

  \vskip 0.08in
]

\printAffiliationsAndNotice{\textsuperscript{*}Corresponding authors. \textsuperscript{\dag}Project leaders. Work done during Shaokai Wu's internship at Tencent Robotics X.}

\begin{abstract}
Vision-language-action (VLA) flow policies trained solely on clean white-table demonstrations degrade sharply under unseen textures, coupled lighting, 3D clutter, and shifted support heights. Adapting a chunked flow policy from clean data alone leaves four failure modes unresolved: constant source height and white tabletops yield zero height-sensitivity gradient or local stereo disparity information; regressing altered views onto uncoupled action targets collapses conditional action variance; independent Gaussian draws across overlapping chunks create seam discrepancies while standardized 6D rotation coordinates penalize redundant Gram-Schmidt directions; and persistent tracking bias contributes quadratically to pre-contact error covariance. We present \textbf{HY-VLA-Geo}, a source-only bimanual flow and control framework that keeps the VLM architecture unchanged. \method combines training-only metric 3D losses with minimum-perturbation stereo support-height transport, 10-step Euler trajectory distillation across tabletop appearance and verified 3D clutter, shared-noise cross-chunk alignment, and event-triggered pre-contact horizon switching. On the 50-task RoboTwin 2.0 Clean2Random benchmark ($2{,}500$ shared target states, no target-domain demonstrations), \method raises success from $66.40\%$ for our aligned baseline ($60.40\%$ unaligned) to $79.08\%$ ($+12.68\pp$, cluster 95\% CI $[+9.44, +16.24]\pp$, improving $42/50$ tasks). Evaluated with a physical $\SEthree$ tool-sphere pose metric and shared-state pre-contact replays, the sampled trajectory draw accounts for $43.1\%$ of outcome variance across all $300$ states and $73.6\%$ on history-matched forks.
\end{abstract}

\section{Introduction}
\label{sec:intro}

\begin{figure*}[t]
  \centering
  \includegraphics[width=\textwidth]{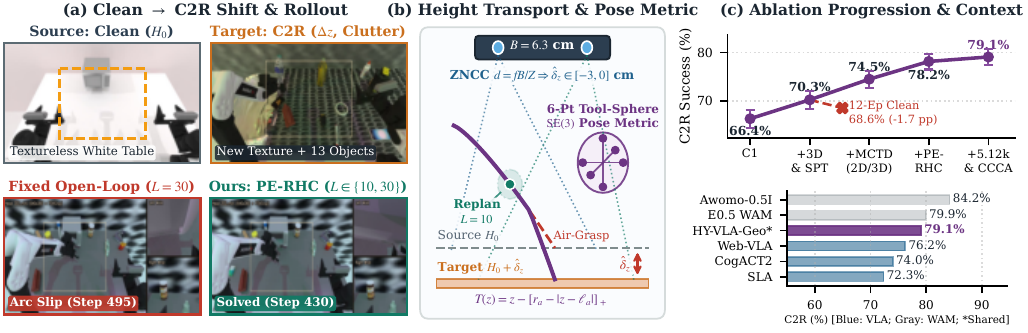}
  \vspace{-0.11in}
  \caption{\textbf{\method under Source-Only Clean2Random Transfer.} \textbf{(a)} Policies train on $2{,}500$ clean white-table trajectories ($H_0=0.740\,\mathrm{m}$, no clutter) and deploy under unseen textures, lighting, 3D clutter, and height shifts $\Delta z \in [-3,0]\,\mathrm{cm}$; on an illustrative rollout (\texttt{open\_microwave}), fixed $L=30$ chunks slip off the handle whereas pre-contact horizon switching ($L=10$) maintains alignment. \textbf{(b)} Epipolar ZNCC estimates $\hat{\delta}_z$ for minimum-perturbation contact transport $T(z)$, evaluated under a 6-point tool-sphere $\SEthree$ metric. \textbf{(c)} Progression on $2{,}500$ shared states (95\% Wilson CIs) alongside published C2R systems (\Cref{tab:leaderboard}).}
  \vspace{-0.15in}
  \label{fig:teaser}
\end{figure*}

Deploying bimanual manipulation policies in new workspaces requires distinguishing scene changes that should leave an intended motion unchanged, such as a new tablecloth or background distractors, from geometric shifts that move the point of contact~\cite{brohan2023rt2,o2024openx,black2024pi0,intelligence2025pi05}. The RoboTwin 2.0 \emph{Clean2Random} (C2R) benchmark~\cite{mu2024robotwin1,chen2025robotwin2} tests this distinction across 50 dual-arm tasks: policies train on 50 clean demonstrations per task ($2{,}500$ trajectories on a white table at fixed height $H_0$) and deploy without target demonstrations under unseen textures, coupled lighting, up to 13 3D distractors, and table-height shifts $\Delta z \in [-3,0]\,\mathrm{cm}$ (\Cref{fig:teaser}a). Under this shift, our $4.53\mathrm{B}$ 2D-pretrained flow VLA backbone~\cite{hy2026embodied05,zhang2026hyvla05} scores $60.40\%$ on C2R ($66.40\%$ for our aligned baseline C1); our adapted policy (C11, $79.08\%$ on C2R) reaches $89.14\%$ ($312/350$) on clean source scenes.

Recent systems narrow this gap via large external priors or generative world models, including continual 3D alignment in SLA~\cite{li2026sla}, camera-space ImageAct supervision in CogACT2~\cite{liang2026cogact2}, $85{,}000\,\mathrm{h}$ of Internet video in Web-VLA~\cite{jiang2026webvla}, and World-Action Models (WAMs) pretrained on $8{,}000\text{--}500{,}000\,\mathrm{h}$ of video~\cite{awomo2026awomo05,you2026kairos,robotwin2026leaderboard}. Without target-domain priors, scaling clean training backfires: $+20\%$ clean fine-tuning reduces C2R success by $1.68\pp$ (\Cref{fig:teaser}c), consistent with shortcut memorization of fixed elevation and white backgrounds~\cite{geirhos2020shortcut}, while multi-frame video WAMs without cross-view augmentation remain vulnerable to clutter hallucinations~\cite{wang2026openwam,awomo2026awomo05}.

Why do clean demonstrations alone leave a $4.53\mathrm{B}$ flow policy vulnerable to scene shift? Standard coordinate flow matching minimizes standardized action MSE without constraining how trajectories respond to appearance changes, height shifts, or approaching contact:
\begin{enumerate}[leftmargin=1.35em,itemsep=0.4pt,topsep=1pt]
  \item \textbf{Unidentifiable Support Height and White-Table Disparity:} With $\Delta z \equiv 0$ in clean data, the training loss carries zero gradient with respect to vertical shift sensitivity, while uniform white albedo ($\partial_u R \equiv 0$) zeroes local stereo disparity Fisher information (\Cref{prop:identifiability}).
  \item \textbf{Variance Collapse under Uncoupled-Target Regression:} Regressing altered views onto uncoupled action targets drives conditional flow covariance $\tr(W\Sigma_F)$ toward zero (\Cref{prop:varcollapse}).
  \item \textbf{Rotation Redundancy in Standardized Coordinates:} Coordinate $z$-scores weight \texttt{rot6d} anisotropically and penalize the 3D Gram-Schmidt null space $\ker D\PiGS$, where decoded $\SOthree$ pose is invariant (\Cref{prop:quotient}).
  \item \textbf{Open-Loop Contact Drift vs.\ Early Interruption:} Fixed $L=30$ chunks accumulate $O(L^2)$ bias-driven error covariance before contact (\Cref{prop:sde}), whereas uniformly short horizons can interrupt imminent grasps (\Cref{sec:method_perhc}).
\end{enumerate}

We address these failure modes with \textbf{HY-VLA-Geo}, a source-only framework for geometry-consistent flow learning and closed-loop execution (\Cref{fig:teaser}b, \Cref{tab:operators}). Keeping the deployed VLM architecture unchanged, \method combines: (i) training-only metric 3D objectives discarded at inference, paired at test time with filtered epipolar stereo, cross-attention contact pooling, and Support-Plane Transport (SPT, \Cref{thm:spt}); (ii) 10-step Euler Multi-View Counterfactual Trajectory Distillation (MCTD) across tabletop reflectance ($\Stwo$) and visibility-verified 3D clutter ($\Sthree$); (iii) marginal-preserving $\SOthree$ Shared-Noise Cross-Chunk Alignment (CCCA); and (iv) training-free Pre-Event Receding-Horizon Control (PE-RHC). Evaluating $31$ policy variants ($77{,}500$ episodes) on $2{,}500$ shared target states, our contributions are:
\begin{itemize}[leftmargin=1.3em,itemsep=0.4pt,topsep=1pt]
  \item \textbf{Identifiability, Variance, and Pose-Metric Analysis:} We formulate a 6-point tool-sphere $\SEthree$ metric and proper Energy Score, characterizing \texttt{rot6d} null-space distortion, constant-height and white-table non-identifiability, and uncoupled counterfactual variance collapse.
  \item \textbf{Source-Only Flow Adaptation and Pre-Contact Control:} We derive unique minimum-perturbation contact transport under a $1$-Lipschitz displacement constraint (\Cref{thm:spt}), multi-view Euler path distillation across 2D/3D augmentations, shared-noise chunk alignment, and event-triggered horizon switching.
  \item \textbf{Controlled Clean2Random Study and Variance Diagnosis:} \method lifts C2R success from $66.40\%$ to $79.08\%$ ($+12.68\pp$, CI $[+9.44, +16.24]\pp$), separates gains across task families, and finds that single-draw sampling accounts for $73.6\%$ of outcome variance on history-matched pre-contact forks ($43.1\%$ overall).
\end{itemize}

\section{Related Work}
\label{sec:related}

\begin{table*}[t]
  \centering
  \caption{\textbf{Source-Only Limitations and Corresponding Mechanisms in \method.} Proofs are given in \Cref{app:proofs}.}
  \label{tab:operators}
  \vspace{0.02in}
  \scriptsize
  \setlength{\tabcolsep}{4.5pt}
  \renewcommand{\arraystretch}{1.12}
  \begin{tabular*}{\textwidth}{@{\extracolsep{\fill}}>{\raggedright\arraybackslash}p{0.165\textwidth}>{\raggedright\arraybackslash}p{0.245\textwidth}>{\raggedright\arraybackslash}p{0.275\textwidth}>{\raggedright\arraybackslash}p{0.255\textwidth}@{}}
    \toprule
    \textbf{Scene / Execution Shift} & \textbf{Source-Only Limitation} & \textbf{Mechanism in \method} & \textbf{Property \& Inference Cost} \\
    \midrule
    Support height $\delta_z$ & $\nabla_\psi\mathcal{L}_{\mathrm{clean}}\equiv 0$; white table $\mathcal{I}_d=0$ & Training-only 3D losses + stereo SPT & Pointwise minimal $1$-Lipschitz displacement (\Cref{thm:spt}); $<5\,\mathrm{ms}$ \\
    Appearance \& 3D clutter & Uncoupled target regression collapses $\tr(W\Sigma_F)$ & 10-step Euler MCTD over $\Stwo$ + verified $\Sthree$ & Gronwall rollout bound (\Cref{prop:varcollapse}); no inference cost \\
    Overlapping chunks ($t, t+\Delta$) & Independent body-frame noise across seams & Block-$\SOthree$ shared-noise alignment (CCCA) & Preserves $\N(0,I)$ marginals; no extra student pass \\
    Pre-contact execution & $O(L^2)$ bias error variance vs.\ grasp interruption & Event-triggered horizon switching (PE-RHC) & Cuts modeled $\sigma_b^2 L^2$ term $9\times$ (\Cref{prop:sde}); $1.008\times$ steps \\
    \bottomrule
  \end{tabular*}
  \vspace{-0.06in}
\end{table*}

\textbf{VLAs and World-Action Models under Domain Shift.}
Autoregressive and flow VLAs map multi-view RGB and language directly to action chunks~\cite{brohan2022rt1,brohan2023rt2,zhao2023act,chi2023diffusion,team2024octo,kim2024openvla,liu2024rdt1b,black2024pi0,pertsch2025fast,bjorck2025gr00t,hy2026embodied05,zhang2026hyvla05}. Broad robot corpora~\cite{o2024openx,khazatsky2024droid} and Internet video~\cite{jiang2026webvla,liang2026cogact2} expand visual priors, yet single-scene fine-tuning still memorizes background shortcuts~\cite{geirhos2020shortcut,zhao2026sgcr}. World-Action Models (WAMs) predict future visual or geometric states~\cite{hafner2024dreamerv3,wang2026openwam,ma2026humanwam,zou2026picawam,you2026kairos,mu2026vta}; on C2R, Awomo-0.5 scores $84.2\%$ with 1-step image prediction vs.\ $64.8\%$ with multi-frame video~\cite{awomo2026awomo05,wang2026openwam}, while 3D WAMs like E0.5~\cite{lai2026e05} train separate 3D world-model backbones. \method uses a single visual-prefix pass per query without online video generation or goal synthesis~\cite{ma2026humanwam,mu2026vta}.

\textbf{Stereo Geometry, 3D Priors, and Rotation Parameterizations.}
Explicit 3D policies consume point clouds or voxels~\cite{shridhar2023peract,goyal2024rvt2,ke2024diffuseractor,ze2024dp3,qu2025spatialvla}, whereas SLA~\cite{li2026sla} aligns VLA features to 3D teachers~\cite{yin2023metric3d,yang2024depthanythingv2,wang2025vggt}. Without simulator depth~\cite{robotwin2026leaderboard}, feeding test-time learned depth~\cite{lipson2021raftstereo,wen2025foundationstereo} into ViT tokens can perturb visual activations under clutter, whereas classic epipolar stereo~\cite{kanade1994stereo,scharstein2002taxonomy,hartley2004multiple,hirschmuller2008sgm} relies directly on surface texture, unobservable on white clean tables yet informative on textured target tables. While $\SEthree$-equivariant policies~\cite{cohen2016group,thomas2018tensor,fuchs2020se3transformers,simeonov2022ndf,wang2024equivariantdp,yang2024equibot} redesign network architectures, VLAs regress 6D Gram-Schmidt rotations~\cite{zhou2019continuity}. We keep the VLM intact via training-only 3D losses, cross-attention stereo pooling, minimum-perturbation height transport, and \texttt{rot6d} pose analysis.

\textbf{Trajectory Distillation, Proper Scoring, and Execution Horizons.}
Flow matching and stochastic interpolants~\cite{ho2020ddpm,song2021scoresde,lipman2023flow,liu2023rectified,albergo2023stochastic,tong2024otcfm} regress single-step noisy velocities, whereas trajectory distillation~\cite{salimans2022progressive,song2023consistency} matches integrated ODE paths. Beyond standard domain randomization~\cite{tobin2017domain,peng2018sim2real} or 2D recomposition~\cite{zhao2026sgcr}, we characterize single-step counterfactual variance collapse and match 10-step clean-teacher Euler paths across verified multi-view 2D/3D augmentations, evaluated with proper Energy Scores~\cite{gneiting2007strictly}. At execution, receding-horizon and event-triggered control~\cite{mayne2000constrained,chaumette2006visual,tabuada2007event} balance query cost against drift; unlike WM-Horizon~\cite{shao2026wmhorizon}, which uses imagined-video attention, we adapt chunk horizons from predicted pre-contact events and analyze shared-KV $\SEthree$ medoids~\cite{kaufman1990finding}.

\section{Method}
\label{sec:method}

\begin{figure*}[t]
  \centering
  \includegraphics[width=\textwidth]{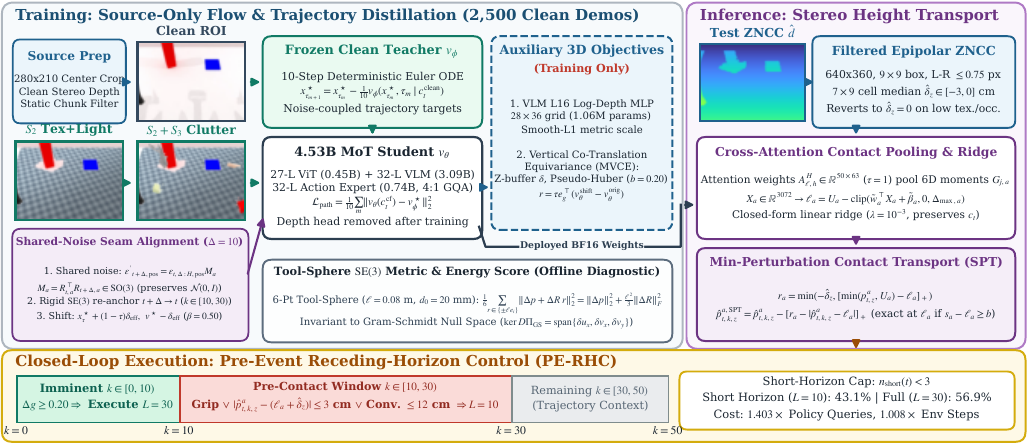}
  \vspace{-0.06in}
  \caption{\textbf{Training and Inference Architecture of \method.} \emph{Training (left):} On $2{,}500$ clean demonstrations, an auxiliary Layer-16 log-depth head (removed after training) and vertical equivariance loss shape VLM features, while frozen clean teacher $v_\phi$ supervises 10-step Euler paths across tabletop reflectance ($\Stwo$) and verified 3D clutter ($\Sthree$) with shared-noise alignment ($\Delta=10$). \emph{Inference (right):} Filtered epipolar ZNCC estimates $\hat{\delta}_z$, cross-attention pooling predicts contact height $\ell_a$ for Support-Plane Transport (SPT), and PE-RHC switches between $L=30$ execution and $L=10$ pre-contact replanning.}
  \vspace{-0.15in}
  \label{fig:pipeline}
\end{figure*}

\method adapts how a chunked flow policy is trained on clean demonstrations and how its decoded $\SEthree$ trajectories are adjusted and executed at deployment (\Cref{fig:pipeline,tab:operators}; notation in \Cref{app:notation}, proofs in \Cref{app:proofs}).

\subsection{Tool-Sphere \texorpdfstring{$\SEthree$}{SE(3)} Pose Metric and Source Identifiability}
\label{sec:method_quotient}

\textbf{Observations and Action Representation.}
At query $t$, the policy observes four RGB views $\mathcal{I}_t = \{I_t^{\mathrm{head},L}, I_t^{\mathrm{head},R}, I_t^{\mathrm{wrist},L}, I_t^{\mathrm{wrist},R}\}$, language instruction $\mathcal{L}$, and $16$-D proprioception $s_t^{\mathrm{obs}} \in \R^{16}$ (per arm $a \in \{L,R\}$: aligned position $p_t^a \in \R^3$, quaternion $q_t^a \in \mathbb{S}^3$, gripper $g_t^a \in [0,1]$). Mapping $q_t^a \mapsto R_t^a \in \SOthree$ forms $s_t \in \R^{20}$ via the first two rows of $R_t^a$ (\texttt{rot6d})~\cite{zhou2019continuity}. Over horizon $H=50$, body-relative actions $a_{t,k}^a = (\Delta p_{t,k}^a, r_{t,k}^a, g_{t,k}^a) \in \R^3 \times \R^6 \times [0,1]$ ($a_{t,k} \in \R^{20}$, padded to $32$) decode to aligned end-effector poses $T_{t,k}^a = (p_{t,k}^a, R_{t,k}^a) \in \SEthree$:
\begin{equation}
  p_{t,k}^a = p_t^a + R_t^a \Delta p_{t,k}^a, \qquad R_{t,k}^a = R_t^a \PiGS(r_{t,k}^a),
  \label{eq:se3_decode}
\end{equation}
where $\PiGS(u,v) = [e_1^\top;\, e_2^\top;\, (e_1 \times e_2)^\top] \in \SOthree$, $e_1 = u/\|u\|_2$, and $e_2 = (v - (e_1^\top v)e_1)/\|v - (e_1^\top v)e_1\|_2$. Flow matching~\cite{lipman2023flow,black2024pi0} standardizes $z_{t,k} = (a_{t,k} - \mu_k) \oslash \sigma_k$ from clean statistics $(\mu_k,\sigma_k)$, draws $x_1 \sim \N(0, I_{H\times 32})$, and integrates $v_\theta(x_\tau, \tau \mid c_t, s_t)$ from $\tau=1 \to 0$ in $M=10$ Euler steps ($\tau_m = 1 - m/M$, $h = 1/M$, $m = 0,\dots,M-1$):
\begin{equation}
  x_{\tau_{m+1}} = x_{\tau_m} - h\,v_\theta(x_{\tau_m}, \tau_m \mid c_t, s_t),
  \label{eq:euler_ode}
\end{equation}
conditioned on VLM prefix KV-cache $c_t$ encoded from $I_t^{\mathrm{head},L}$, $I_t^{\mathrm{wrist},L}$, $I_t^{\mathrm{wrist},R}$, and $\mathcal{L}$.

\begin{proposition}[Tool-Sphere $\SEthree$ Pose Metric \& Gram-Schmidt Null Space]
\label{prop:quotient}
Let $\mathcal{R}_\ell = \{\pm \ell e_i\}_{i=1}^3 \subset \R^3$ be six gripper-fixed reference points ($\ell = 0.08\,\mathrm{m}$) on each arm.
(i) For $T=(p,R), T'=(p',R') \in \SEthree$ ($\Delta p = p-p'$, $\Delta R = R-R'$, geodesic angle $\theta$), mean squared point displacement obeys:
\begin{equation}
  d_{\ell}^2(T,T') \triangleq \tfrac{1}{6}\!\sum_{r \in \mathcal{R}_\ell}\!\|\Delta p + \Delta R\,r\|_2^2 = \|\Delta p\|_2^2 + \tfrac{\ell^2}{3}\|\Delta R\|_F^2,
  \label{eq:toolsphere}
\end{equation}
with $\|\Delta R\|_F = 2\sqrt{2}\sin(\theta/2)$ ($1^\circ \equiv 1.14\,\mathrm{mm}$). Averaging $d_\ell^2 + \ell_g^2(g - g')^2$ ($\ell_g = 0.04\,\mathrm{m}$) over arms $a\in\{L,R\}$ with positive step weights $\omega_k$ on evaluated steps ($\sum_k\omega_k = 1$) and normalizing by $d_0 = 0.02\,\mathrm{m}$ yields a Euclidean pose metric $D_{\mathcal{P},K}(\hat{A}, A)$ (injective on positively weighted steps) whose two-sample Energy Score~\cite{gneiting2007strictly}
\begin{equation}
  \mathcal{L}_{\mathrm{PES}} = \frac{1}{2}\sum_{j=1}^2 D_{\mathcal{P},K}(\hat{A}^{(j)}, A) - \frac{1}{2}D_{\mathcal{P},K}(\hat{A}^{(1)}, \hat{A}^{(2)})
  \label{eq:energy_score}
\end{equation}
is strictly proper for finite-first-moment distributions on the evaluated pose sequence.
(ii) Conversely, $\PiGS(cu, dv+eu) = \PiGS(u,v)$ for $c,d>0, e\in\R$, inducing a 3D null space $\ker D\PiGS(e_1,e_2) = \mathrm{span}\{\delta u_x, \delta v_x, \delta v_y\}$. Coordinate MSE $\|z - \hat{z}\|_2^2$ weights channels anisotropically by $\sigma_{k,i}^{-2}$ ($184.4\times$ rotation stiffness ratio at $k=2$) and penalizes $\ker D\PiGS$ despite zero $\SOthree$ motion.
\end{proposition}

\begin{proposition}[Constant-Height Non-Identifiability \& Stereo Disparity Information]
\label{prop:identifiability}
(i) When clean demonstrations satisfy $\delta_z \equiv 0$, any family $f_\psi(\mathcal{O}, \delta_z) = f_0(\mathcal{O}) + \delta_z\psi(\mathcal{O})$ obeys $\mathcal{L}_{\mathrm{clean}}(f_\psi) \equiv \mathcal{L}_{\mathrm{clean}}(f_0)$ and $\nabla_\psi \mathcal{L}_{\mathrm{clean}} \equiv 0$.
(ii) Under rectified stereo $L_i(u) = \alpha_i R(u - s_i d) + \beta_i + \epsilon_i$ ($s_L=0, s_R=1$, $\epsilon_i \sim \N(0,\sigma^2 I)$) with affine intensity nuisance $(\alpha_i,\beta_i)$ and local reference profile $R$, profiled disparity Fisher information is:
\begin{equation}
  \mathcal{I}_d = \frac{\alpha_R^2}{\sigma^2}\bigl\|P_{\mathrm{span}\{\mathbf{1}, R\}^\perp} \partial_u R\bigr\|_2^2.
  \label{eq:fisher_stereo}
\end{equation}
On featureless white tables, $\partial_u R \equiv 0 \implies \mathcal{I}_d = 0$, whereas textured target tables with $\partial_u R \notin \mathrm{span}\{\mathbf{1}, R\}$ yield $\mathcal{I}_d > 0$ at test time.
\end{proposition}

\subsection{Auxiliary Metric 3D Supervision and Support-Plane Transport}
\label{sec:method_spt}

\begin{table*}[t]
  \centering
  \caption{\textbf{Comparison on the 50-Task RoboTwin 2.0 Clean2Random Benchmark.} \emph{Top:} Published systems under original online protocols ($50\times 100$ rollouts except \basemodel Base at $50\times 50$; `\texttt{*}' marks simulator depth or external agent/goal APIs; 20-entry survey in \Cref{app:external_survey,tab:full_external_survey}). \emph{Bottom:} Controlled progression from identical $4.53\mathrm{B}$ 2D initialization on $2{,}500$ shared target states (ZED\_mini stereo + dual wrist RGB, no privileged depth; $2{,}000$-split out-of-sample CV averages $78.21\% \pm 0.82\%$, \Cref{sec:exp_diagnostics}).}
  \label{tab:leaderboard}
  \vspace{0.02in}
  \scriptsize
  \setlength{\tabcolsep}{2.6pt}
  \renewcommand{\arraystretch}{1.04}
  \begin{tabular*}{\textwidth}{@{\extracolsep{\fill}}>{\raggedright\arraybackslash}p{0.185\textwidth}>{\raggedright\arraybackslash}p{0.125\textwidth}>{\raggedright\arraybackslash}p{0.238\textwidth}>{\raggedright\arraybackslash}p{0.218\textwidth}cc@{}}
    \toprule
    \textbf{Method} & \textbf{Approach} & \textbf{External Pretraining / Priors} & \textbf{Sensors \& Evaluation Protocol} & \textbf{C2R (\%)\,\up} & \textbf{Cluster 95\% CI} \\
    \midrule
    \multicolumn{6}{@{}l}{\textit{Published Systems under Original Protocols ($50\times 100$ online rollouts except Base; diverse priors \& sensors, \Cref{tab:full_external_survey})}} \\
    Kairos 3.2 + Agent*~\cite{you2026kairos} & WAM + Agent* & 200,000\,h ego video + task tree & RGB + WM/agent*, online & 89.90 & --- \\
    Open-HumanWAM*~\cite{ma2026humanwam} & Visual-Goal WAM* & 50,000\,h ego human + robot data & RGB + goal API* (68.88 Vanilla) & 84.60 & --- \\
    Awomo-0.5I~\cite{awomo2026awomo05} & Image WAM & $>$36,000\,h multimodal ($L=16$) & RGB, 1-step img (64.8 video 0.5V) & 84.20 & --- \\
    E0.5~\cite{lai2026e05} & Native 3D WAM & 3D foundation + future geometry & RGB, online rollouts & 79.90 & --- \\
    Web-VLA~\cite{jiang2026webvla} & Direct VLA & 85,000\,h Internet video + RSI & Mono-head + 2-wrist RGB, online & 76.22 & --- \\
    PrismWAM*~\cite{robotwin2026leaderboard} & Depth WAM* & 3D point-cloud world model & \textbf{GT Depth*}, online (53.2 RGB) & 75.50 & --- \\
    CogACT2 (2.4B)~\cite{liang2026cogact2} & Direct VLA & Camera-space robot + ImageAct & Multi-view RGB, online rollouts & 74.00 & --- \\
    SLA~\cite{li2026sla} & Direct VLA & $\pi_{0.5}$ + continual 3D spatial align. & Mono-head + 2-wrist RGB, online & 72.34 & --- \\
    \basemodel Base~\cite{zhang2026hyvla05} & Direct VLA & 4.53B 200k-step 2D robot pretrain & Mono D435 ($L=30$), $50\times 50$ online & 60.40 & --- \\
    \midrule
    \multicolumn{6}{@{}l}{\textit{Controlled Progression on Shared Target States ($50\times 50 = 2{,}500$ episodes; identical 4.53B 2D-pretrained initialization)}} \\
    C1: Aligned Monocular Base & Direct VLA & + ROI crop, static filter, state LR & ZED-L + 2-wrist ($L=30$, no SPT) & 66.40 & $[60.16, 72.36]$ \\
    C4: + Auxiliary 3D \& Stereo SPT & Direct VLA & + Training-only 3D + test SPT & Stereo ZED + 2-wrist ($L=30$) & 70.28 & $[64.36, 76.04]$ \\
    C7: + $\Stwo+\Sthree$ Euler MCTD & Direct VLA & + Multi-view 2D/3D path distill. & Stereo ZED + 2-wrist ($L=30$) & 74.52 & $[69.36, 79.44]$ \\
    C9: + PE-RHC (Same Weights) & VLA + Replanning & No retraining on C7 weights & Stereo ZED + 2-wrist ($L\in\{10,30\}$) & 78.16 & $[73.04, 82.96]$ \\
    \rowcolor{rowhi} \textbf{C11: \method (Full)} & \textbf{VLA + Replanning} & \textbf{+ 5.12k MCTD, self-distill.\ \& CCCA} & \textbf{Stereo ZED + 2-wrist ($L\in\{10,30\}$)} & \textbf{79.08} & $\mathbf{[74.48, 83.44]}$ \\
    \bottomrule
  \end{tabular*}
  \vspace{-0.13in}
\end{table*}

\textbf{Input Alignment and Training-Only 3D Objectives.}
To reduce background shortcuts and proprioceptive height memorization in our aligned baseline, we center-crop overhead views ($280\times 210$), filter stationary chunks, and damp the proprioceptive projection LR by $100\times$ (\Cref{tab:hyperparams}, Muon~\cite{jordan2024muon}). To build metric 3D sensitivity without feeding test-time depth into ViT tokens (\Cref{prop:app_gqa}), we add two \emph{training-only} losses: (1) a residual MLP at VLM Layer~16 regressing $28\times 36$ log-depth maps from clean-stereo pseudo-depth~\cite{wen2025foundationstereo}; and (2) \emph{Metric Vertical Co-Translation Equivariance} (MVCE), which Z-buffer reprojects overhead views under synthetic vertical shifts $\delta$, shifts $s_t^\delta$, and penalizes the shared-$(\varepsilon,\tau)$ vertical velocity residual $r_{t,k}^a = \tau e_{\mathrm{grav},t,k}^{a\top}(v_{\theta,k}^{a,\mathrm{pos}}(c_t^\delta, s_t^\delta) - v_{\theta,k}^{a,\mathrm{pos}}(c_t, s_t))$ via a pseudo-Huber loss ($b = 0.20$)~\cite{huber1964robust}:
\begin{equation}
  \mathcal{L}_{\mathrm{MVCE}} = \E\Biggl[\frac{1}{|\mathcal{M}|}\sum_{k,a \in \mathcal{M}} \frac{2\,(r_{t,k}^a)^2}{\sqrt{1 + (r_{t,k}^a / b)^2} + 1}\Biggr],
  \label{eq:mvce}
\end{equation}
removing the depth head after training ($0\,\mathrm{ms}$ test cost).

\textbf{Stereo Height Estimation and Cross-Attention Contact Pooling.}
Uniformly shifting a trajectory by $\hat{\delta}_z$ violates the current pose $p_{t,z}^a$ and distorts high-altitude motion; we therefore estimate both $\hat{\delta}_z$ and each arm's intended contact height $\ell_a$. First, $9\times 9$ epipolar ZNCC over $d \in \{0,\dots,64\}$ on $640\times 360$ stereo pairs applies parabolic subpixel refinement and five consistency checks on intensity spread, correlation, margin, curvature, and left-right agreement (\Cref{tab:hyperparams}). The median offset across a $7\times 9$ grid gives $\hat{\delta}_z \in [-0.030, 0]\,\mathrm{m}$ ($\hat{\delta}_z = 0$ if $<18$ cells form a $\pm 6\,\mathrm{mm}$ consensus). Second, foreground stereo points above $\hat{H} = H_0 + \hat{\delta}_z + 6\,\mathrm{mm}$ form 6D moments $G_{j,a} \in \R^6$ per cell. Rather than injecting 3D residuals into visual tokens, whose 4:1 GQA value projection has a $\ge 75\%$ null space ($1{,}536/2{,}048$) while key shifts alter attention (\Cref{prop:app_gqa}), we pool $G_{j,a}$ via the Action Expert's $\tau=1$ overhead cross-attention weights $A_{\ell,h}^H \in \R^{50\times 63}$ across 32 layers and 16 heads ($F_{a,\ell,h} = \frac{1}{50}\sum_{k,j} A_{\ell,h,k,j}^H G_{j,a}$, stacked into $X_a \in \R^{3072}$). A linear ridge regressor ($\lambda = 10^{-3}$, fitted once on clean demos) predicts $\ell_a = U_a - \mathrm{clip}(\tilde{w}_a^\top X_a + \tilde{\beta}_a, 0, \Delta_{\max,a})$ without altering $c_t$, where upper bound $U_a = 1.496\,\mathrm{m}$ and $\Delta_{\max,a} \approx 0.722\,\mathrm{m}$ bounds downward offset to the clean contact range.

\begin{theorem}[Minimum-Perturbation Support-Plane Transport]
\label{thm:spt}
Let $b = -\hat{\delta}_z \in [0, 0.030]\,\mathrm{m}$, $s_a = \min(p_{t,z}^a, U_a)$, and $r_a = \min(b, [s_a - \ell_a]_+)$. Among all displacement profiles $c: \R \to [0, r_a]$ satisfying $c(s_a) = 0$, $c(\ell_a) = r_a$, and $|c(z) - c(z')| \le |z - z'|$, the tent profile
\begin{equation}
  c_a^\star(z) = \bigl[r_a - |z - \ell_a|\bigr]_+, \quad T_a^{\mathrm{SPT}}(z) \triangleq z - c_a^\star(z)
  \label{eq:spt_tent}
\end{equation}
is the \emph{unique pointwise minimal-perturbation displacement} ($c_a^\star(z) \le c(z)\ \forall z$). When $s_a - \ell_a \ge b$, $T_a^{\mathrm{SPT}}$ satisfies: (1) exact contact shift $T_a^{\mathrm{SPT}}(\ell_a) = \ell_a + \hat{\delta}_z$; (2) current-height invariance $T_a^{\mathrm{SPT}}(p_{t,z}^a) = p_{t,z}^a$; (3) far-field identity for $|z - \ell_a| \ge r_a$; (4) monotonicity $(T_a^{\mathrm{SPT}})' \in \{0,1,2\}$ a.e.; and (5) at true contact height $L_a$, $|T_a^{\mathrm{SPT}}(L_a) - (L_a + \hat{\delta}_z)| \le \min(b, |\ell_a - L_a|)$ ($C^1$ Hermite relaxation in \Cref{cor:hermite}).
\end{theorem}

\begin{table*}[t]
  \centering
  \caption{\textbf{Controlled Ablation Study on 2,500 Shared Target States ($N=2{,}500$).} Solved episodes, success rate, paired gain $\Delta$ over \textbf{Ref.}, 50-task cluster 95\% CI, discordant wins/losses ($b/c$), exact McNemar $p$, 12-test Holm $p_{\mathrm{Holm}}$, and task W/L/T ($p_{\mathrm{sign}}$). $^\star$Rows whose direct initialization checkpoint is omitted from this summary (e.g., 10.24k $\Stwo$ at $71.68\%$ before $\Sthree$, full-horizon CCCA at $78.52\%$ before C12p); all $31$ variants are listed in \Cref{tab:all31_registry}.}
  \label{tab:ablation_lineage}
  \vspace{0.02in}
  \scriptsize
  \setlength{\tabcolsep}{0.6pt}
  \renewcommand{\arraystretch}{1.01}
  \begin{tabular*}{\textwidth}{@{\extracolsep{\fill}}l>{\raggedright\arraybackslash}p{0.244\textwidth}ccccccccc@{}}
    \toprule
    \textbf{ID} & \textbf{Variant / Modification over Reference} & \textbf{Ref.} & \textbf{Solved} & \textbf{SR (\%)} & \textbf{$\Delta$ (pp)} & \textbf{Cluster CI} & \textbf{$b / c$} & \textbf{McN.\ $p$} & \textbf{$p_{\mathrm{Holm}}$} & \textbf{W/L/T ($p_{\mathrm{sign}}$)} \\
    \midrule
    C1 & Aligned Monocular Base ($L=30$, no SPT) & --- & 1660 & 66.40 & --- & --- & --- & --- & --- & --- \\
    C2 & + Aux.\ VLM-L16 Log-Depth MLP & C1 & 1681 & 67.24 & $+0.84$ & $[-0.84, +2.52]$ & 222/201 & $0.331$ & $0.567$ & 26/19/5 ($0.371$) \\
    C2s & + Test-Time Stereo SPT (C2 weights) & C2 & 1728 & 69.12 & $+1.88$ & $[-0.04, +3.68]$ & 184/137 & $0.0101$ & $0.0507$ & 27/14/9 ($0.060$) \\
    C3 & + Aux.\ Vertical Equivariance (mono) & C2 & 1722 & 68.88 & $+1.64$ & $[-0.04, +3.36]$ & 234/193 & $0.0528$ & --- & 25/14/11 ($0.108$) \\
    C4 & + Test-Time Stereo SPT (C3 weights) & C3 & 1757 & 70.28 & $+1.40$ & $[-0.08, +2.92]$ & 160/125 & $0.0438$ & $0.157$ & 22/14/14 ($0.243$) \\
    \textit{C4 vs.\ C1} & \textit{Combined Aux.\ 3D Losses + SPT} & \textit{C1} & \textit{1757} & \textit{70.28} & $\mathbf{+3.88}$ & $\mathbf{[+1.84, +5.96]}$ & \textit{277/180} & $\mathbf{6.6\times 10^{-6}}$ & $\mathbf{5.9\times 10^{-5}}$ & \textbf{35/11/4 ($\mathbf{5\!\times\! 10^{-4}}$)} \\
    \midrule
    C5 & $+20\%$ Clean Fine-Tuning (12 Epochs) & C4 & 1715 & 68.60 & $-1.68$ & $[-3.40, -0.04]$ & 177/219 & $0.0392$ & $0.157$ & 19/23/8 ($0.644$) \\
    C6$^\star$ & + Multi-View $\Stwo$ Euler MCTD (5.12k) & C5 & 1793 & 71.72 & $+3.12$ & $[+1.00, +5.28]$ & 252/174 & $1.8\times 10^{-4}$ & $0.0013$ & 29/17/4 ($0.104$) \\
    C7$^\star$ & + Verified $\Sthree$ 3D Clutter MCTD (2.56k) & C6 & 1863 & 74.52 & $+2.80$ & $[+0.52, +5.32]$ & 250/180 & $8.6\times 10^{-4}$ & $0.0051$ & 26/14/10 ($0.081$) \\
    \textit{C7 vs.\ C4} & \textit{Net Multi-View $\Stwo+\Sthree$ MCTD over C4} & \textit{C4} & \textit{1863} & \textit{74.52} & $\mathbf{+4.24}$ & $\mathbf{[+1.88, +6.84]}$ & \textit{290/184} & $\mathbf{1.3\times 10^{-6}}$ & $\mathbf{1.4\times 10^{-5}}$ & \textbf{31/11/8 ($\mathbf{0.0029}$)} \\
    \midrule
    C8 & + PE-RHC Horizon (C6 weights) & C6 & 1904 & 76.16 & $+4.44$ & $[+1.92, +7.08]$ & 279/168 & $1.7\times 10^{-7}$ & $2.0\times 10^{-6}$ & 31/14/5 ($0.016$) \\
    C9 & + PE-RHC Horizon (C7 weights) & C7 & 1954 & 78.16 & $+3.64$ & $[+1.32, +6.00]$ & 292/201 & $4.8\times 10^{-5}$ & $3.9\times 10^{-4}$ & 34/13/3 ($0.0031$) \\
    C10 & + 5.12k $\Stwo+\Sthree$ ($74.44\%$) + PE-RHC & C10\textsubscript{OL} & 1965 & 78.60 & $+4.16$ & $[+1.48, +6.88]$ & 292/188 & $2.4\times 10^{-6}$ & $2.4\times 10^{-5}$ & 31/12/7 ($0.0054$) \\
    C10g & Self-Distilled $\Stwo+\Sthree$ + PE-RHC & C10 & 1957 & 78.28 & $-0.32$ & $[-1.48, +0.84]$ & 143/151 & $0.683$ & --- & 14/18/18 ($0.597$) \\
    \rowcolor{rowhi} \textbf{C11} & \textbf{+ $\SOthree$ Shared-Noise CCCA ($\beta\!=\!0.5$)} & \textbf{C10g} & \textbf{1977} & \textbf{79.08} & $\mathbf{+0.80}$ & $[-0.48, +2.12]$ & 167/147 & $0.284$ & $0.567$ & 18/18/14 ($1.000$) \\
    C12p$^\star$ & + 150-Step Pose Energy Distill.\ ($K\!=\!1$) & C11 & 1953 & 78.12 & $-0.96$ & $[-2.24, +0.24]$ & 141/165 & $0.188$ & --- & 19/22/9 ($0.755$) \\
    \midrule
    \rowcolor{rowhi} \textbf{Net} & \textbf{Full \method (C11) vs.\ Aligned C1} & \textbf{C1} & \textbf{1977} & \textbf{79.08} & $\mathbf{+12.68}$ & $\mathbf{[+9.44, +16.24]}$ & \textbf{478/161} & $\mathbf{2.1\times 10^{-37}}$ & --- & \textbf{42/4/4 ($\mathbf{5.1\!\times\! 10^{-9}}$)} \\
    \bottomrule
  \end{tabular*}
  \vspace{-0.13in}
\end{table*}

\subsection{Multi-View Counterfactual Trajectory Distillation}
\label{sec:method_mctd}

\begin{proposition}[Independent-Target Variance Collapse \& Euler Path Drift Bound]
\label{prop:varcollapse}
(i) For student flow map $F_\theta(\varepsilon, c)$ (mean $\mu_F$, covariance $\Sigma_F$ over $\varepsilon \sim \N(0,I)$), multimodal target $u \perp \varepsilon$ conditional on $c$ (mean $\mu_u$, covariance $\Sigma_u$), and $W \succ 0$:
\begin{equation}
  \E\|F_\theta - u\|_W^2 = \|\mu_F - \mu_u\|_W^2 + \tr(W\Sigma_F) + \tr(W\Sigma_u),
  \label{eq:var_collapse}
\end{equation}
whose unconstrained minimization uniquely forces $\Sigma_F = 0$.
(ii) Conversely, let $\{x_{\tau_m}^\star\}_{m=0}^M$ be the $M$-step Euler trajectory from shared $\varepsilon$ under frozen clean teacher $v_\phi(\cdot \mid c_t^{\mathrm{clean}}, s_t)$, and $\mathcal{L}_{\mathrm{path}} = \frac{1}{M}\sum_{m=0}^{M-1}\|v_\theta(x_{\tau_m}^\star, \tau_m \mid c_t^{\mathrm{cf}}, s_t) - v_\phi(x_{\tau_m}^\star, \tau_m \mid c_t^{\mathrm{clean}}, s_t)\|_2^2$. For $L_v$-Lipschitz $v_\theta$, discrete Gronwall recursion bounds counterfactual endpoint drift at $x_0^\star$ by:
\begin{equation}
  \bigl\|x_0^{\mathrm{cf}} - x_0^\star\bigr\|_2 \le \Biggl(\frac{1}{M}\sum_{j=0}^{M-1}(1 + hL_v)^{2j}\Biggr)^{\!1/2}\sqrt{\mathcal{L}_{\mathrm{path}}}.
  \label{eq:gronwall}
\end{equation}
\end{proposition}

\textbf{Visibility-Verified Multi-View Augmentations ($\Stwo, \Sthree$).}
MCTD supervises $v_\theta$ along $\{x_{\tau_m}^\star\}$ across two source-derived interventions (\Cref{app:algos}):
\textbf{(1)~World-Plane Appearance ($\Stwo$):} Projects overhead and wrist tabletop pixels onto $Z = H_0$, renders a shared reflectance field with minimum wavelength set by $3\times$ the 90th-percentile projected pixel footprint across views to limit oblique Moir\'e aliasing, adds coupled lighting/shadows, and restricts textures to near-achromatic contrast when $\mathcal{L}$ names a color.
\textbf{(2)~Visibility-Verified 3D Clutter ($\Sthree$):} Places task-disjoint $t=0$ clean 3D assets and primitives onto free tabletop regions. A wrist pixel is marked unobstructed ($\mathcal{M}_{\mathrm{vis}}^{(w)}=1$) iff its ray hits $Z=H_0$ in workspace bounds, matches clean-table color, agrees with overhead depth within $12\,\mathrm{mm}$, and clears dilated 3D foreground hulls; \emph{instance-level rejection} drops a candidate across all three views if any projected wrist pixel falls outside $\mathcal{M}_{\mathrm{vis}}^{(w)}$. Optionally, one $5{,}120$-step self-distillation round ($v_\phi \leftarrow v_\theta$) refreshes the teacher before cross-chunk alignment.

\subsection{Shared-Noise Cross-Chunk Consistency}
\label{sec:method_ccca}

\begin{figure*}[t]
  \centering
  \includegraphics[width=\textwidth]{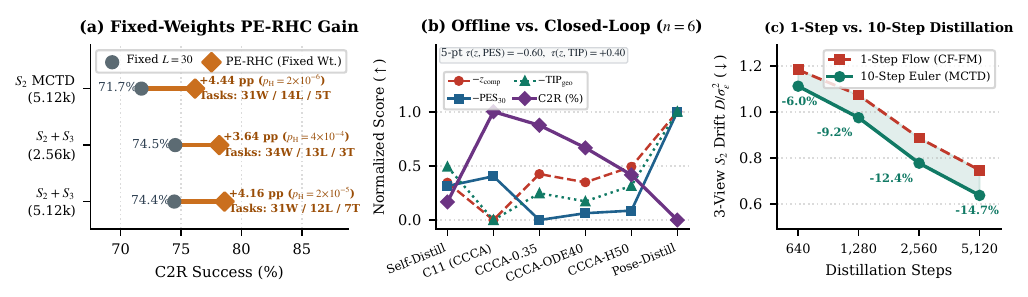}
  \vspace{-0.08in}
  \caption{\textbf{Replanning and Offline Diagnostics.} \textbf{(a)} Adaptive horizon switching (PE-RHC) on fixed weights across three checkpoints (Holm $p_{\mathrm{H}}$ and task W/L/T). \textbf{(b)} Coordinate error, physical $\SEthree$ metrics, and C2R success across six $>78\%$ checkpoints (5-pt Kendall $\tau$ over V22--V30; C12p shown). \textbf{(c)} 10-step Euler MCTD lowers drift vs.\ 1-step noisy regression at all budgets.}
  \vspace{-0.08in}
  \label{fig:diagnostics}
\end{figure*}

Chunks queried $\Delta = 10$ steps apart overlap in time, yet independent Gaussian draws at $t$ and $t' = t + \Delta$ diverge under relative rotation $M_a = (R_t^a)^\top R_{t'}^a \in \SOthree$. Given $\varepsilon_t \sim \N(0,I_{H\times 32})$ and fresh tail $\tilde{\varepsilon}_{\mathrm{tail}} \sim \N(0,I_{\Delta\times 32})$, CCCA couples overlapping 3D translational noise ($k \in \{0,\dots,H-\Delta-1\}$, keeping remaining channels unchanged):
\begin{equation}
  \varepsilon_{t', k}^{(a,\mathrm{pos})} = \varepsilon_{t, k+\Delta}^{(a,\mathrm{pos})} M_a, \quad \varepsilon_{t', k}^{\mathrm{rest}} = \varepsilon_{t, k+\Delta}^{\mathrm{rest}},
  \label{eq:conoise}
\end{equation}
concatenated with $\tilde{\varepsilon}_{\mathrm{tail}}$. Orthogonality of $M_a$ preserves $\varepsilon_{t'} \sim \N(0,I)$ while aligning standardized translation-noise directions: $R_{t'}^a(\varepsilon_{t',k}^{(a,\mathrm{pos})})^\top = R_t^a(\varepsilon_{t,k+\Delta}^{(a,\mathrm{pos})})^\top$. Rolling out $v_\phi$ from $\varepsilon_{t'}$ at $(c_{t'}, s_{t'})$, re-anchoring $k' \in \{0,\dots,19\}$ into frame $s_t$ at $k = k' + \Delta \in \{10,\dots,29\}$, and weighting the standardized residual via a $C^1$ ramp (peak $\beta=0.50$) and RMS shrinkage ($\sigma_{\mathrm{trust}}=0.75$; \Cref{app:algos}) yields $\delta_{\mathrm{eff}}$. Motivated by the fixed-shift velocity translation identity (\Cref{prop:app_ccca}), constructing sample-specific targets on $k \in \{10,\dots,29\}$ via
\begin{equation}
  \begin{aligned}
    x_{\tau_m, 10:30}^{\mathrm{cc},\star} &= x_{\tau_m, 10:30}^\star + (1 - \tau_m)\,\delta_{\mathrm{eff}}, \\
    v_{\tau_m, 10:30}^{\mathrm{cc},\star} &= v_{\tau_m, 10:30}^\star - \delta_{\mathrm{eff}},
  \end{aligned}
  \label{eq:ccca_shift}
\end{equation}
promotes cross-chunk consistency across all $\tau_m$ with no extra student forward passes.

\subsection{Pre-Contact Drift and Event-Triggered Horizon Switching}
\label{sec:method_perhc}

\begin{proposition}[Open-Loop Bias-Drift Covariance]
\label{prop:sde}
Under pre-contact tracking error $de_s = b\,ds + \sqrt{q}\,dW_s$ ($s \in [0,L]$, independent $e_0$ with $\mathrm{Cov}(e_0)=P_0$, $b \sim \N(0,\sigma_b^2 I_3)$, and Brownian $W_s$), open-loop error covariance satisfies:
\begin{equation}
  \mathrm{Cov}(e_L) = P_0 + \bigl(\sigma_b^2 L^2 + q L\bigr) I_3,
  \label{eq:sde_drift}
\end{equation}
so $L = 30 \to 10$ cuts bias-driven $\sigma_b^2 L^2$ by $9\times$.
\end{proposition}

\textbf{Event-Triggered Horizon Rule.}
Uniform $L=10$ execution, however, can interrupt trajectories when a gripper change is already underway in $k \in [0,10)$, causing a memoryless policy to alternate between approaching and closing modes. Without retraining, PE-RHC inspects each SPT-adjusted chunk $\hat{A}_t$ and selects $L_{\mathrm{exec}}(t) \in \{10, 30\}$:
\begin{equation}
  L_{\mathrm{exec}}(t) =
  \begin{cases}
    30, & \text{if }\exists k < 10,\, a : |\hat{g}_{t,k}^a - g_t^a| \ge \tau_g, \\
    10, & \text{else if } n_{\mathrm{short}}(t) < 3 \text{ and } \mathcal{E}_{\mathrm{upcoming}}(t), \\
    30, & \text{otherwise},
  \end{cases}
  \label{eq:perhc}
\end{equation}
where $\mathcal{E}_{\mathrm{upcoming}}(t)$ holds whenever in $k \in [10,30)$: (i) $|\hat{g}_{t,k}^a - g_t^a| \ge \tau_g = 0.20$; (ii) an active arm ($\ge 1\,\mathrm{cm}$ motion) with $|p_{t,z}^a - (\ell_a+\hat{\delta}_z)| > 3\,\mathrm{cm}$ enters $|\hat{p}_{t,k,z}^a - (\ell_a+\hat{\delta}_z)| \le 3\,\mathrm{cm}$; or (iii) two active arms converge from $d_{\mathrm{init}} > 12\,\mathrm{cm}$ to $d_k \le 12\,\mathrm{cm}$ ($\Delta d \ge 1\,\mathrm{cm}$) (\Cref{alg:deploy}).

\section{Experiments}
\label{sec:experiments}

\subsection{Experimental Setup and Evaluation Protocol}
\label{sec:exp_setup}

\textbf{Pretrained Backbone and Source-Only Training.}
All $31$ variants start from one $4.53\mathrm{B}$ Mixture-of-Transformers (MoT) checkpoint (\texttt{Hy-Embodied-0.5-VLA}~\cite{hy2026embodied05,zhang2026hyvla05}: $0.45\mathrm{B}$ 27-layer SigLIP ViT~\cite{zhai2023siglip} at $224\times 288$, $3.09\mathrm{B}$ 32-layer VLM, $0.74\mathrm{B}$ 32-layer Action Expert with 4:1 GQA, $+0.25\mathrm{B}$ projectors/embeddings), pretrained for $200\mathrm{k}$ steps on 2D robot data without 3D teachers, depth supervision, or RoboTwin randomized scenes (\Cref{app:protocol}). Fine-tuning uses only the $2{,}500$ \texttt{demo\_clean} trajectories ($556{,}898$ frames; batch $128$, FP32-stabilized Muon~\cite{jordan2024muon}, WSD schedule~\cite{hu2024minicpm}) with no target demos, rewards, or simulator states.

\textbf{Shared Initial States and Statistical Testing.}
To compare policies from identical initial conditions, all variants run on the same $50\times 50 = 2{,}500$ target initial states (replacing $24$ scenes that topple at $t=0$; alternative denominators shift the C1$\to$C11 gain by $\le 0.39\pp$, \Cref{tab:four_denominators}). Comparing $2{,}500$ online rollouts against shared states on identical weights (V03, \Cref{tab:all31_registry}) gives $68.16\%$ online vs.\ $66.80\%$ shared ($68.04\%$ online vs.\ $67.75\%$ shared on $48$ clutter-stable tasks, CI $[-1.34, +1.92]\pp$). Pre-contact replays ($300$ episodes), controller validation ($150$ episodes; \Cref{tab:horizon_ablation_150}), and clean tests ($350$ episodes) use disjoint seeds (\Cref{app:protocol}). Alongside Wilson/Newcombe CIs~\cite{wilson1927probable,newcombe1998interval}, we report 50-task cluster-bootstrap 95\% CIs ($20{,}000$ resamples)~\cite{cameron2008bootstrap}, exact McNemar tests~\cite{mcnemar1947note} with 12-test Holm--Bonferroni $p_{\mathrm{Holm}}$~\cite{holm1979simple}, and task sign tests.

\begin{figure*}[t]
  \centering
  \includegraphics[width=\textwidth]{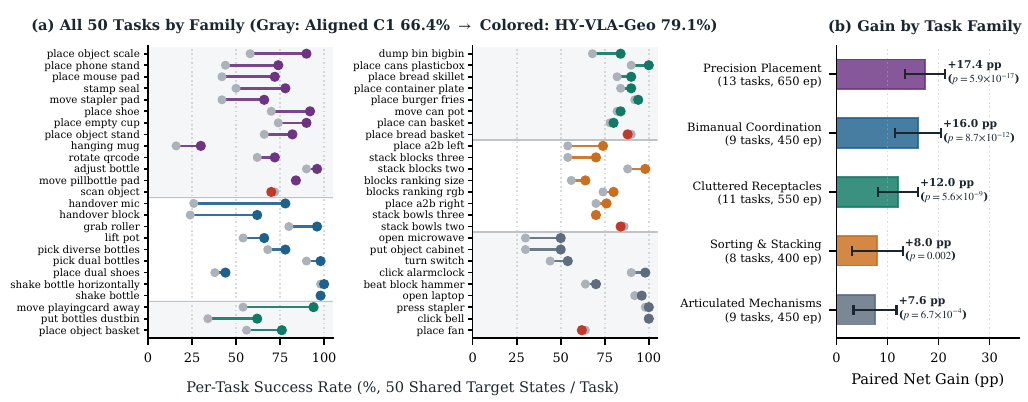}
  \vspace{-0.06in}
  \caption{\textbf{Per-Task and Task-Family Gains Across All 50 Clean2Random Tasks.} \textbf{(a)} Paired shifts from Aligned Base C1 ($66.40\%$, gray) to \method C11 ($79.08\%$, colored; four $-2\pp$ declines in red). \textbf{(b)} Mean paired gain by task family with 95\% CIs ($42$ improved, $4$ declined, $4$ tied; $p_{\mathrm{sign}} = 5.1\times 10^{-9}$).}
  \vspace{-0.08in}
  \label{fig:per_task}
\end{figure*}

\subsection{Ablation Results and Component Attribution}
\label{sec:exp_ablation}

\Cref{tab:leaderboard,tab:ablation_lineage} summarize our progression (V01--V31 in \Cref{tab:all31_registry}). We separate algorithmic changes from input alignment ($60.40\%$ D435 baseline $\to$ ZED-left RGB with center crop, static filter, and proprioceptive LR damping), measuring all gains above aligned C1 ($66.40\%$) on shared states. At $79.08\%$, \method exceeds published direct-VLA scores in \Cref{tab:leaderboard} (e.g., Web-VLA at $76.22\%$, under their respective protocols) without target-domain demos or online visual generation.

\textbf{Auxiliary 3D Supervision and Stereo Transport.}
Log-depth alone adds $+0.84\pp$ (C2) and MVCE+SPT without log-depth adds $+0.40\pp$ ($66.80\%$, \Cref{tab:stereo_2x2}), whereas combining log-depth, MVCE, and SPT reaches $70.28\%$ ($+3.88\pp$, $p_{\mathrm{Holm}} = 5.9\times 10^{-5}$, 35W/11L; $+2.64\pp$ $2\times 2$ interaction, $p = 0.0246$). Enabling test-time right-camera SPT on fixed weights across three checkpoints adds $+1.88\pp$, $+1.40\pp$, and $+1.44\pp$ (\Cref{tab:stereo_2x2}).

\textbf{Multi-View Trajectory Distillation vs.\ Clean Overfitting.}
Extending clean fine-tuning from 10 to 12 epochs drops success from $70.28\%$ to $68.60\%$ (C5, $-1.68\pp$, CI $[-3.40,-0.04]\pp$). Starting from C5, multi-view Euler distillation reverses this drop ($+5.92\pp$ over C5) to reach $74.52\%$ at C7 ($+4.24\pp$ over 10-epoch C4, $p_{\mathrm{Holm}} = 1.4\times 10^{-5}$, 31W/11L). Appearance-only $\Stwo$ plateaus at $71.72\%$ ($5.12\mathrm{k}$, C6) and $71.68\%$ ($10.24\mathrm{k}$), whereas verified 3D clutter ($\Sthree$) reaches $74.52\%$ ($+2.80\pp$ over C6, $p_{\mathrm{Holm}} = 0.0051$; $+2.84\pp$ over its $10.24\mathrm{k}$ parent). On $400$ source frames (\Cref{fig:diagnostics}c, \Cref{tab:mctd_vs_cffm}), 10-step Euler MCTD cuts drift vs.\ 1-step noisy regression at every budget ($10.5\%\text{--}15.5\%$ wrist, $6.0\%\text{--}14.7\%$ three-view), while $\Sthree$ cuts pre-contact 2D+3D error by $89.4\%$ ($0.4849 \to 0.0512$; $90.7\%$ on C7, \Cref{tab:7cell_matrix}).

\textbf{Event-Triggered Horizon Switching and Cross-Chunk Alignment.}
On fixed weights, PE-RHC improves three checkpoints over $L=30$ by $+4.44\pp$ ($p_{\mathrm{Holm}} = 2.0\times 10^{-6}$), $+3.64\pp$ ($p_{\mathrm{Holm}} = 3.9\times 10^{-4}$), and $+4.16\pp$ ($p_{\mathrm{Holm}} = 2.4\times 10^{-5}$; \Cref{fig:diagnostics}a), selecting $L=10$ on $43.1\%$ of validation chunks ($1.403\times$ queries, $1.008\times$ steps); disabling $L=10$ while holding drops C10g from $78.28\%$ to $77.32\%$ ($-0.96\pp$, $p=0.187$; $-1.76\pp$ vs.\ C11, $p=0.0207$). Shared-noise CCCA (C11) reaches the lowest joint error among V22--V30 ($E_{\Stwo\Sthree}=0.8204$) and $79.08\%$ peak C2R; near $79\%$, its $+0.80\pp$ gain over C10g ($p=0.284$, CI $[-0.48, +2.12]\pp$) motivates our diagnosis.

\subsection{Task-Family Breakdown and Variance Plateau}
\label{sec:exp_diagnostics}

\textbf{Where the Gains Come From.}
\Cref{fig:per_task} groups all 50 tasks into five families (\Cref{fig:qualitative,fig:domain_extra,tab:regime_dissociation}): \emph{Precision Placement} rises $59.2\% \to 76.6\%$ ($+17.4\pp$), \emph{Bimanual Coordination} $64.0\% \to 80.0\%$ ($+16.0\pp$), \emph{Cluttered Receptacles} $73.6\% \to 85.6\%$ ($+12.0\pp$), \emph{Sorting \& Stacking} $69.0\% \to 77.0\%$ ($+8.0\pp$), and \emph{Articulated Mechanisms} $68.0\% \to 75.6\%$ ($+7.6\pp$). Gains align with each mechanism: 3D+SPT leads on \emph{Articulated Mechanisms} ($+5.78\pp$) and \emph{Cluttered Receptacles} ($+5.09\pp$), $\Stwo+\Sthree$ MCTD on \emph{Bimanual Coordination} ($+8.67\pp$, $p=5.3\times 10^{-6}$), and PE-RHC on \emph{Sorting \& Stacking} ($+7.75\pp$) and \emph{Precision Placement} ($+6.77\pp$). From C1 to C11, \texttt{handover\_mic} ($26\%\to 78\%$) and \texttt{handover\_block} ($24\%\to 62\%$) gain $+52\pp$ and $+38\pp$ ($4$ tasks $-2\pp$).

\textbf{Offline Pose Accuracy vs.\ Multimodal Flow-Draw Variance.}
Across V22--V30 (\Cref{fig:diagnostics}b, \Cref{tab:full_quotient_audit}), coordinate $\zcomp$ and physical pose metrics do not rank models identically (exploratory 5-point Kendall $\tau(\zcomp, \PES) = -0.60$, $p=0.233$; $\tau(\zcomp, \mathrm{TIP}_{\mathrm{geo}}) = +0.40$, $p=0.483$)~\cite{kendall1938new}, and $150$-step fine-tuning on the physical Energy Score (C12p) improves all nine offline metrics over its parent ($\PES: 0.09394 \to 0.08735$) yet scores $78.12\%$ at $K=1$ (vs.\ $78.52\%$). Replaying alternative draws from shared pre-contact states (\Cref{tab:fork_variance}) diagnoses this gap: across $178$ history-matched states ($38$ mixed forks), prior winning draws succeed on $94.74\%$ ($36/38$) of fresh replays vs.\ $21.05\%$ ($8/38$) for losing draws ($p=7.5\times 10^{-9}$), attributing $73.6\%$ of pre-contact outcome variance to the sampled draw ($\hat{V}_{\mathrm{act}} = 0.0431$; $43.1\%$ and $0.0244$ over all $300$ states; $95.80\%$ 31-variant post-hoc union, \Cref{tab:all31_registry}). Batched $K=5$ Action Expert draws reuse the VLM KV-cache at $1.010\times$ latency ($503.2$ vs.\ $498.2\,\mathrm{ms}$); the $\SEthree$ medoid cuts offline p90 clean tip error by $20.7\%$ (\Cref{fig:selection_k5}; $89.71\%$ vs.\ $89.14\%$ on $350$ clean episodes), while asymmetric forks motivate value-guided selection. Across $2{,}000$ 50/50 selection-held-out splits, out-of-sample accuracy averages $78.21\% \pm 0.82\%$ ($78.13\%$ task-split; \Cref{fig:selection_k5}a).

\section{Conclusion}
\label{sec:conclusion}

Adapting a flow-matching policy from clean demonstrations alone leaves height sensitivity, counterfactual variance, cross-chunk consistency, and pre-contact drift underdetermined. Combining training-only metric 3D losses with minimum-perturbation stereo support-height transport, 10-step Euler trajectory distillation across tabletop appearance and verified 3D clutter, shared-noise chunk alignment, and event-triggered horizon switching, \textbf{HY-VLA-Geo} raises RoboTwin 2.0 Clean2Random success from $66.40\%$ to $79.08\%$ without target-domain demonstrations or online world-model generation. Pre-contact replays further show that single-draw trajectory variance accounts for a large share of residual outcome variance from identical states.

\textbf{Limitations.} All results are in simulation with one training seed per $4.53\mathrm{B}$ variant, stereo transport uses calibrated cameras ($\sim 1.5\pp$ across three checkpoints), PE-RHC uses $1.403\times$ queries, and $10.86\%$ of clean episodes ($38/350$) fail, motivating physical robot transfer and value-guided selection.

\clearpage
\section*{Impact Statement}
This work studies how vision-language-action policies trained solely on clean tabletop demonstrations can generalize across changes in lighting, texture, clutter, and support height without collecting demonstrations in the target environment. Reducing reliance on target-domain data collection can lower the cost of adapting manipulation policies to new workspaces. All empirical results in this study are obtained in physics simulation; transferring these policies to physical robots will require standard hardware safeguards, including force and torque limits, workspace collision checks, and physical emergency stops, before unsupervised operation.

\bibliographystyle{icml2026}
\bibliography{references}

\newpage
\appendix
\onecolumn

\section*{Technical Appendix Overview}
This appendix provides mathematical proofs, algorithmic pseudocode, hyperparameter tables, additional empirical analyses across all $31$ policy variants ($77{,}500$ closed-loop episodes), qualitative rollout comparisons, and per-task success tables across all $50$ RoboTwin 2.0 tasks:
\begin{itemize}[leftmargin=1.6em,itemsep=2pt]
  \item \textbf{\Cref{app:notation}:} Mathematical notation, coordinate conventions, evaluation metric definitions, $4.53\mathrm{B}$ model architecture and inference latency (\Cref{tab:arch_card}), and source-only evaluation controls (\Cref{app:protocol}).
  \item \textbf{\Cref{app:proofs}:} Proofs of \Cref{prop:quotient,prop:identifiability,thm:spt,prop:varcollapse,prop:sde}, smooth $C^1$ Hermite contact transport (\Cref{cor:hermite}), 4:1 GQA value-projection bottleneck vs.\ non-invasive cross-attention pooling (\Cref{prop:app_gqa}), shared-noise marginal and velocity translation identities (\Cref{prop:app_ccca}), pre-contact variance decomposition, and tool-sphere $\SEthree$ medoid properties (\Cref{prop:app_medoid}).
  \item \textbf{\Cref{app:algos}:} Training and inference pseudocode (\Cref{alg:train,alg:deploy}), multi-view augmentation specifications ($\Stwo, \Sthree$), numerical verification checks, and hyperparameters (\Cref{tab:hyperparams}).
  \item \textbf{\Cref{app:all31}:} Comparison with published C2R systems (\Cref{app:external_survey,tab:full_external_survey}), results for all $31$ policy variants (\Cref{tab:all31_registry}), sensitivity to unstable initial states (\Cref{tab:four_denominators}), $2\times 2$ stereo factorial and right-camera toggles (\Cref{tab:stereo_2x2}), 10-step Euler vs.\ 1-step noisy regression and perturbation breakdown (\Cref{tab:mctd_vs_cffm,tab:7cell_matrix}), offline pose-metric comparison (\Cref{tab:full_quotient_audit}), pre-contact fork replays (\Cref{tab:fork_variance}), disjoint 150-episode controller validation (\Cref{tab:horizon_ablation_150}), and $K=5$ $\SEthree$ medoid analysis (\Cref{app:k5}).
  \item \textbf{\Cref{app:qualitative}:} Multi-camera rollout comparisons (\Cref{fig:qualitative,fig:domain_extra}), remaining failure modes, and per-task C2R tables (\Cref{tab:per_task_p1,tab:per_task_p2}).
  \item \textbf{\Cref{app:reproducibility}:} Paired component gains by task family (\Cref{tab:regime_dissociation}), two-split $K=5$ $\SEthree$ medoid evaluation (\Cref{tab:k5_twosplit}), task-family groupings, and compute summary (\Cref{tab:regime_partition,tab:repro_manifest}).
\end{itemize}

\section{Notation, Model Architecture, and Evaluation Protocol}
\label{app:notation}

\subsection{Coordinate Frames and Mathematical Notation}

\Cref{tab:notation_dict} summarizes the symbols, domains, and coordinate conventions used throughout the paper. Robot-base alignment uses the calibrated orthonormal rotation $R_{\mathrm{base}} = \bigl[\begin{smallmatrix}0 & 1 & 0\\ -1 & 0 & 0\\ 0 & 0 & 1\end{smallmatrix}\bigr]$, which preserves the vertical $+Z$ axis ($e_z^\top R_{\mathrm{base}} = e_z^\top$). Consequently, vertical height shifts $\delta_z$ in aligned coordinates coincide 1-to-1 with robot-base vertical coordinates ($0$-based $z$-index $2$ for the left arm and $10$ for the right arm in $16$-D observable states; indices $2$ and $12$ in $20$-D \texttt{rot6d} actions after decoding by $R_t^a$).

\begin{table}[ht]
  \centering
  \caption{\textbf{Mathematical Notation and Coordinate Conventions.}}
  \label{tab:notation_dict}
  \vspace{0.04in}
  \footnotesize
  \setlength{\tabcolsep}{4.5pt}
  \renewcommand{\arraystretch}{1.14}
  \begin{tabular}{@{}>{\raggedright\arraybackslash}p{0.19\textwidth}>{\raggedright\arraybackslash}p{0.23\textwidth}>{\raggedright\arraybackslash}p{0.53\textwidth}@{}}
    \toprule
    \textbf{Symbol} & \textbf{Domain / Shape} & \textbf{Definition and Coordinate Frame} \\
    \midrule
    $I_t^{\mathrm{head},L}, I_t^{\mathrm{head},R}$ & $\{0,\dots,255\}^{360\times 640\times 3}$ & Rectified overhead ZED\_mini left/right RGB pair ($B=6.30\,\mathrm{cm}$, $f=311.77\,\mathrm{px}$) \\
    $I_t^{\mathrm{wrist},L}, I_t^{\mathrm{wrist},R}$ & $\{0,\dots,255\}^{240\times 320\times 3}$ & Left and right wrist D435 RGB observations \\
    $s_t^{\mathrm{obs}}$ & $\R^{16}$ & Observable proprioception: $\bigoplus_{a\in\{L,R\}}(p_t^a \in \R^3, q_t^a \in \mathbb{S}^3, g_t^a \in [0,1])$ \\
    $s_t$ & $\R^{20}$ & Proprioceptive representation: $\bigoplus_{a\in\{L,R\}}(p_t^a \in \R^3, R_{t,1:2,:}^a \in \R^6, g_t^a \in [0,1])$ \\
    $T_t^a = (p_t^a, R_t^a)$ & $\SEthree$ & Aligned robot-base end-effector pose of arm $a \in \{L,R\}$ at query step $t$ \\
    $a_{t,k}^a = (\Delta p_{t,k}^a, r_{t,k}^a, g_{t,k}^a)$ & $\R^3 \times \R^6 \times [0,1]$ & Body-relative action at chunk offset $k \in \{0,\dots,H-1\}$ ($H=50$) \\
    $T_{t,k}^a = (p_{t,k}^a, R_{t,k}^a)$ & $\SEthree$ & Decoded aligned pose: $p_{t,k}^a = p_t^a + R_t^a \Delta p_{t,k}^a$, $R_{t,k}^a = R_t^a \PiGS(r_{t,k}^a)$ \\
    $z_{t,k}$ & $\R^{20}$ (padded to $\R^{32}$) & Step-wise standardized action coordinate: $(a_{t,k} - \mu_k) \oslash \sigma_k$ from clean source stats \\
    $\tau \in [0, 1]$ & $[0,1]$ & Flow-matching interpolation time ($\tau=1$: Gaussian noise $x_1$; $\tau=0$: clean target $x_0$) \\
    $v_\theta(x_\tau, \tau \mid c_t, s_t)$ & $\R^{50\times 32}$ & Student Action Expert conditional velocity field given VLM prefix KV-cache $c_t$ \\
    $v_\phi(x_\tau, \tau \mid c_t^{\mathrm{clean}}, s_t)$ & $\R^{50\times 32}$ & Frozen clean-domain teacher velocity field generating 10-step Euler target path $\{x_{\tau_m}^\star\}$ \\
    $\PiGS(u,v)$ & $(\R^3\times\R^3)_{\mathrm{ind}} \to \SOthree$ & Gram-Schmidt orthonormal projection onto $\SOthree$ with 3D redundant fibers \\
    $\mathcal{R}_\ell$ & $\{\pm \ell e_1, \pm \ell e_2, \pm \ell e_3\}$ & Six gripper-fixed reference points ($\ell = 0.08\,\mathrm{m}$, $d_0 = 20\,\mathrm{mm}$) on each arm \\
    $H_0,\ \delta_z,\ \hat{\delta}_z$ & $\R$ (meters) & Clean source tabletop height ($0.74018\,\mathrm{m}$), true target shift $\in [-0.03,0]$, ZNCC estimate \\
    $G_{j,a},\ X_a$ & $\R^6,\ \R^{3072}$ & Per-cell ($j\in\{0,\dots,62\}$) 6D foreground stereo moments and 32-layer $\times$ 16-head pooled feature \\
    $\ell_a,\ U_a,\ \Delta_{\max,a}$ & $\R$ (meters) & Predicted clean contact height, upper bound ($1.496\,\mathrm{m}$), and max downward offset ($0.722\,\mathrm{m}$) \\
    $c_a^\star(z),\ T_a^{\mathrm{SPT}}(z)$ & $\R \to \R$ & Minimum-perturbation $1$-Lipschitz tent displacement $[r_a - |z-\ell_a|]_+$ and shift $z - c_a^\star(z)$ \\
    $M_a = (R_t^a)^\top R_{t+\Delta}^a$ & $\SOthree$ & Inter-chunk ($\Delta=10$) relative end-effector rotation coupling 3D translational flow noise \\
    $L_{\mathrm{exec}}(t),\ n_{\mathrm{short}}(t)$ & $\{10, 30\},\ \{0,1,2,3\}$ & Execution horizon selected by PE-RHC at query $t$ and consecutive short-horizon counter \\
    \bottomrule
  \end{tabular}
\end{table}

\subsection{Offline and Closed-Loop Evaluation Metrics}

\Cref{tab:metric_dict} defines the offline error measures and closed-loop success metric reported in \Cref{sec:experiments} and \Cref{app:all31}.

\begin{table}[ht]
  \centering
  \caption{\textbf{Definitions of Offline Diagnostic and Closed-Loop Evaluation Metrics.}}
  \label{tab:metric_dict}
  \vspace{0.04in}
  \footnotesize
  \setlength{\tabcolsep}{4.5pt}
  \renewcommand{\arraystretch}{1.15}
  \begin{tabular}{@{}>{\raggedright\arraybackslash}p{0.15\textwidth}>{\raggedright\arraybackslash}p{0.21\textwidth}>{\raggedright\arraybackslash}p{0.08\textwidth}>{\raggedright\arraybackslash}p{0.50\textwidth}@{}}
    \toprule
    \textbf{Metric} & \textbf{Evaluation Split} & \textbf{Units} & \textbf{Mathematical Definition} \\
    \midrule
    $E_0$ (Clean Error) & 400 held-out source frames & $z^2$ & $\E_{t,\varepsilon}\bigl[\frac{1}{30\cdot 20}\|\hat{z}_{t,0:30}(c_t^{\mathrm{clean}},\varepsilon) - z_{t,0:30}^{\mathrm{gt}}\|_2^2\bigr]$ (10-step Euler rollout) \\
    $D_{\mathrm{cf}} / \sigma_\varepsilon^2$ & 400 frames $\times$ 7 settings & ratio & $\E_{t,\varepsilon}\|\hat{z}_{t,0:30}(c_t^{\mathrm{cf}},\varepsilon) - \hat{z}_{t,0:30}(c_t^{\mathrm{clean}},\varepsilon)\|_2^2 \big/ \bigl(\tfrac{1}{2}\E_{t,\varepsilon\neq\varepsilon'}\|\hat{z}(c_t^{\mathrm{clean}},\varepsilon)-\hat{z}(c_t^{\mathrm{clean}},\varepsilon')\|_2^2\bigr)$ \\
    $E_{\Stwo},\ E_{\Stwo\Sthree}$ & 400 held-out source frames & $z^2$ & 30-step 10-Euler rollout MSE against $z_{t,0:30}^{\mathrm{gt}}$ under multi-view $\Stwo$ or joint $\Stwo+\Sthree$ clutter \\
    $\zcomp$ & 400 held-out source frames & ratio & Reference-normalized $z$-space score: $\frac{E_0}{0.7088} + 0.5\,\frac{E_{10,\mathrm{pre}}(\Stwo+\Sthree)}{0.0413} + 0.5\,\frac{E_{\Stwo\Sthree}}{0.8380}$ (C10 ref.) \\
    $\PES$ & 384 held-out source frames & ratio & Normalized ($d_0=20\,\mathrm{mm}$, $\ell=0.08\,\mathrm{m}, \ell_g=0.04\,\mathrm{m}$) Energy Score $\E_t\bigl[\frac{1}{2}\sum_{j=1}^2 D_{\mathcal{P},30}(\hat{A}^{(j)}, A^{\mathrm{gt}}) - \frac{1}{2}D_{\mathcal{P},30}(\hat{A}^{(1)}, \hat{A}^{(2)})\bigr]$ \\
    $\PESprec$ & 243 precision subset frames & ratio & $\PES$ restricted to frames within $12\,\mathrm{cm}$ of contact or active gripper closure \\
    $\mathrm{TIP}_9, \mathrm{TIP}_{29}$ & 384 held-out source frames & mm & Mean 6-point tool-sphere RMS distance $\sqrt{d_\ell^2(\hat{T}_{t,k}^a, T_{t,k}^{a,\mathrm{gt}})}$ at step $k=9$ ($10$th) or $k=29$ ($30$th) \\
    $\mathrm{TIP}_{\mathrm{geo}}$ & 384 held-out source frames & mm & Geometric mean $\sqrt{\mathrm{TIP}_9 \cdot \mathrm{TIP}_{29}}$ across short and full horizons \\
    $\mathrm{ROT}_9, \mathrm{ROT}_{29}$ & 384 held-out source frames & deg & Geodesic $\SOthree$ angular error $\arccos((\tr(\hat{R}_{t,k}^{a\top} R_{t,k}^{a,\mathrm{gt}})-1)/2)$ in degrees at $k=9, 29$ \\
    $\mathrm{QTC}_{10}$ Seam & 378 adjacent frame pairs & mm & Cross-chunk tool-sphere discrepancy between chunk-$t$ $[10{:}30)$ and chunk-$(t+10)$ $[0{:}20)$ \\
    Main C2R & $50\times 50 = 2{,}500$ shared states & \% & $100 \times (\text{solved episodes}) / 2{,}500$ across all $50$ RoboTwin 2.0 tasks \\
    \bottomrule
  \end{tabular}
\end{table}

\subsection{Pretrained Backbone, Model Footprint, and Evaluation Controls}
\label{app:protocol}

\textbf{Pretrained Backbone and Inference Cost.}
Every variant starts from the same pretrained checkpoint \texttt{Hy-Embodied-0.5-VLA}~\cite{hy2026embodied05,zhang2026hyvla05} ($4.53\mathrm{B}$ parameters), pretrained for $200{,}000$ steps on multi-embodiment 2D RGB-language-action trajectories without 3D foundation teachers, depth regression, or RoboTwin \texttt{demo\_randomized} scenes. \Cref{tab:arch_card} gives the parameter breakdown and inference latency of the backbone and \method components (BF16 latency measured at batch size $1$ on a single Hygon DCU 64GB HBM2 accelerator).

\begin{table}[ht]
  \centering
  \caption{\textbf{Model Architecture, Parameter Breakdown, and Per-Query Inference Cost} (single Hygon DCU, BF16, batch size $1$).}
  \label{tab:arch_card}
  \vspace{0.04in}
  \footnotesize
  \setlength{\tabcolsep}{4.2pt}
  \renewcommand{\arraystretch}{1.14}
  \begin{tabular}{@{}>{\raggedright\arraybackslash}p{0.23\textwidth}>{\raggedright\arraybackslash}p{0.24\textwidth}cc>{\raggedright\arraybackslash}p{0.21\textwidth}@{}}
    \toprule
    \textbf{Component} & \textbf{Specification} & \textbf{Parameters} & \textbf{Inference?} & \textbf{Inference Cost / Latency} \\
    \midrule
    SigLIP Vision Encoder & 27 layers, $224\times 288$ RGB ($\times 3$ views), $2\times 2$ merge ($63$ tokens/view) & $0.45\mathrm{B}$ & Yes (BF16) & Included in $147.0\,\mathrm{ms}$ VLM prefix pass \\
    Causal VLM Tower & 32 layers, $d_{\mathrm{model}}=2048$, 16Q / 4KV GQA ($d_h=128$), segment mask & $3.09\mathrm{B}$ & Yes (BF16) & $147.0\,\mathrm{ms}$ ($1\times$ prefix KV-cache per query) \\
    Flow Action Expert & 32 layers, $H=50$ tokens $\times 32$D, cross-attends VLM KV, $M=10$ Euler & $0.74\mathrm{B}$ & Yes (BF16) & $351.2\,\mathrm{ms}$ ($K=1$); $356.2\,\mathrm{ms}$ ($K=5$ batched) \\
    Projectors \& Embeddings & Token embeddings, proprioceptive \& action projections ($\R^{20}\to\R^{2048}$) & $0.25\mathrm{B}$ & Yes (BF16) & $<0.5\,\mathrm{ms}$ (auxiliary depth head omitted) \\
    \midrule
    VLM-L16 Log-Depth Head & Tokenwise 2-layer residual MLP predicting $28\times 36$ metric log-depth & $1.06\mathrm{M}$ & Training only & None ($0\,\mathrm{ms}$ at deployment) \\
    MVCE Shift Objective & Shared-$(\varepsilon,\tau)$ $1/4$-batch Z-buffer vertical shift pseudo-Huber loss & $0$ (loss) & Training only & None ($0\,\mathrm{ms}$ at deployment) \\
    Filtered Epipolar ZNCC & $9\times 9$ box-filter ZNCC ($640\times 360$, $d\in\{0,\dots,64\}$), parabolic + L-R check & $0$ (analytic) & Yes (CPU/GPU) & $\sim 3.8\,\mathrm{ms}$ analytic stereo matching \\
    Cross-Attention + SPT & $\tau=1$ $32\text{L}\times 16\text{H}\times 6\text{D}$ ridge readout + tent/Hermite $T(z)$ & $6{,}146$ floats & Yes (FP64) & $<0.4\,\mathrm{ms}$ ($49\,\mathrm{KB}$ linear ridge weights) \\
    PE-RHC Horizon Rule & Event-triggered horizon selector $L_{\mathrm{exec}}\in\{10,30\}$ (\Cref{eq:perhc}) & $0$ ($3$ scalars) & Yes & $1.403\times$ queries; $1.008\times$ env physics steps \\
    \bottomrule
  \end{tabular}
\end{table}

\textbf{Training Data Boundaries and Evaluation Splits.}
All $31$ configurations share a uniform source-only training and evaluation setup:
(1) \emph{Training data and normalization:} Policy fine-tuning, step-wise action statistics $(\mu_k,\sigma_k)$, and the contact-height ridge regressor use only the $2{,}500$ clean demonstrations ($556{,}898$ frames, \texttt{demo\_clean}).
(2) \emph{Source-derived pseudo-depth and distractors:} Layer-16 log-depth targets are estimated offline from \texttt{demo\_clean} stereo pairs~\cite{wen2025foundationstereo} (depth head removed before deployment); $\Stwo$ textures are generated procedurally, and $\Sthree$ 3D distractor assets ($2{,}400$ training objects plus $100$ held-out objects) are segmented from task-disjoint $t=0$ frames of \texttt{demo\_clean}.
(3) \emph{Observation inputs:} At evaluation, the policy receives four \texttt{uint8} RGB images, $16$-D observable proprioception, and the language prompt; simulator depth, segmentation masks, object poses, and offline reranking are disabled.
(4) \emph{Disjoint seed splits and shared settings:} Main evaluation ($[100{,}000, 500{,}099] \cup [600{,}001, 600{,}064]$, $2{,}500$ episodes), pre-contact fork replays ($[1{,}000{,}000, 1{,}048{,}007]$, $300$ episodes), PE-RHC controller selection ($[3{,}000{,}000, 3{,}098{,}002]$, $150$ episodes), and clean-domain evaluations ($\ge 5{,}000{,}000$, $150$ and $350$ episodes) use non-overlapping seeds under identical simulator configurations (RoboTwin 2.0 commit \texttt{9e9026ab}, BF16 inference), with full rollout videos recorded for all $77{,}500$ episodes.

\clearpage
\section{Mathematical Proofs}
\label{app:proofs}

\subsection{Proof of \texorpdfstring{\Cref{prop:quotient}}{Proposition 3.1} (Tool-Sphere Pose Metric \& Gram-Schmidt Null Space)}

\begin{proof}
\textbf{Part (i): 6-Point Virtual Tool-Sphere Hilbert Embedding and Strictly Proper Energy Score.}
Let $\mathcal{R}_\ell = \{\pm \ell e_1, \pm \ell e_2, \pm \ell e_3\} \subset \R^3$, where $\{e_1,e_2,e_3\}$ is the canonical orthonormal basis of the gripper body frame and $\ell > 0$. Notice that the centroid of $\mathcal{R}_\ell$ vanishes ($\sum_{r\in\mathcal{R}_\ell} r = 0$) and its second moment tensor is isotropic:
\begin{equation}
  \frac{1}{6}\sum_{r \in \mathcal{R}_\ell} r r^\top = \frac{1}{6}\sum_{i=1}^3 \bigl((\ell e_i)(\ell e_i)^\top + (-\ell e_i)(-\ell e_i)^\top\bigr) = \frac{2\ell^2}{6}\sum_{i=1}^3 e_i e_i^\top = \frac{\ell^2}{3} I_3.
  \label{eq:app_second_moment}
\end{equation}
Let $\Delta p = p - p' \in \R^3$ and $\Delta R = R - R' \in \R^{3\times 3}$ for any $T=(p,R), T'=(p',R') \in \SEthree$. Expanding the mean squared world-frame point displacement across $r \in \mathcal{R}_\ell$ yields:
\begin{align}
  d_\ell^2(T, T') &= \frac{1}{6}\sum_{r \in \mathcal{R}_\ell} \bigl\|\Delta p + \Delta R\, r\bigr\|_2^2
  = \|\Delta p\|_2^2 + 2\,\Delta p^\top \Delta R \Biggl(\frac{1}{6}\sum_{r\in\mathcal{R}_\ell} r\Biggr) + \frac{1}{6}\sum_{r\in\mathcal{R}_\ell} \tr\bigl(\Delta R^\top \Delta R\, r r^\top\bigr) \nonumber \\
  &= \|\Delta p\|_2^2 + \tr\Biggl(\Delta R^\top \Delta R \Biggl(\frac{1}{6}\sum_{r\in\mathcal{R}_\ell} r r^\top\Biggr)\Biggr) = \|\Delta p\|_2^2 + \frac{\ell^2}{3}\|\Delta R\|_F^2.
\end{align}
Since $R, R' \in \SOthree$ satisfy $R^\top R = R'^\top R' = I_3$, we have $\|\Delta R\|_F^2 = \tr((R-R')^\top(R-R')) = 2\tr(I_3 - R^\top R') = 2(3 - (1 + 2\cos\theta)) = 4(1-\cos\theta) = 8\sin^2(\theta/2)$, where $\theta \in [0,\pi]$ is the Riemannian geodesic angle on $\SOthree$.

Now define the reference-normalized physical embedding $\Phi_K: (\SEthree \times [0,1])^{2K} \to \R^{N_K}$ ($N_K = 2K(6\cdot 3 + 1) = 38K$, $\ell=0.08\,\mathrm{m}, \ell_g=0.04\,\mathrm{m}, d_0=0.02\,\mathrm{m}$) mapping an action prefix $A_{0:K}$ to the concatenation of $\frac{1}{d_0\sqrt{2}}\bigl\{\frac{1}{\sqrt{6}}(p_{t,k}^a + R_{t,k}^a r)_{r\in\mathcal{R}_\ell},\ \ell_g g_{t,k}^a\bigr\}_{a\in\{L,R\}, k<K}$ weighted by $\sqrt{\omega_k}$ ($\sum_{k<K}\omega_k = 1$; $\omega_k = \frac{1}{K-1}$ for $k\in\{1,\dots,K-1\}$ in offline evaluation). Then:
\begin{equation}
  D_{\mathcal{P},K}(\hat{A}, A) \triangleq \bigl\|\Phi_K(\hat{A}) - \Phi_K(A)\bigr\|_2 = \frac{1}{d_0}\Biggl(\sum_{k=0}^{K-1}\omega_k \cdot \frac{1}{2}\sum_{a\in\{L,R\}}\Bigl[d_\ell^2(\hat{T}_{t,k}^a, T_{t,k}^a) + \ell_g^2(\hat{g}_{t,k}^a - g_{t,k}^a)^2\Bigr]\Biggr)^{\!1/2}
\end{equation}
is the exact Euclidean norm on a finite-dimensional Hilbert space, restricted to the embedded submanifold $\Phi_K((\SEthree\times[0,1])^{2K}) \subset \R^{N_K}$. Because $\Phi_K$ is injective on the positively weighted steps ($\omega_k > 0$; three linearly independent vectors $\{\ell e_i\}$ uniquely determine $R \in \SOthree$ once $p = \frac{1}{6}\sum_{r}(p+Rr)$ is recovered from the antipodal mean; $k=0$ is fixed at the initial body frame in offline evaluation where $\omega_0 = 0$), the Euclidean distance kernel $\psi(x,y) = \|x - y\|_2^\beta$ with exponent $\beta = 1 \in (0,2)$ is strictly conditionally negative definite~\citep[Theorem~4]{gneiting2007strictly}. Consequently, for any Borel probability measures $P, Q$ on the evaluated pose sequence with finite first moments, the expected Energy Score $\mathcal{S}(P, Q) = \E_{\hat{A}\sim P, A\sim Q}[D_{\mathcal{P},K}(\hat{A}, A)] - \frac{1}{2}\E_{\hat{A},\hat{A}'\sim P}[D_{\mathcal{P},K}(\hat{A}, \hat{A}')]$ satisfies $\mathcal{S}(P,Q) - \mathcal{S}(Q,Q) = \frac{1}{2}\mathcal{E}_1(P,Q) \ge 0$ with equality iff $P = Q$, establishing strict propriety of the unbiased two-sample estimator \Cref{eq:energy_score}. (Note that replacing $D_{\mathcal{P},K}$ by squared $D_{\mathcal{P},K}^2$ corresponds to $\beta = 2$, where $\E\|X-Y\|_2^2 - \frac{1}{2}\E\|X-X'\|_2^2 = \|\E X - \E Y\|_2^2 + \Var(Y)$ depends only on $\E X$ and ceases to be strictly proper.)

\textbf{Part (ii): Gram-Schmidt Null-Space Invariance, Local Jacobian, and Coordinate Gradient Anisotropy.}
Let $(u,v) \in \R^3 \times \R^3$ be linearly independent, with $r = \|u\|_2 > 0$, $e_1 = u/r$, $v_\perp = (I_3 - e_1 e_1^\top)v$, $h = \|v_\perp\|_2 > 0$, $e_2 = v_\perp/h$, and $e_3 = e_1 \times e_2$. For any upper-triangular matrix $G = \bigl[\begin{smallmatrix}c & e\\ 0 & d\end{smallmatrix}\bigr] \in \GLtwo$ with $c > 0, d > 0, e \in \R$, set $(u', v') = (c u, d v + e u)$. Then:
\begin{equation}
  e_1' = \frac{c u}{\|c u\|_2} = \frac{c}{|c|}\frac{u}{r} = e_1, \qquad v_\perp' = (I_3 - e_1 e_1^\top)(d v + e r e_1) = d(I_3 - e_1 e_1^\top)v = d v_\perp,
\end{equation}
so $e_2' = (d v_\perp)/\|d v_\perp\|_2 = e_2$ and $e_3' = e_1' \times e_2' = e_3$, proving $\PiGS(cu, dv+eu) = \PiGS(u,v)$ globally. Differentiating at $(u,v)$ gives the exact Fr\'echet differentials:
\begin{equation}
  \delta e_1 = \frac{1}{r}(I_3 - e_1 e_1^\top)\delta u, \qquad \delta e_2 = \frac{1}{h}(I_3 - e_2 e_2^\top - e_1 e_1^\top)\delta v - \frac{e_2^\top \delta u}{r}\,e_1 - \frac{e_1^\top v}{r h}(I_3 - e_2 e_2^\top - e_1 e_1^\top)\delta u.
  \label{eq:app_gs_jacobian}
\end{equation}
Evaluating \Cref{eq:app_gs_jacobian} at the canonical orthonormal representative $(u,v) = (e_1, e_2)$ ($r=h=1$, $e_1^\top v = 0$) yields $\delta e_1 = (0, \delta u_y, \delta u_z)^\top$ and $\delta e_2 = (-\delta u_y, 0, \delta v_z)^\top$. Thus $\delta e_1 = \delta e_2 = 0 \iff \delta u_y = \delta u_z = \delta v_z = 0$, proving $\ker D\PiGS(e_1,e_2) = \mathrm{span}\{\delta u_x, \delta v_x, \delta v_y\}$ ($\dim\ker D\PiGS = 3$, whereas $\delta u_y = -\delta v_x$ generates genuine physical yaw about $e_3$ and is \emph{not} in the null fiber). Under standardized $z$-space loss $\mathcal{L}_z = \sum_{k,i} \sigma_{k,i}^{-2}(\hat{a}_{k,i} - a_{k,i})^2$, any nonzero null-space perturbation $(\delta u_x, \delta v_x, \delta v_y) \in \ker D\PiGS$ (with $1+\delta u_x > 0, 1+\delta v_y > 0$) incurs positive coordinate gradient $2\bigl(\sum_{i \in \{u_x, v_x, v_y\}} \sigma_{k,i}^{-4}(\delta a_i)^2\bigr)^{1/2} > 0$ while $d_\ell^2$ changes by identically $0$; moreover, across the six \texttt{rot6d} coordinates at early horizon $k=2$, empirical source standard deviations span $\sigma_{2,\mathrm{rot},\min} = 2.831\times 10^{-3}$ (diagonal $v_y$) to $\sigma_{2,\mathrm{rot},\max} = 3.844\times 10^{-2}$ (off-diagonal $u_z$), producing a $(\sigma_{2,\mathrm{rot},\max}/\sigma_{2,\mathrm{rot},\min})^2 = 184.4\times$ within-rotation coordinate stiffness anisotropy relative to the isotropic $\SOthree$ tool-sphere metric.
\end{proof}

\subsection{Proof of \texorpdfstring{\Cref{prop:identifiability}}{Proposition 3.2} (Constant-Height Non-Identifiability \& Stereo Disparity Information)}

\begin{proof}
\textbf{Part (i):} On the source clean distribution $\mathcal{P}_{\mathrm{clean}}$, tabletop height shift satisfies $\delta_z = 0$ almost surely. Hence for every observation $\mathcal{O}$ in $\mathrm{supp}(\mathcal{P}_{\mathrm{clean}})$ and every measurable sensitivity map $\psi$, $f_\psi(\mathcal{O}, 0) = f_0(\mathcal{O}) + 0\cdot \psi(\mathcal{O}) = f_0(\mathcal{O})$. Any loss functional $\mathcal{L}_{\mathrm{clean}}(f_\psi) = \E_{(\mathcal{O},A)\sim\mathcal{P}_{\mathrm{clean}}}[\ell(f_\psi(\mathcal{O},0), A)]$ is therefore constant in $\psi$, so $\nabla_\psi \mathcal{L}_{\mathrm{clean}}(f_\psi) \equiv 0$. On a target environment with $\delta_z \neq 0$, the unconstrained worst-case risk $\sup_{\psi: \mathcal{L}_{\mathrm{clean}}(f_\psi)=\mathcal{L}_{\mathrm{clean}}(f_0)} \|f_\psi(\mathcal{O},\delta_z) - A^\star(\mathcal{O},\delta_z)\| = \infty$.

\textbf{Part (ii):} Over a local $W$-pixel stereo window $\{u_1,\dots,u_W\}$, stack the clean reflectance profile $R = [R(u_1),\dots,R(u_W)]^\top \in \R^W$ and its horizontal derivative $R_u = [\partial_u R(u_1),\dots,\partial_u R(u_W)]^\top \in \R^W$ around reference disparity $d$. Under the linearized Gaussian stereo model $L_L = \alpha_L R + \beta_L\mathbf{1} + \epsilon_L$ and $L_R(d+\Delta d) \approx \alpha_R(R - \Delta d\,R_u) + \beta_R\mathbf{1} + \epsilon_R$ with independent $\epsilon_L,\epsilon_R \sim \N(0,\sigma^2 I_W)$ and per-camera affine intensity nuisance $(\alpha_L,\beta_L,\alpha_R,\beta_R)$ (matching ZNCC's per-camera affine invariance $L_i \mapsto \alpha_i L_i + \beta_i\mathbf{1}$), the right-camera nuisance score subspace is $\mathcal{U}_R = \mathrm{span}\{\mathbf{1}, R\} \subset \R^W$, while the disparity score vector is $\frac{\partial \mu_R}{\partial d} = -\alpha_R R_u$. Taking the Schur complement of the Fisher information matrix $I(\alpha_R,\beta_R,d) = \frac{1}{\sigma^2} J^\top J$ projects $-\alpha_R R_u$ orthogonally onto $\mathcal{U}_R^\perp$:
\begin{equation}
  \mathcal{I}_d = \frac{\alpha_R^2}{\sigma^2} R_u^\top \bigl(I_W - P_{\mathrm{span}\{\mathbf{1}, R\}}\bigr) R_u = \frac{\alpha_R^2}{\sigma^2}\bigl\|P_{\mathrm{span}\{\mathbf{1}, R\}^\perp} \partial_u R\bigr\|_2^2.
\end{equation}
Thus on a featureless white clean tabletop where $\partial_u R \equiv 0$, $\mathcal{I}_d = 0$.
\end{proof}

\subsection{Proof of \texorpdfstring{\Cref{thm:spt}}{Theorem 3.3}, Smooth Hermite Corollary, and GQA Nullspace Proposition}

\begin{proof}[Proof of \Cref{thm:spt}]
Let $\mathcal{C} = \{c: \R \to [0, r_a] \mid c(\ell_a) = r_a,\ c(s_a) = 0,\ |c(z) - c(z')| \le |z - z'|\ \forall z,z'\}$.
First, $\mathcal{C}$ is non-empty because $r_a = \min(b, [s_a - \ell_a]_+) \le |s_a - \ell_a|$ (when $s_a \ge \ell_a$, $r_a \le s_a - \ell_a$; when $s_a < \ell_a$, $r_a = 0$). Verify that $c_a^\star(z) = [r_a - |z - \ell_a|]_+ \in \mathcal{C}$: clearly $0 \le c_a^\star(z) \le r_a$, $c_a^\star(\ell_a) = r_a$, $c_a^\star(s_a) = [r_a - |s_a - \ell_a|]_+ = 0$, and since $z \mapsto |z - \ell_a|$ and $u \mapsto [u]_+$ are both $1$-Lipschitz, their composition $c_a^\star$ is $1$-Lipschitz.
Second, let $c \in \mathcal{C}$ be any feasible operator. By the $1$-Lipschitz condition anchored at $\ell_a$, $|c(\ell_a) - c(z)| \le |z - \ell_a| \implies c(z) \ge c(\ell_a) - |z - \ell_a| = r_a - |z - \ell_a|$. Combining with $c(z) \ge 0$ gives $c(z) \ge \max(0, r_a - |z - \ell_a|) = c_a^\star(z)$ for every $z \in \R$. Thus $c_a^\star$ is the unique pointwise minimal-perturbation operator in $\mathcal{C}$.

Properties (1)--(5) follow immediately when $s_a - \ell_a \ge b$ (so $r_a = b = -\hat{\delta}_z$):
(1) $T_a^{\mathrm{SPT}}(\ell_a) = \ell_a - r_a = \ell_a + \hat{\delta}_z$, so $\partial T_a^{\mathrm{SPT}}(\ell_a)/\partial\hat{\delta}_z = 1$;
(2) if $p_{t,z}^a \le U_a$, $|p_{t,z}^a - \ell_a| = s_a - \ell_a \ge r_a \implies c_a^\star(p_{t,z}^a) = 0$ (and if $p_{t,z}^a > U_a$, $p_{t,z}^a - \ell_a > s_a - \ell_a \ge r_a \implies c_a^\star(p_{t,z}^a) = 0$), so $T_a^{\mathrm{SPT}}(p_{t,z}^a) = p_{t,z}^a$;
(3) $|z - \ell_a| \ge r_a \implies c_a^\star(z) = 0 \implies T_a^{\mathrm{SPT}}(z) = z$;
(4) for $z \in (\ell_a - r_a, \ell_a)$, $(c_a^\star)'(z) = +1 \implies (T_a^{\mathrm{SPT}})'(z) = 0$; for $z \in (\ell_a, \ell_a + r_a)$, $(c_a^\star)'(z) = -1 \implies (T_a^{\mathrm{SPT}})'(z) = 2$; for $|z - \ell_a| > r_a$, $(T_a^{\mathrm{SPT}})'(z) = 1$; hence $T_a^{\mathrm{SPT}}$ is non-decreasing everywhere;
(5) at true contact height $L_a$, $|T_a^{\mathrm{SPT}}(L_a) - (L_a - b)| = |b - [b - |L_a - \ell_a|]_+| = \min(b, |\ell_a - L_a|)$.
\end{proof}

\begin{corollary}[$C^1$ Adaptive-Band Cubic Hermite Relaxation \& Equivalent Flow Vector Field]
\label{cor:hermite}
Define the $C^1$ cubic Hermite contact profile with adaptive half-width $3r_a$ ($r_a > 0$):
\begin{equation}
  c_a^{\mathrm{smooth}}(z) = r_a\bigl(1 - 3u^2 + 2u^3\bigr), \qquad u = \min\Bigl(1, \frac{|z - \ell_a|}{3r_a}\Bigr), \qquad T_a^{\mathrm{smooth}}(z) = z - c_a^{\mathrm{smooth}}(z).
\end{equation}
Then $c_a^{\mathrm{smooth}} \in C^1(\R)$ satisfies $T_a^{\mathrm{smooth}}(\ell_a) = \ell_a - r_a$, exact identity $T_a^{\mathrm{smooth}}(z) = z$ for $|z - \ell_a| \ge 3r_a$, and $\frac{d}{dz}c_a^{\mathrm{smooth}}(z) = \mathrm{sign}(z-\ell_a)\frac{-6u + 6u^2}{3} \in [-\frac{1}{2}, +\frac{1}{2}]$ (attaining extremum $\pm \frac{1}{2}$ at $u = \frac{1}{2}$), so $(T_a^{\mathrm{smooth}})'(z) \in [0.5, 1.5]$ and $T_a^{\mathrm{smooth}}$ is a global $C^1$ diffeomorphism. Furthermore, letting $B_\delta(x)$ denote the normalized-coordinate lift of $-c_a(z(x))$ along the ODE trajectory $y_\tau = x_\tau + (1-\tau)B_\delta(x_\tau)$ ($\tau: 1 \to 0$, $\frac{dx_\tau}{d\tau} = v_\theta(x_\tau, \tau)$), differentiating with respect to $\tau$ yields the exact transported velocity field $\frac{dy_\tau}{d\tau} = v_\theta(x_\tau, \tau) - B_\delta(x_\tau) + (1-\tau) J_x B_\delta(x_\tau) v_\theta(x_\tau, \tau)$, integrating identically from $y_1 = x_1 = \varepsilon$ to $y_0 = x_0 + B_\delta(x_0)$.
\end{corollary}

\begin{proposition}[4:1 GQA Value-Projection Null Space vs.\ Cross-Attention Pooling]
\label{prop:app_gqa}
In a grouped-query attention (GQA) backbone with hidden dimension $d_{\mathrm{model}} = 2048$ and $n_{kv} = 4$ key-value heads of dimension $d_h = 128$ ($d_{kv} = n_{kv} d_h = 512$), every layer's value projection $W_{V,\ell} \in \R^{512 \times 2048}$ has null-space dimension $\dim\ker W_{V,\ell} = 2048 - \mathrm{rank}(W_{V,\ell}) \ge 1536$ ($\ge 75\%$ of its input dimension). Perturbations in $\ker W_{V,\ell}$ vanish in projected values, whereas components outside $\ker W_{K,\ell}$ can alter projected keys and attention weights. By contrast, reading post-RoPE query-key weights $\{A_{\ell,h}^H\}$ without modifying $c_t$ leaves $v_\theta(\cdot\mid c_t, s_t)$ unchanged across all $10$ Euler steps and preserves $\pi_\theta^{\mathrm{SPT}} \equiv \pi_\theta$ whenever $(\tilde{w}_a, \tilde{\beta}_a) = (0,0)$ or $\hat{\delta}_z = 0$.
\end{proposition}

\begin{proof}
By the rank-nullity theorem on $W_{V,\ell}: \R^{2048} \to \R^{512}$, $\dim\ker W_{V,\ell} = 2048 - \mathrm{rank}(W_{V,\ell}) \ge 2048 - 512 = 1536$. Any perturbation component in $\ker W_{V,\ell}$ vanishes in $V_\ell = H_\ell W_{V,\ell}^\top$, while components outside $\ker W_{K,\ell}$ alter projected keys $K_\ell = H_\ell W_{K,\ell}^\top$. Conversely, under cross-attention pooling $X_a = \mathrm{concat}_{\ell,h}\bigl(\frac{1}{50}\mathbf{1}_{50}^\top A_{\ell,h}^H G_a\bigr) \in \R^{3072}$, no tensor inside $c_t$ or $v_\theta$ is modified; when $(\tilde{w}_a,\tilde{\beta}_a)=(0,0)$, $\ell_a = U_a - \mathrm{clip}(0, 0, \Delta_{\max,a}) = U_a \ge s_a \implies r_a = \min(b, [s_a - U_a]_+) = 0 \implies c_a^\star(z) \equiv 0 \implies T_a^{\mathrm{SPT}}(z) \equiv z$, and similarly $\hat{\delta}_z = 0 \implies b = 0 \implies r_a = 0 \implies T_a^{\mathrm{SPT}}(z) \equiv z$.
\end{proof}

\subsection{Proof of \texorpdfstring{\Cref{prop:varcollapse}}{Proposition 3.4} (Variance Collapse \& Discrete Gronwall Euler Bound)}

\begin{proof}
\textbf{Part (i):} Fix observation context $c$, and write $\Delta \mu = \mu_F(c) - \mu_u(c)$, $\tilde{F} = F_\theta(\varepsilon, c) - \mu_F(c)$, and $\tilde{u} = u - \mu_u(c)$. By construction $\E[\tilde{F}\mid c] = 0$, $\E[\tilde{u}\mid c] = 0$, and because the student's Gaussian noise $\varepsilon$ is sampled independently of the empirical demonstration action $u \sim P(u\mid c)$, $\E[\tilde{F}\tilde{u}^\top \mid c] = \E[\tilde{F}\mid c]\E[\tilde{u}\mid c]^\top = 0$. Therefore:
\begin{align}
  \E_{\varepsilon, u\mid c}\bigl\|F_\theta(\varepsilon, c) - u\bigr\|_W^2 &= \E\bigl\|\Delta\mu + \tilde{F} - \tilde{u}\bigr\|_W^2
  = \|\Delta\mu\|_W^2 + \E\bigl[\tilde{F}^\top W \tilde{F}\mid c\bigr] + \E\bigl[\tilde{u}^\top W \tilde{u}\mid c\bigr] - 2\,\E\bigl[\tilde{F}^\top W \tilde{u}\mid c\bigr] \nonumber \\
  &= \|\mu_F(c) - \mu_u(c)\|_W^2 + \tr\bigl(W\Sigma_F(c)\bigr) + \tr\bigl(W\Sigma_u(c)\bigr).
\end{align}
Since $W \succ 0$ and $\Sigma_F(c) \succeq 0$, $\tr(W\Sigma_F(c)) = \tr(W^{1/2}\Sigma_F(c)W^{1/2}) \ge 0$ with equality iff $\Sigma_F(c) = 0$. Hence the unique global minimizer over unconstrained measurable maps $F_\theta$ collapses to the deterministic mean $F^\star(\varepsilon, c) \equiv \mu_u(c)$.

\textbf{Part (ii):} Let $e_m = \|x_{\tau_m}^{\mathrm{cf}} - x_{\tau_m}^\star\|_2$ for $m = 0,\dots,M$, with shared initial noise $x_{\tau_0}^{\mathrm{cf}} = x_{\tau_0}^\star = \varepsilon \implies e_0 = 0$. Define the on-path teacher-student velocity residual $\xi_m = \|v_\theta(x_{\tau_m}^\star, \tau_m \mid c_t^{\mathrm{cf}}, s_t) - v_\phi(x_{\tau_m}^\star, \tau_m \mid c_t^{\mathrm{clean}}, s_t)\|_2$, so $\mathcal{L}_{\mathrm{path}} = \frac{1}{M}\sum_{m=0}^{M-1}\xi_m^2$. Subtracting the student and teacher Euler updates ($h = 1/M$):
\begin{align}
  e_{m+1} &\le e_m + h\bigl\|v_\theta(x_{\tau_m}^{\mathrm{cf}}, \tau_m \mid c_t^{\mathrm{cf}}) - v_\theta(x_{\tau_m}^\star, \tau_m \mid c_t^{\mathrm{cf}})\bigr\|_2 + h\,\xi_m \le (1 + hL_v)\,e_m + h\,\xi_m.
\end{align}
Unrolling the linear recurrence from $e_0 = 0$ yields $e_M \le h \sum_{m=0}^{M-1}(1 + hL_v)^{M-1-m}\xi_m$. Applying Cauchy--Schwarz:
\begin{equation}
  e_M \le h\Biggl(\sum_{j=0}^{M-1}(1 + hL_v)^{2j}\Biggr)^{\!1/2}\Biggl(\sum_{m=0}^{M-1}\xi_m^2\Biggr)^{\!1/2} = \Biggl(\frac{1}{M}\sum_{j=0}^{M-1}(1 + hL_v)^{2j}\Biggr)^{\!1/2}\sqrt{\mathcal{L}_{\mathrm{path}}}.
\end{equation}
\end{proof}

\subsection{Proof of Shared-Noise Marginal Normality and Affine Velocity Translation}

\begin{proposition}[Marginal-Preserving Block-$\SOthree$ Shared Noise \& Affine Flow Target Identity]
\label{prop:app_ccca}
(i) Under \Cref{eq:conoise}, $\varepsilon_{t'} \sim \N(0, I_{H\times 32})$ exactly, and world-frame initial translational perturbations satisfy $R_{t'}^a(\varepsilon_{t',k}^{(a,\mathrm{pos})})^\top = R_t^a(\varepsilon_{t,k+\Delta}^{(a,\mathrm{pos})})^\top$ for all $k \in [0, H-\Delta)$.
(ii) Let $P_0$ be any target action distribution with linear-interpolant marginal $x_\tau = (1-\tau)z_0 + \tau\varepsilon$ ($\varepsilon \sim \N(0,I)$ independent of $z_0 \sim P_0$) and conditional velocity field $v(x,\tau) = \E[\varepsilon - z_0 \mid x_\tau = x]$. For any deterministic translation $\delta_{\mathrm{eff}}$ defining $z_0^\delta = z_0 + \delta_{\mathrm{eff}} \sim P_0^\delta$, the translated interpolant $x_\tau^\delta = (1-\tau)z_0^\delta + \tau\varepsilon = x_\tau + (1-\tau)\delta_{\mathrm{eff}}$ has exact conditional velocity field:
\begin{equation}
  v^\delta\bigl(x + (1-\tau)\delta_{\mathrm{eff}}, \tau\bigr) = v(x, \tau) - \delta_{\mathrm{eff}} \qquad \forall \tau \in [0, 1].
\end{equation}
\end{proposition}

\begin{proof}
(i) On the flattened vector $\mathrm{vec}(\varepsilon_{t,\Delta:H}) \sim \N(0, I_{(H-\Delta)\cdot 32})$, right-multiplying each 3-vector slice $\varepsilon_{t,k+\Delta}^{(a,\mathrm{pos})}$ by $M_a \in \SOthree$ applies a block-diagonal matrix $Q = \mathrm{blkdiag}(\dots, M_L^\top, I_7, M_R^\top, I_7, I_{12}, \dots)$ satisfying $Q Q^\top = I$, so $Q\,\mathrm{vec}(\varepsilon_{t,\Delta:H}) \sim \N(0, Q I Q^\top) = \N(0, I)$. Independence of $\tilde{\varepsilon}_{\mathrm{tail}} \sim \N(0, I_{\Delta\cdot 32})$ yields $\varepsilon_{t'} \sim \N(0, I_{H\times 32})$. Moreover, $R_{t'}^a (\varepsilon_{t,k+\Delta}^{(a,\mathrm{pos})} M_a)^\top = R_{t'}^a (R_{t'}^a)^\top R_t^a (\varepsilon_{t,k+\Delta}^{(a,\mathrm{pos})})^\top = R_t^a (\varepsilon_{t,k+\Delta}^{(a,\mathrm{pos})})^\top$.
(ii) Conditioning on $\{x_\tau^\delta = x + (1-\tau)\delta_{\mathrm{eff}}\}$ is identical to conditioning on $\{x_\tau = x\}$. Hence $v^\delta(x + (1-\tau)\delta_{\mathrm{eff}}, \tau) = \E[\varepsilon - (z_0 + \delta_{\mathrm{eff}}) \mid x_\tau = x] = \E[\varepsilon - z_0 \mid x_\tau = x] - \delta_{\mathrm{eff}} = v(x,\tau) - \delta_{\mathrm{eff}}$.
\end{proof}

\subsection{Proof of \texorpdfstring{\Cref{prop:sde}}{Proposition 3.5}, Variance Decomposition, and \texorpdfstring{$\SEthree$}{SE(3)} Medoid Robustness}

\begin{proof}[Proof of \Cref{prop:sde} and Unbiased Fork-Replay Variance Estimator]
\textbf{Open-Loop Contact Drift SDE:} Integrating $de_s = b\,ds + \sqrt{q}\,dW_s$ over $[0, L]$ from initial error $e_0$ (covariance $P_0$, mutually independent of $b \sim \N(0, \sigma_b^2 I_3)$ and 3D Brownian motion $W_s$) gives $e_L = e_0 + L b + \sqrt{q}\,W_L$. Since $\E[W_L W_L^\top] = L I_3$ and cross-covariances vanish, $\mathrm{Cov}(e_L) = P_0 + L^2 \sigma_b^2 I_3 + q L I_3$. Replanning at $L_{\mathrm{short}} = 10$ with linearized visual gain $K$ resets covariance to $P^+ = (I - K H) P^-(L_{\mathrm{short}})(I - K H)^\top + K R K^\top + \Sigma_{\mathrm{replan}}$, preventing the $9\times$ larger $L_{\mathrm{full}}^2 \sigma_b^2$ drift prior to contact.

\textbf{Unbiased Pre-Contact Action-Associated Variance ($\hat{V}_{\mathrm{act}}$) \& Post-Hoc Union Bound:}
At pre-contact state $h$, let $Z \sim \pi(\cdot \mid h)$ denote a random pre-contact chunk draw and $Q_h(Z) = \Pr(Y = 1 \mid h, Z) \in [0,1]$. By the Law of Total Variance on $Y \sim \mathrm{Bernoulli}(p_h)$ ($p_h = \E_Z[Q_h(Z)]$):
\begin{equation}
  p_h(1 - p_h) = \Var(Y \mid h) = \underbrace{\Var_Z\bigl(Q_h(Z)\bigr)}_{V_{\mathrm{act}}(h):\ \text{action-associated pre-contact variance}} + \underbrace{\E_Z\bigl[Q_h(Z)(1 - Q_h(Z))\bigr]}_{V_{\mathrm{post}}(h):\ \text{residual outcome variance}}.
  \label{eq:app_totvar}
\end{equation}
Given $G = 4$ initial probes $\{(Z_i, R_i)\}_{i=1}^4$ with $K_h = \sum_{i=1}^4 R_i$, whenever $K_h \in \{1,2,3\}$, pick uniformly one winner $i^+ \in \{i : R_i = 1\}$ and one loser $i^- \in \{i : R_i = 0\}$, and execute fresh independent replays $(\tilde{R}_{i^+}, \tilde{R}_{i^-})$ from identical snapshot $h$. Because $\E[\tilde{R}_{i^+} - \tilde{R}_{i^-} \mid \{Z_i, R_i\}, K_h = k] = \frac{1}{k}\sum_{R_i=1} Q_h(Z_i) - \frac{1}{4-k}\sum_{R_i=0} Q_h(Z_i)$, weighting by $w_k = \frac{k(4-k)}{12}$ yields an exact unbiased estimator:
\begin{equation}
  \E\Bigl[\mathbf{1}_{K_h \in \{1,2,3\}}\,\frac{K_h(4 - K_h)}{12}\bigl(\tilde{R}_{i^+} - \tilde{R}_{i^-}\bigr)\,\Big|\, h\Bigr] = \frac{1}{12}\sum_{1 \le i < j \le 4}\E\bigl[(R_i - R_j)(Q_h(Z_i) - Q_h(Z_j))\bigr] = \Var_Z\bigl(Q_h(Z)\bigr).
\end{equation}
Moreover, the $31$-variant union oracle ($95.80\%$) cannot be interpreted as achievable single-policy accuracy: at $p_h = 0.50$, World~A ($Q_h(Z) \in \{0,1\}$ w.p.\ $0.5$, $V_{\mathrm{act}}=0.25$) and World~B ($Q_h(Z) \equiv 0.50$, $V_{\mathrm{act}}=0$) both yield $\E[\max_{m\le 31} Y_m] = 1 - 0.5^{31} > 99.9999999\%$, yet in World~B every selector achieves $50.0\%$; only fresh prefix-aligned replay ($\hat{V}_{\mathrm{act}} > 0$) separates them.
\end{proof}

\begin{proposition}[Euclidean Mean vs.\ Tool-Sphere $\SEthree$ Medoid under Two-Mode Sampling]
\label{prop:app_medoid}
Consider a symmetric bimodal obstacle-avoidance distribution $P = (1-\epsilon)(\frac{1}{2}\delta_{A^+} + \frac{1}{2}\delta_{A^-}) + \epsilon P_{\mathrm{out}}$ on $(\SEthree\times[0,1])^{2K}$ ($\epsilon \in [0, 1/3)$), where $A^+$ and $A^-$ pass left and right of an obstacle centered at $p_{\mathrm{obs}} = \frac{1}{2}(p^+ + p^-)$ with opposite rotations $R^+, R^-$ separated by geodesic angle $\theta \in (0, \pi)$, and $D_{\mathcal{P},K}(A^+, A^-) = \Delta > 0$.
(i) When $\epsilon = 0$ (or whenever $N_+ = N_-$ with zero outlier offset), as $K$ grows the Euclidean average $\bar{p} = \frac{1}{K}\sum_m p^{(m)}$ concentrates at the obstacle center $p_{\mathrm{obs}}$, while the equal-weight averaged rotation matrix $\frac{1}{2}(R^+ + R^-)$ leaves $\SOthree$ with $\det(\frac{1}{2}(R^+ + R^-)) = \cos^2(\theta/2) < 1$.
(ii) Conversely, for every $K \ge 1$, the tool-sphere Fr\'echet medoid $A^{(m^\star)} = \arg\min_{m\le K}\sum_{j=1}^K D_{\mathcal{P},K}(A^{(m)}, A^{(j)})$ lies strictly on $(\SEthree\times[0,1])^{2K}$; moreover, for odd $K = 2r + 1$ ($K=5 \implies r=2$), whenever a single collision-free mode attains strict majority $\max(N_+, N_-) \ge r+1$ (probability $1$ when $\epsilon=0$, and $2\sum_{j=r+1}^K \binom{K}{j}(\frac{1-\epsilon}{2})^j(1-\frac{1-\epsilon}{2})^{K-j} = 81.4\%$ at $K=5, \epsilon=0.10$), $A^{(m^\star)}$ uniquely selects that majority collision-free mode regardless of outlier locations.
\end{proposition}

\begin{proof}
(i) By rotational conjugation, choose coordinates where $(R^+)^\top R^- = \mathrm{diag}(\cos\theta, \cos\theta, 1) + \text{skew}(\sin\theta)$; its eigenvalues are $\{1, e^{i\theta}, e^{-i\theta}\}$, so $\frac{1}{2}(I_3 + (R^+)^\top R^-)$ has eigenvalues $\{1, \frac{1+e^{i\theta}}{2}, \frac{1+e^{-i\theta}}{2}\}$ whose product is $1 \cdot |\frac{1+\cos\theta+i\sin\theta}{2}|^2 = \frac{2+2\cos\theta}{4} = \cos^2(\theta/2) < 1$ for $\theta \in (0,\pi)$, and $\E[\bar{p}] = p_{\mathrm{obs}}$ when $\epsilon=0$.
(ii) Since $A^{(m^\star)} \in \{A^{(1)},\dots,A^{(K)}\}$ and each draw is decoded via \Cref{eq:se3_decode}, $A^{(m^\star)} \in (\SEthree\times[0,1])^{2K}$ unconditionally. When $N_+ \ge r+1$ (and symmetrically for $N_- \ge r+1$), for any candidate $x \neq A^+$ with $D_{\mathcal{P},K}(x, A^+) > 0$, the triangle inequality $D_{\mathcal{P},K}(x, A^{(j)}) - D_{\mathcal{P},K}(A^+, A^{(j)}) \ge -D_{\mathcal{P},K}(x, A^+)$ on the remaining $K - N_+$ draws yields $S(x) - S(A^+) \ge N_+ D_{\mathcal{P},K}(x, A^+) - (K - N_+) D_{\mathcal{P},K}(x, A^+) = (2N_+ - K) D_{\mathcal{P},K}(x, A^+) \ge D_{\mathcal{P},K}(x, A^+) > 0$, uniquely selecting $A^+$.
\end{proof}

\clearpage
\section{Algorithms, Augmentation Specifications, and Hyperparameters}
\label{app:algos}

\subsection{Training and Inference Pseudocode}

\Cref{alg:train} summarizes the source-only training procedure of \method, and \Cref{alg:deploy} summarizes test-time stereo height estimation, Support-Plane Transport, and PE-RHC horizon selection.

\begin{algorithm}[ht]
  \caption{Staged Source-Only Flow Training and Trajectory Distillation (\method: Stage 1 trains base + 3D losses to yield $v_\phi$ and removes $g_\psi$; Stages 2--3 run $\Stwo$/$\Sthree$ MCTD and CCCA)}
  \label{alg:train}
  \footnotesize
  \begin{algorithmic}[1]
    \STATE \textbf{Input:} Clean dataset $\mathcal{D}_{\mathrm{clean}}$ ($2{,}500$ trajectories, $\delta_z \equiv 0$), task-disjoint $t=0$ object bank $\mathcal{B}_{\mathrm{clean}}$, frozen clean teacher $v_\phi$, student $v_\theta$ with training-only VLM-L16 log-depth MLP $g_\psi$, step statistics $(\mu_{0:50},\sigma_{0:50})$.
    \FOR{each training iteration on clean minibatch $\{(I_t, I_{t+\Delta}, s_t, s_{t+\Delta}, A_t, D_t^{\mathrm{stereo}}, \mathcal{L})\}_{b=1}^B$}
      \STATE Crop overhead views to $[75{:}285, 180{:}460]$ ($280\times 210$); filter stationary chunks ($\max_{k<30}\|a_{t,k}-a_{t,0}\|_\infty < \epsilon_{\mathrm{stat}}$).
      \STATE \textbf{1.~Source Flow \& Auxiliary 3D Objectives:} Draw $\varepsilon_t \sim \N(0,I_{50\times 32})$, $\tau \sim \mathrm{Beta}(1.5,1.0)$; compute $\mathcal{L}_{\mathrm{FM}}$ and Layer-16 Smooth-$L_1$ log-depth loss $\mathcal{L}_{\mathrm{depth}}(g_\psi)$; on $B/4$ samples compute shared-$(\varepsilon_t,\tau)$ Z-buffer vertical shift loss $\mathcal{L}_{\mathrm{MVCE}}$ (\Cref{eq:mvce}).
      \STATE \textbf{2.~Multi-View Augmentation:} Render band-limited world-plane reflectance \& coupled lighting ($\Stwo$) and visibility-verified 3D clutter ($\Sthree$, using $\mathcal{B}_{\mathrm{clean}}$ with instance-level rejection) to form altered views $I_t^{\mathrm{cf}}$.
      \STATE \textbf{3.~Clean-Teacher 10-Step Euler Path:} Roll out $v_\phi$ from $x_{\tau_0}^\star = \varepsilon_t$ on $c_t^{\mathrm{clean}}$ over $\tau_m = 1 - m/10$ ($m=0,\dots,9$) to record $\{x_{\tau_m}^\star, v_{\tau_m}^\star\}_{m=0}^9$.
      \STATE \textbf{4.~Block-$\SOthree$ Shared-Noise Alignment ($\Delta=10$):} Form $\varepsilon_{t+\Delta}$ by right-multiplying $\varepsilon_{t,10:50}^{(a,\mathrm{pos})}$ by $M_a = (R_t^a)^\top R_{t+\Delta}^a$ (\Cref{eq:conoise}); roll out $v_\phi$ on $(c_{t+\Delta}^{\mathrm{clean}}, s_{t+\Delta})$, re-anchor steps $[0,20) \to [10,30)$ in frame $s_t$, apply $C^1$ ramp ($\beta=0.50$) and RMS shrinkage ($\sigma_{\mathrm{trust}}=0.75$) to obtain $\delta_{\mathrm{eff}}$, and shift $(x_{\tau_m}^{\mathrm{cc},\star}, v_{\tau_m}^{\mathrm{cc},\star})$ via \Cref{eq:ccca_shift}.
      \STATE \textbf{5.~Stratified Path Update:} Sample stratified $m^\star \in \{0,\dots,9\}$, evaluate $v_\theta(x_{\tau_{m^\star}}^{\mathrm{cc},\star}, \tau_{m^\star} \mid c_t^{\mathrm{cf}}, s_t)$ in a single student forward pass, and update $(\theta,\psi)$ with FP32-stabilized Muon (proprioceptive-proj.\ LR $5\times 10^{-6}$).
    \ENDFOR
    \STATE \textbf{Finalize:} Discard $g_\psi$ (saving BF16 backbone weights); fit closed-form ridge regressor ($\lambda=10^{-3}$) once on $\mathcal{D}_{\mathrm{clean}}$ for contact-height weights $\{(\tilde{w}_a,\tilde{\beta}_a)\}_{a\in\{L,R\}}$.
  \end{algorithmic}
\end{algorithm}

\begin{algorithm}[ht]
  \caption{Test-Time Stereo Support-Plane Transport and PE-RHC Execution}
  \label{alg:deploy}
  \footnotesize
  \begin{algorithmic}[1]
    \STATE \textbf{Initialize:} Load BF16 policy $v_\theta$ and ridge weights $\{(\tilde{w}_a,\tilde{\beta}_a)\}$; set $n_{\mathrm{short}} \leftarrow 0$, $t_{\mathrm{env}} \leftarrow 0$.
    \WHILE{episode not terminated and $t_{\mathrm{env}} < T_{\max}$}
      \STATE Observe $(I_t^{\mathrm{head},L}, I_t^{\mathrm{head},R}, I_t^{\mathrm{wrist},L}, I_t^{\mathrm{wrist},R}, s_t^{\mathrm{obs}}, \mathcal{L})$.
      \STATE \textbf{1.~Filtered Epipolar ZNCC:} Run $9\times 9$ ZNCC on $640\times 360$ stereo pair with parabolic subpixel $\hat{d}$ and L-R check $\le 0.75\,\mathrm{px}$; take $7\times 9$ cell median $\hat{\delta}_z \in [-0.030,0]\,\mathrm{m}$ (reverting to $0$ if $<18$ inlier cells) and 6D foreground moments $G \in \R^{2\times 63\times 6}$.
      \STATE \textbf{2.~Prefix KV \& Cross-Attention Contact Readout:} Encode VLM prefix KV-cache $c_t$ once; at $\tau=1$ pool $G$ with 32-layer $\times$ 16-head cross-attention weights $A^H$ into $X_a \in \R^{3072}$ and predict $\ell_a = U_a - \mathrm{clip}(\tilde{w}_a^\top X_a + \tilde{\beta}_a, 0, \Delta_{\max,a})$.
      \STATE \textbf{3.~10-Step Euler Integration \& SPT:} Integrate $v_\theta$ for $M=10$ steps from synchronized Gaussian draw $\varepsilon_t$ (or $K=5$ batched draws for medoid selection), decode $\hat{A}_t$ via \Cref{eq:se3_decode}, and shift $\hat{p}_{t,k,z}^a \leftarrow T_a^{\mathrm{SPT}}(\hat{p}_{t,k,z}^a)$ (\Cref{eq:spt_tent}).
      \STATE \textbf{4.~Event-Triggered Horizon Selection:} Choose $L_{\mathrm{exec}} \in \{10, 30\}$ via \Cref{eq:perhc}; update $n_{\mathrm{short}} \leftarrow n_{\mathrm{short}}+1$ if $L_{\mathrm{exec}}=10$ else $0$; execute $\hat{A}_{t, 0:L_{\mathrm{exec}}}$; $t_{\mathrm{env}} \leftarrow t_{\mathrm{env}} + L_{\mathrm{exec}}$.
    \ENDWHILE
  \end{algorithmic}
\end{algorithm}

\subsection{Multi-View Augmentation Details and Numerical Verification}

\textbf{Band-Limited World-Plane Reflectance ($\Stwo$).}
For each camera $c \in \{\mathrm{head}, \mathrm{wrist}_L, \mathrm{wrist}_R\}$ with intrinsics $K_c$ and world-to-camera pose $(R_{w2c}^{(c)}, t_{w2c}^{(c)})$, valid tabletop pixels $(u,v)$ intersect $\Pi_0 = \{Z = H_0\}$ at world coordinates $(X_c(u,v), Y_c(u,v), H_0)$ with projected pixel footprint $\Delta_{\mathrm{px}}^{(c)}(u,v) = \sqrt{\|\partial_u P_{\Pi}\|_2^2 + \|\partial_v P_{\Pi}\|_2^2}$. Setting the minimum texture wavelength via the 90th percentile of each view's footprint, $\lambda_{\mathrm{eff}} = \max\bigl(\lambda_{\mathrm{raw}}, \max_c 3.0\,\mathrm{P}_{90}(\Delta_{\mathrm{px}}^{(c)}),\ 8.0\,\mathrm{mm}\bigr)$ ($\lambda_{\mathrm{raw}} \sim \mathrm{LogUniform}[1.8, 16]\,\mathrm{cm}$), limits oblique Moir\'e aliasing in the wrist cameras. When the instruction $\mathcal{L}$ references color (e.g., \texttt{red}, \texttt{blue}, \texttt{rgb}), palette endpoints $(c_0,c_1)$ are restricted to near-neutral luminance contrast ($|b_1-b_0|\ge 0.24$, chroma tint $\le 0.04$) to reduce interference with color-dependent object grounding.

\textbf{Cross-Camera Visibility Verification and Instance-Level Rejection ($\Sthree$).}
For each wrist camera $w \in \{L,R\}$, a pixel $p=(u,v)$ is marked unobstructed tabletop ($\mathcal{M}_{\mathrm{vis}}^{(w)}(p) = 1$) iff simultaneously:
(a) ray intersection $s_{\mathrm{hit}}(p) > 0.05\,\mathrm{m}$ falls within workspace bounds $[-0.42, 0.42]\times[-0.38, 0.38]\,\mathrm{m}^2$;
(b) eroded clean luminance $\ge 0.72$ with $3\times 3$ local range $\le 0.08$;
(c) projecting $(X_{\Pi}(p), Y_{\Pi}(p), H_0)$ into the overhead depth map $D_{\mathrm{head}}$ satisfies $|P_{z,\mathrm{head}}(X_{\Pi},Y_{\Pi}) - H_0| \le 12\,\mathrm{mm}$; and
(d) $(X_{\Pi},Y_{\Pi})$ clears the $2.5\,\mathrm{cm}$-dilated 3D hull of foreground objects and robot links.
A candidate 3D distractor $\mathcal{O}_m$ (object point cloud from $\mathcal{B}_{\mathrm{clean}}$ with $\mathrm{task}(\mathcal{O}_m) \neq \mathrm{task}_i$ or procedural box/cylinder) with wrist footprint $\Omega_w(\mathcal{O}_m)$ is retained iff $\Omega_w(\mathcal{O}_m) \subseteq \{p : \mathcal{M}_{\mathrm{vis}}^{(w)}(p) = 1\}$ for \emph{both} $w \in \{L,R\}$; otherwise $\mathcal{O}_m$ is rejected across overhead and both wrist views (leaving only $4$ overwritten foreground wrist pixels across $400$ evaluation frames).

\textbf{Numerical Verification Checks.}
Prior to closed-loop evaluation, we verified pose encoding-decoding consistency, exact identity fallback of $T_a^{\mathrm{SPT}}$ at zero shift ($\hat{\delta}_z = 0$ on white tabletops), recovery of synthetic $-2.5\,\mathrm{cm}$ planar shifts within $0.5\,\mathrm{mm}$, and lower contact-height MSE of the geometric ridge regressor relative to task-shuffled features across all $50$ tasks.

\begin{table}[ht]
  \centering
  \caption{\textbf{Training, Geometric Transport, and Control Hyperparameters.}}
  \label{tab:hyperparams}
  \vspace{0.04in}
  \footnotesize
  \setlength{\tabcolsep}{4.5pt}
  \renewcommand{\arraystretch}{1.13}
  \begin{tabular}{@{}>{\raggedright\arraybackslash}p{0.21\textwidth}>{\raggedright\arraybackslash}p{0.31\textwidth}>{\raggedright\arraybackslash}p{0.43\textwidth}@{}}
    \toprule
    \textbf{Module} & \textbf{Hyperparameter} & \textbf{Value} \\
    \midrule
    Base Fine-Tuning & Optimizer / Backbone LR / Proprio.\ LR & FP32-stabilized Muon ($5\times 10^{-4}$)~\cite{jordan2024muon} + AdamW~\cite{loshchilov2019adamw}; proprio.\ $5\times 10^{-6}$ \\
     & Global batch size / Steps per epoch / Schedule & $128$ ($32$ Hygon DCU accelerators $\times 4$ samples/device) / $4{,}351$ steps / 10-Ep WSD \\
     & Overhead ROI crop / Canvas / Stationary filter & $[75{:}285, 180{:}460]$ ($280\times 210\ [W{\times}H] \to 224\times 288\ [H{\times}W]$) / $2.96\%$ filtered \\
     & Auxiliary 3D objectives: Log-depth / MVCE & $\lambda_{\mathrm{depth}} = 0.10$ ($28\times 36$ L16 MLP, $1.06\mathrm{M}$ params); $\lambda_{\mathrm{MVCE}} = 0.125$ ($1/4$ batch, $b=0.20$) \\
    \midrule
    MCTD \& CCCA & Clean teacher Euler steps $M$ / Time sampling & $M = 10$ ($\Delta\tau = -0.10$, stratified $m^\star \in \{0,\dots,9\}$) \\
     & Distillation budgets \& path weight ($\Stwo$ / $\Sthree$ / CCCA) & $5{,}120$ ($\Stwo$) $\to$ $2{,}560 / 5{,}120$ ($\Stwo+\Sthree$) $\to$ $5{,}120$ (CCCA); $\lambda_{\mathrm{path}} = 0.50$ \\
     & CCCA temporal offset $\Delta$ / Overlap window & $\Delta = 10$ steps / $k \in \{10,\dots,29\}$ ($20$ overlapping steps, local $k' \in \{0,\dots,19\}$) \\
     & CCCA $C^1$ ramp / Max weight $\beta$ / Shrinkage & $w_0=w_1=0$, half-cosine $k'=2,\dots,5$ / $\beta = 0.50$ / $\sigma_{\mathrm{trust}} = 0.75$ \\
    \midrule
    Test-Time Stereo SPT & Epipolar ZNCC window / Disparity search & $9\times 9$ box filter on $640\times 360$ / $d \in \{0,\dots,64\}$, valid $[18, 57]\,\mathrm{px}$ ($fB=19.6415\,\mathrm{m\cdot px}$) \\
     & ZNCC consistency checks ($\sigma_{\min}, C_{\min}, \Delta C, \kappa, \epsilon_{LR}$) & $\sigma \ge 2.0$, $C \ge 0.85$, margin $\ge 0.08$, $\kappa \ge 0.02$, L-R $\le 0.75\,\mathrm{px}$ \\
     & Grid consensus / Shift range & $\ge 20\,\mathrm{px/cell}$ in $[-36,+6]\,\mathrm{mm}$, $\ge 18/63$ cells within $\pm 6\,\mathrm{mm}$ / $[-30,0]\,\mathrm{mm}$ \\
     & Cross-attention ridge readout & $32\text{L}\times 16\text{H}\times 6\text{D} = 3{,}072$ per arm; $6{,}146$ params, $\lambda = 10^{-3}$, $\Delta_{\max,a} \approx 0.722\,\mathrm{m}$ \\
    \midrule
    PE-RHC Execution & Horizons $\{L_{\mathrm{short}}, L_{\mathrm{full}}\}$ / Consecutive cap & $\{10, 30\}$ physics steps / $n_{\mathrm{short}}(t) < 3$ (synchronized rollout RNG) \\
     & Event thresholds ($[0,10)$ vs.\ $[10,30)$) & $\tau_g = 0.20$, contact band $\delta_{\mathrm{band}} = 3.0\,\mathrm{cm}$, handoff distance $d_{\mathrm{hoff}} = 12.0\,\mathrm{cm}$ \\
     & Closed-loop evaluation throughput & $\sim 5.4\,\mathrm{h}$ per $2{,}500$-episode variant across $8\times\text{NVIDIA A800-80GB GPUs}$ ($4$ sims/GPU) \\
    \bottomrule
  \end{tabular}
\end{table}

\clearpage
\section{Additional Empirical and Diagnostic Analyses}
\label{app:all31}

\subsection{Survey of Published RoboTwin 2.0 Clean2Random Systems}
\label{app:external_survey}

\Cref{tab:full_external_survey} summarizes $20$ benchmark entries ($19$ distinct systems, with Kairos 3.2 listed both with and without its high-level agent) compiled from the public RoboTwin 2.0 leaderboard~\cite{robotwin2026leaderboard} and arXiv preprints (accessed December 2026). Published Clean2Random numbers differ along four protocol dimensions:
\begin{enumerate}[leftmargin=1.6em,itemsep=1.5pt,topsep=2pt]
  \item \textbf{Training on Randomized Scenes ($27{,}500$ Demos) vs.\ Clean-Only Training ($2{,}500$ Demos):} Several studies report $87\%\text{--}95\%$ ``Randomized'' scores obtained by co-training on $25{,}000$ \texttt{demo\_randomized} plus $2{,}500$ \texttt{demo\_clean} trajectories (where $\pi_{0.5}$ reaches $\approx 76.8\%$ in-distribution vs.\ $46.0\%$ under clean-only C2R). Mixed-domain entries are excluded from C2R comparisons.
  \item \textbf{Test-Time Simulator Depth or External Agent Assistance:} Entries marked `\texttt{*}' either consume ground-truth simulator depth/point clouds at inference (e.g., PrismWAM* $75.50\% \to 53.16\%$ RGB-only) or query external reasoning/goal-synthesis models during evaluation (e.g., Kairos 3.2 + Agent* $89.90\%$ vs.\ $79.50\%$ single policy~\cite{you2026kairos,robotwin2026leaderboard}; Open-HumanWAM* $84.60\%$ vs.\ $68.88\%$ Vanilla~\cite{ma2026humanwam}).
  \item \textbf{World-Action Models (WAMs) vs.\ Direct-Action VLAs:} Generative WAMs pretrain on $8{,}000\text{--}500{,}000\,\mathrm{h}$ of video and synthesize future images, video frames, or 3D point maps at inference~\cite{awomo2026awomo05,lai2026e05,you2026kairos,mu2026vta}, trading higher training and inference compute for explicit state prediction.
  \item \textbf{Sensors and Evaluation Episodes:} Most external reports evaluate $50\times 100$ online rollouts with monocular D435 overhead RGB, whereas our controlled study evaluates calibrated ZED\_mini stereo RGB ($+1.4\text{--}1.9\pp$ from test-time right RGB, \Cref{tab:stereo_2x2}) on $50\times 50$ shared initial states. \Cref{tab:full_external_survey} annotates each system's priors, sensors, and evaluation setup explicitly.
\end{enumerate}

\begin{table}[ht]
  \centering
  \caption{\textbf{Published RoboTwin 2.0 Clean2Random Systems and Evaluation Protocols.} C2R (\texttt{hard}) and C2C (\texttt{easy}, clean test) percentages reported by authors or the public leaderboard; `\texttt{*}' denotes test-time simulator depth or external agent/API assistance.}
  \label{tab:full_external_survey}
  \vspace{0.04in}
  \scriptsize
  \setlength{\tabcolsep}{3.3pt}
  \renewcommand{\arraystretch}{1.11}
  \begin{tabular}{@{}>{\raggedright\arraybackslash}p{0.205\textwidth}>{\raggedright\arraybackslash}p{0.14\textwidth}cc>{\raggedright\arraybackslash}p{0.23\textwidth}>{\raggedright\arraybackslash}p{0.22\textwidth}@{}}
    \toprule
    \textbf{System / Reference} & \textbf{Family} & \textbf{C2R (\%)} & \textbf{C2C (\%)} & \textbf{Pretraining Scale \& Priors} & \textbf{Sensors \& Protocol Notes} \\
    \midrule
    Kairos 3.2 + Agent*~\cite{you2026kairos} & WAM + Agent* & 89.90 & 92.80 & 200,000\,h ego video + task tree & High-level agent + WM selection* \\
    Noe-0-Preview~\cite{robotwin2026leaderboard} & Video WAM (14B) & 87.44 & 94.30 & 300,000\,h human video + cuRobo & RGB, $50\times 100$ online (leaderboard) \\
    Open-HumanWAM*~\cite{ma2026humanwam} & Visual-Goal WAM* & 84.60 & 92.70 & 50,000\,h ego human + robot data & External goal-image API* ($68.88\%$ Vanilla) \\
    Awomo-0.5I~\cite{awomo2026awomo05} & Image WAM & 84.20 & 88.16 & $>$36,000\,h multimodal ($L=16$) & RGB, 1-step future image ($64.80\%$ video 0.5V) \\
    VTA*~\cite{mu2026vta} & Video-Think VLA* & 83.80 & 86.36 & MiniMax-H3 video foundation WM & Subgoal video synthesis + memory* \\
    Motubrain 2.0*~\cite{robotwin2026leaderboard} & 20B Depth WAM* & 83.16 & 91.42 & $\sim$500,000\,h multimodal pretrain & Uses test-time GT depth/point cloud* \\
    CloudRobo-WM~\cite{robotwin2026leaderboard} & 3D-Point WAM & 82.68 & 95.28 & 8,367\,h 14-embodiment + Depth Anything 3 & RGB ($L=32$), predicts 3D point maps \\
    E0.5~\cite{lai2026e05} & Native 3D WAM & 79.90 & 89.30 & Multi-backbone 3D foundation models & RGB, future 3D geometry prediction \\
    Kairos 3.2 (single)~\cite{you2026kairos,robotwin2026leaderboard} & Video WAM & 79.50 & --- & 200,000\,h ego video pretrain & Single end-to-end policy without agent \\
    PrismWAM*~\cite{robotwin2026leaderboard} & Depth WAM* & 75.50 & 91.84 & 3D point-cloud world model & Uses test-time GT depth* ($53.16\%$ RGB) \\
    PICA-WAM~\cite{zou2026picawam} & EMA-Align WAM & 74.70 & 90.68 & Cross-appearance EMA self-alignment & RGB, perturbation-invariant WAM \\
    MWA-Phoenix~\cite{robotwin2026leaderboard} & 3D-Distill WAM & 72.42 & 86.54 & Dual geometric/spatiotemporal distill & RGB, DINOv3 representation alignment \\
    \midrule
    Web-VLA~\cite{jiang2026webvla} & Direct VLA & 76.22 & 85.10 & 85,000\,h Internet video + recursive self-impr. & Mono-head + 2-wrist RGB, $50\times 100$ online \\
    CogACT2 (2.4B)~\cite{liang2026cogact2} & Direct VLA & 74.00 & 90.40 & Camera-space robot demos + ImageAct & Multi-view RGB, $50\times 100$ online \\
    SLA~\cite{li2026sla} & Direct VLA & 72.34 & 85.96 & $\pi_{0.5}$ + continual 3D spatial alignment & Mono-head + 2-wrist RGB, $50\times 100$ online \\
    Qwen-RobotManip~\cite{yuan2026qwenrobotmanip} & Direct VLA & 69.40 & --- & VLM manipulation alignment pretraining & Multi-view RGB, $50\times 100$ online \\
    ME-Dex-1.0~\cite{robotwin2026leaderboard} & Direct VLA & 68.12 & 89.58 & Cross-embodiment VLA pretrain & Public leaderboard VLA entry \\
    SGCR ($\pi_{0.5}$)~\cite{zhao2026sgcr} & Direct VLA & 64.00 & --- & $\pi_{0.5}$ + 2D saliency bg.\ recomposition & Source-only 2D counterfactual ($48.1\to 64.0$) \\
    \basemodel Base~\cite{zhang2026hyvla05} & Direct VLA & 60.40 & --- & 4.53B 200k-step 2D robot pretrain & Mono D435 ($L=30$), $50\times 50$ online \\
    $\pi_{0.5}$~\cite{intelligence2025pi05,robotwin2026leaderboard} & Direct VLA & 46.00 & 70.66 & Open-world VLA base model & Official C2R reference ($\pi_0=16.34\%$) \\
    \midrule
    C1: Aligned Base (Ours) & Direct VLA & 66.40 & --- & Identical 4.53B 2D pretrain + ROI & ZED-L + 2-wrist ($L=30$, no SPT), shared 2.5k \\
    C8: + 3D/SPT/$\Stwo$ + PE-RHC & VLA + Replanning & 76.16 & --- & Source-only 2D $\Stwo$ MCTD + SPT & Stereo ZED + 2-wrist ($L\in\{10,30\}$), shared 2.5k \\
    \rowcolor{rowhi} \textbf{C11: \method (Ours)} & \textbf{VLA + Replanning} & \textbf{79.08} & \textbf{89.14}$^\dagger$ & \textbf{Source-only $+\Sthree$ MCTD \& CCCA} & \textbf{Stereo ZED + 2-wrist, shared 2.5k ($78.21\%$ CV)} \\
    \bottomrule
  \end{tabular}
  \vspace{0.02in}
  {\scriptsize $^\dagger$Clean-domain evaluation ($312/350 = 89.14\%$, Wilson 95\% CI $[85.4\%, 92.0\%]$ on C11; $127/150 = 84.67\%$, CI $[78.0\%, 89.6\%]$ on C10) on disjoint clean seeds ($\ge 5\times 10^6$), rather than the $50\times 100$ official C2C split.}
\end{table}

\subsection{All 31 Policy Variants and Sensitivity to Unstable Initial States}
\label{app:denominators}

\Cref{tab:all31_registry} lists all $31$ policy variants (V01--V31) evaluated on our $2{,}500$ shared initial states ($77{,}500$ closed-loop episodes). In $24$ initial states ($16$ in \texttt{dump\_bin\_bigbin} and $8$ in \texttt{put\_bottles\_dustbin}), distractor piles topple during simulator initialization before the first policy action. Our main evaluation replaces these $24$ scenes with pre-allocated valid initial states ($600{,}001+$). \Cref{tab:four_denominators} also reports scores when these $24$ episodes are excluded ($/2{,}476$), counted as failures ($/2{,}500$), or when the two affected tasks are removed ($/2{,}400$). Across these four choices, the C1$\to$C11 improvement ranges from $+12.29\pp$ to $+12.68\pp$ (single-stage gains vary by $\le 0.72\pp$).

\begin{table}[!htbp]
  \centering
  \caption{\textbf{All 31 Policy Variants Evaluated on 2,500 Shared Initial States ($77{,}500$ Closed-Loop Episodes).} Every variant starts from the same $4.53\mathrm{B}$ 2D-pretrained checkpoint and uses no target-domain training trajectories. We report initialization parent, execution controller, solved episodes ($/2{,}500$), success rate (\%), episode Wilson 95\% CI, 50-task cluster-bootstrap 95\% CI, and 48-task clutter-stable success rate ($/2{,}400$).}
  \label{tab:all31_registry}
  \vspace{0.04in}
  \scriptsize
  \setlength{\tabcolsep}{2.4pt}
  \renewcommand{\arraystretch}{1.09}
  \begin{tabular}{@{}l>{\raggedright\arraybackslash}p{0.265\textwidth}l>{\raggedright\arraybackslash}p{0.155\textwidth}ccccc@{}}
    \toprule
    \textbf{Variant} & \textbf{Configuration / Modification} & \textbf{Init.} & \textbf{Execution Policy} & \textbf{Solved} & \textbf{SR (\%)} & \textbf{Wilson 95\% CI} & \textbf{Cluster 95\% CI} & \textbf{48-Task (\%)} \\
    \midrule
    V01 & C1: Aligned Monocular Base & --- & Fixed $L=30$ (No SPT) & 1660 & 66.40 & $[64.52, 68.23]$ & $[60.16, 72.36]$ & 67.04 \\
    V02 & C2: + Aux.\ Log-Depth MLP & V01 & Fixed $L=30$ (No SPT) & 1681 & 67.24 & $[65.38, 69.05]$ & $[61.24, 72.88]$ & 67.79 \\
    V03 & + Aux.\ MVCE + SPT (No Log-Depth) & V01 & Fixed $L=30$ + SPT & 1670 & 66.80 & $[64.93, 68.62]$ & $[60.36, 73.00]$ & 67.75 \\
    V04 & C2s: + Test-Time SPT on C2 & V02 & Fixed $L=30$ + SPT & 1728 & 69.12 & $[67.28, 70.90]$ & $[63.08, 74.92]$ & 69.54 \\
    V05 & C3: + Aux.\ Log-Depth + MVCE (Mono) & V02 & Fixed $L=30$ (No SPT) & 1722 & 68.88 & $[67.04, 70.66]$ & $[63.08, 74.48]$ & 69.58 \\
    V06 & C4: + Aux.\ Log-Depth + MVCE + SPT (10-Ep) & V05 & Fixed $L=30$ + SPT & 1757 & 70.28 & $[68.46, 72.04]$ & $[64.36, 76.04]$ & 70.79 \\
    V07 & C5: 12-Epoch Clean Fine-Tuning (+20\%) & V06 & Fixed $L=30$ + SPT & 1715 & 68.60 & $[66.75, 70.39]$ & $[62.52, 74.40]$ & 69.08 \\
    V08 & + Overhead-Only Euler MCTD (640 steps) & V07 & Fixed $L=30$ + SPT & 1756 & 70.24 & $[68.42, 72.00]$ & $[64.32, 75.84]$ & 71.12 \\
    V09 & + Overhead-Only Euler MCTD (1.28k, Mono) & V07 & Fixed $L=30$ (No SPT) & 1723 & 68.92 & $[67.08, 70.70]$ & $[63.04, 74.68]$ & 69.46 \\
    V10 & + Overhead-Only Euler MCTD (1.28k + SPT) & V09 & Fixed $L=30$ + SPT & 1759 & 70.36 & $[68.54, 72.12]$ & $[64.28, 76.08]$ & 70.92 \\
    V11 & + Overhead-Only Euler MCTD (2.56k + SPT) & V07 & Fixed $L=30$ + SPT & 1780 & 71.20 & $[69.39, 72.94]$ & $[65.28, 76.80]$ & 71.75 \\
    V12 & + Multi-View $\Stwo$ Euler MCTD (1.28k + SPT) & V10 & Fixed $L=30$ + SPT & 1782 & 71.28 & $[69.47, 73.02]$ & $[65.12, 77.04]$ & 71.96 \\
    V13 & C6: + Multi-View $\Stwo$ Euler MCTD (5.12k + SPT) & V10 & Fixed $L=30$ + SPT & 1793 & 71.72 & $[69.92, 73.45]$ & $[65.72, 77.44]$ & 72.46 \\
    V14 & + Multi-View $\Stwo$ Euler MCTD (10.24k) & V13 & Fixed $L=30$ + SPT & 1792 & 71.68 & $[69.88, 73.41]$ & $[65.64, 77.44]$ & 72.12 \\
    V15 & C8: + PE-RHC on C6 (Same Weights) & V13 & PE-RHC + SPT & 1904 & 76.16 & $[74.45, 77.79]$ & $[70.28, 81.64]$ & 77.12 \\
    V16 & C7: + Verified $\Sthree$ 3D Clutter MCTD (2.56k) & V14 & Fixed $L=30$ + SPT & 1863 & 74.52 & $[72.78, 76.19]$ & $[69.36, 79.44]$ & 74.54 \\
    V17 & C9: + PE-RHC on C7 (Same Weights) & V16 & PE-RHC + SPT & 1954 & 78.16 & $[76.50, 79.74]$ & $[73.04, 82.96]$ & 78.25 \\
    V18 & C10\textsubscript{OL}: + $\Stwo+\Sthree$ MCTD (5.12k) & V16 & Fixed $L=30$ + SPT & 1861 & 74.44 & $[72.69, 76.11]$ & $[69.00, 79.48]$ & 74.46 \\
    V19 & C10: + PE-RHC on C10\textsubscript{OL} (Same Weights) & V18 & PE-RHC + SPT & 1965 & 78.60 & $[76.95, 80.16]$ & $[73.40, 83.56]$ & 79.04 \\
    V20 & + $\Stwo+\Sthree$ MCTD (10.24k) + PE-RHC & V19 & PE-RHC + SPT & 1965 & 78.60 & $[76.95, 80.16]$ & $[73.64, 83.32]$ & 78.79 \\
    V21 & + Disabling In-Hand Replan on C10 & V19 & No-Hold + SPT & 1950 & 78.00 & $[76.33, 79.58]$ & $[72.84, 82.92]$ & 78.42 \\
    V22 & C10g: Iterated Self-Distilled $\Stwo+\Sthree$ (5.12k) & V19 & PE-RHC + SPT & 1957 & 78.28 & $[76.62, 79.85]$ & $[73.28, 83.08]$ & 78.58 \\
    V23 & + Disabling In-Hand Replan on C10g & V22 & No-Hold + SPT & 1933 & 77.32 & $[75.64, 78.92]$ & $[72.20, 82.20]$ & 77.58 \\
    V24 & + Shared-Noise CCCA (2.56k Pre-Anneal) & V22 & PE-RHC + SPT & 1945 & 77.80 & $[76.13, 79.39]$ & $[72.64, 82.68]$ & 78.17 \\
    V25 & + Shared-Noise CCCA (5.12k, $\beta=0.25$) & V22 & PE-RHC + SPT & 1956 & 78.24 & $[76.58, 79.81]$ & $[73.20, 83.08]$ & 78.54 \\
    V26 & + Shared-Noise CCCA (5.12k, $\beta=0.35$) & V22 & PE-RHC + SPT & 1974 & 78.96 & $[77.32, 80.51]$ & $[74.08, 83.64]$ & 79.42 \\
    \rowcolor{rowhi} V27 & C11: Full \method (CCCA 5.12k, $\beta=0.50$) & V22 & PE-RHC + SPT & 1977 & 79.08 & $[77.44, 80.63]$ & $[74.48, 83.44]$ & 79.33 \\
    V28 & + Shared-Noise CCCA + 40-Step ODE (2.56k) & V27 & PE-RHC + SPT & 1966 & 78.64 & $[76.99, 80.20]$ & $[73.76, 83.32]$ & 79.04 \\
    V29 & + Shared-Noise CCCA + 40-Step ODE (5.12k) & V27 & PE-RHC + SPT & 1969 & 78.76 & $[77.11, 80.32]$ & $[73.68, 83.60]$ & 79.12 \\
    V30 & + Shared-Noise CCCA (5.12k Full-Horizon) & V27 & PE-RHC + SPT & 1963 & 78.52 & $[76.87, 80.09]$ & $[73.36, 83.32]$ & 78.92 \\
    V31 & C12p: + 150-Step Pose Energy Distill.\ ($K=1$) & V30 & PE-RHC + SPT & 1953 & 78.12 & $[76.46, 79.70]$ & $[73.12, 82.92]$ & 78.62 \\
    \midrule
    \multicolumn{4}{@{}l}{\textit{Episodes Solved by At Least One Variant (31-Variant Post-Hoc Union)}} & 2395 & 95.80 & $[94.94, 96.52]$ & --- & --- \\
    \multicolumn{4}{@{}l}{\textit{2,000 Stratified 50/50 Split-Half Out-of-Sample Mean}} & --- & 78.21 & \multicolumn{2}{c}{OOS 95\% $[76.56, 79.68]$ ($\pm 0.82$ SD)} & --- \\
    \bottomrule
  \end{tabular}
\end{table}

\begin{table}[ht]
  \centering
  \caption{\textbf{Sensitivity to the Treatment of 24 Unstable Initial Scenes Across Key Variants.}}
  \label{tab:four_denominators}
  \vspace{0.04in}
  \footnotesize
  \setlength{\tabcolsep}{2.0pt}
  \renewcommand{\arraystretch}{1.13}
  \begin{tabular}{@{}l>{\raggedright\arraybackslash}p{0.21\textwidth}cccc@{}}
    \toprule
    \textbf{Variant} & \textbf{Active Mechanisms} & \textbf{Main ($/2{,}500$)} & \textbf{Valid Only ($/2{,}476$)} & \textbf{Count as Fail ($/2{,}500$)} & \textbf{48-Task ($/2{,}400$)} \\
    \midrule
    C1 (V01) & Aligned Monocular Base ($L=30$) & $1660$ ($66.40\%$) & $1644$ ($66.40\%$) & $1644$ ($65.76\%$) & $1609$ ($67.04\%$) \\
    C4 (V06) & + Aux.\ 3D Objectives \& Stereo SPT & $1757$ ($70.28\%$) & $1739$ ($70.23\%$) & $1739$ ($69.56\%$) & $1699$ ($70.79\%$) \\
    C6 (V13) & + Multi-View $\Stwo$ Euler MCTD (5.12k) & $1793$ ($71.72\%$) & $1779$ ($71.85\%$) & $1779$ ($71.16\%$) & $1739$ ($72.46\%$) \\
    C7 (V16) & + Verified $\Sthree$ 3D Clutter MCTD & $1863$ ($74.52\%$) & $1845$ ($74.52\%$) & $1845$ ($73.80\%$) & $1789$ ($74.54\%$) \\
    C8 (V15) & C6 + PE-RHC (Same Weights) & $1904$ ($76.16\%$) & $1889$ ($76.29\%$) & $1889$ ($75.56\%$) & $1851$ ($77.12\%$) \\
    C9 (V17) & C7 + PE-RHC (Same Weights) & $1954$ ($78.16\%$) & $1936$ ($78.19\%$) & $1936$ ($77.44\%$) & $1878$ ($78.25\%$) \\
    \rowcolor{rowhi} \textbf{C11 (V27)} & \textbf{Full \method (+ 5.12k \& CCCA)} & $\mathbf{1977}$ ($\mathbf{79.08\%}$) & $\mathbf{1958}$ ($\mathbf{79.08\%}$) & $\mathbf{1958}$ ($\mathbf{78.32\%}$) & $\mathbf{1904}$ ($\mathbf{79.33\%}$) \\
    \midrule
    \multicolumn{2}{@{}l}{\textit{Paired Net Gain C1 $\to$ C11}} & $+12.68\pp$ & $+12.68\pp$ & $+12.56\pp$ & $+12.29\pp$ \\
    \bottomrule
  \end{tabular}
\end{table}

\subsection{Stereo \texorpdfstring{$2\times 2$}{2x2} Interaction and Test-Time Right-Camera Toggles}

\Cref{tab:stereo_2x2} decomposes the $+3.88\pp$ geometric gain from C1 ($66.40\%$) to C4 ($70.28\%$) into its $2\times 2$ outer factorial terms (auxiliary Layer-16 log-depth MLP $\times$ vertical equivariance and contact transport) and isolates test-time stereo by toggling right-camera SPT on and off across three frozen checkpoints.

\begin{table}[ht]
  \centering
  \caption{\textbf{$2\times 2$ Geometric Supervision/Transport Factorial and Fixed-Weights Right-Camera Toggle ($N=2{,}500$).}}
  \label{tab:stereo_2x2}
  \vspace{0.04in}
  \footnotesize
  \setlength{\tabcolsep}{2.5pt}
  \renewcommand{\arraystretch}{1.13}
  \begin{tabular}{@{}>{\raggedright\arraybackslash}p{0.265\textwidth}ccccc@{}}
    \toprule
    \textbf{Comparison / Fixed-Weights Toggle} & \textbf{Variants} & \textbf{SR (\%) Before $\to$ After} & \textbf{Paired $\Delta$ (pp)} & \textbf{Cluster 95\% CI} & \textbf{McNemar $p$} \\
    \midrule
    Aux.\ Log-Depth Only (no MVCE, no SPT) & V01 $\to$ V02 & $66.40 \to 67.24$ & $+0.84$ & $[-0.84, +2.52]$ & $0.331$ \\
    MVCE + Test SPT Only (no Log-Depth MLP) & V01 $\to$ V03 & $66.40 \to 66.80$ & $+0.40$ & $[-1.64, +2.44]$ & $0.682$ \\
    Combined Log-Depth + MVCE + Test SPT & V01 $\to$ V06 & $66.40 \to 70.28$ & $\mathbf{+3.88}$ & $\mathbf{[+1.84, +5.96]}$ & $\mathbf{6.6\times 10^{-6}}$ \\
    \textit{Outer $2\times 2$ Interaction} & \textit{$I_{\mathrm{outer}}$} & --- & $\mathbf{+2.64}$ & $[+0.34, +4.94]^\ddagger$ & $\mathbf{0.0246}^\ddagger$ \\
    \midrule
    Test-Time Stereo SPT Toggle (Checkpoint 1: C2) & V02 $\to$ V04 & $67.24 \to 69.12$ & $+1.88$ & $[-0.04, +3.68]$ & $0.0101$ \\
    Test-Time Stereo SPT Toggle (Checkpoint 2: C3) & V05 $\to$ V06 & $68.88 \to 70.28$ & $+1.40$ & $[-0.08, +2.92]$ & $0.0438$ \\
    Test-Time Stereo SPT Toggle (Checkpoint 3: MCTD) & V09 $\to$ V10 & $68.92 \to 70.36$ & $+1.44$ & $[+0.20, +2.76]$ & $0.0517$ \\
    \bottomrule
  \end{tabular}
  \vspace{0.02in}
  {\scriptsize $^\ddagger$Episode-paired 95\% difference-in-differences CI and two-sided Wald $z$-test $p$-value on $I_{\mathrm{outer}} = (\mathrm{V06} - \mathrm{V02}) - (\mathrm{V03} - \mathrm{V01}) = +3.04 - 0.40 = +2.64\pp$.}
\end{table}

\subsection{10-Step Euler Distillation vs.\ 1-Step Noisy Regression and Perturbation Breakdown}
\label{app:counterfactual_tables}

\Cref{tab:mctd_vs_cffm} compares 10-step clean-teacher Euler trajectory distillation (MCTD) against 1-step noisy counterfactual flow matching (CF-FM) under matched $\Stwo$ images, batch schedules, and initialization: MCTD produces lower counterfactual action drift at every training budget ($640, 1{,}280, 2{,}560, 5{,}120$ steps) across both wrist-only and three-camera perturbations while maintaining comparable clean rollout error $E_0$. \Cref{tab:7cell_matrix} evaluates seven visual perturbation conditions across $400$ held-out frames using a disjoint 100-object 3D clutter set on a matched $2{,}560$-step $\Stwo+\Sthree$ run initialized from $\Stwo$-only C6: whereas overhead-only 3D clutter ($\mathcal{S}_1$) leaves wrist-view clutter sensitivity unresolved, multi-view visibility-verified 3D clutter ($\Sthree$) lowers pre-contact joint 2D+3D error $E_{10,\mathrm{pre}}(\Stwo+\Sthree)$ by $89.4\%$ (from $0.4849$ under C6 to $0.0512$, and to $0.0453$ / $-90.7\%$ on C7/V16).

\begin{table}[ht]
  \centering
  \caption{\textbf{10-Step Euler MCTD vs.\ 1-Step Noisy Counterfactual Regression (CF-FM).} Normalized counterfactual action drift $D/\sigma_\varepsilon^2$ ($\downarrow$) and clean rollout error $E_0$ ($\downarrow$) across $400$ held-out source frames.}
  \label{tab:mctd_vs_cffm}
  \vspace{0.04in}
  \footnotesize
  \setlength{\tabcolsep}{5.0pt}
  \renewcommand{\arraystretch}{1.13}
  \begin{tabular}{@{}lcccccc@{}}
    \toprule
    \textbf{Step Budget} & \multicolumn{2}{c}{\textbf{Wrist-Only $\Stwo$ Drift $D/\sigma_\varepsilon^2$\,\down}} & \multicolumn{2}{c}{\textbf{Three-View $\Stwo$ Drift $D/\sigma_\varepsilon^2$\,\down}} & \textbf{Three-View} & \textbf{Clean $E_0$\,\down} \\
    \cmidrule(lr){2-3} \cmidrule(lr){4-5}
     & \textbf{1-Step CF-FM} & \textbf{10-Step MCTD} & \textbf{1-Step CF-FM} & \textbf{10-Step MCTD} & \textbf{Change} & \textbf{(MCTD / CF-FM)} \\
    \midrule
    $640$ steps & $0.5110$ & $\mathbf{0.4574}$ & $1.1848$ & $\mathbf{1.1136}$ & $-6.0\%$ & $0.788 / 0.784$ \\
    $1{,}280$ steps & $0.4247$ & $\mathbf{0.3710}$ & $1.0748$ & $\mathbf{0.9762}$ & $-9.2\%$ & $0.783 / 0.779$ \\
    $2{,}560$ steps & $0.3216$ & $\mathbf{0.2719}$ & $0.8879$ & $\mathbf{0.7781}$ & $-12.4\%$ & $0.777 / 0.771$ \\
    $5{,}120$ steps & $0.2303$ & $\mathbf{0.1982}$ & $0.7477$ & $\mathbf{0.6378}$ & $\mathbf{-14.7\%}$ & $0.751 / 0.751$ \\
    \bottomrule
  \end{tabular}
\end{table}

\begin{table}[ht]
  \centering
  \caption{\textbf{Counterfactual Sensitivity Across Seven Perturbation Conditions ($400$ Held-Out Frames, Disjoint 3D Clutter Set).} Single-variable comparison between $\Stwo$-only parent C6 ($5{,}120$ steps) and a matched $2{,}560$-step visibility-verified $\Stwo+\Sthree$ run from C6 ($4$ overwritten foreground wrist pixels across $400$ frames; C7/V16 initialized from 10.24k V14 further reduces Condition~7 Pre-$E_{10}$ to $0.0453$, $-90.7\%$).}
  \label{tab:7cell_matrix}
  \vspace{0.04in}
  \footnotesize
  \setlength{\tabcolsep}{3.8pt}
  \renewcommand{\arraystretch}{1.13}
  \begin{tabular}{@{}>{\raggedright\arraybackslash}p{0.33\textwidth}cccc>{\raggedright\arraybackslash}p{0.24\textwidth}@{}}
    \toprule
    \textbf{Perturbation Condition (400 Frames)} & \textbf{$D/\sigma_\varepsilon^2$\,\down} & \textbf{$E_{30}$\,\down} & \textbf{$E_{30}/E_0$} & \textbf{Pre-$E_{10}$\,\down} & \textbf{Pre-$E_{10}$ vs.\ $\Stwo$-Only Parent} \\
    \midrule
    Clean Source Reference ($E_0$) & $0.0000$ & $0.7759$ & $1.000\times$ & $0.0445$ & $\Stwo$ parent $0.0412$ (preserved) \\
    Cond.\ 1: Unseen Fourier Marble (Overhead) & $0.2766$ & $0.8415$ & $1.085\times$ & $0.0435$ & $\Stwo$ parent $0.0433$ (preserved) \\
    Cond.\ 2: $\Stwo$ Wrist-Only Texture+Light & $0.2016$ & $0.7818$ & $1.008\times$ & $0.0457$ & $\Stwo$ parent $0.0424$ (preserved) \\
    Cond.\ 3: $\Stwo$ Three-View Photometric & $0.6651$ & $0.9277$ & $1.196\times$ & $0.0477$ & $\Stwo$ parent $0.0475$ ($+0.4\%$) \\
    Cond.\ 4: $\mathcal{S}_1$ Overhead-Only 3D Clutter & $0.0220$ & $0.7731$ & $0.996\times$ & $0.0446$ & $\Stwo$ parent $0.0430$ (preserved) \\
    Cond.\ 5: $\mathcal{S}_1 + \Stwo$ Overhead 3D + 2D & $0.6766$ & $0.9210$ & $1.187\times$ & $0.0484$ & $\Stwo$ parent $0.0523$ ($-7.5\%$) \\
    Cond.\ 6: $\Sthree$ Three-View Verified 3D Clutter & $0.1510$ & $0.8029$ & $1.035\times$ & $0.0474$ & $\mathbf{-87.4\%}$ ($\Stwo$ parent $0.3760$) \\
    \rowcolor{rowhi} \textbf{Cond.\ 7: $\Sthree + \Stwo$ Joint Three-View 2D+3D} & $\mathbf{0.7943}$ & $\mathbf{0.9365}$ & $\mathbf{1.207\times}$ & $\mathbf{0.0512}$ & $\mathbf{-89.4\%}$ ($\Stwo$ parent $0.4849$) \\
    \bottomrule
  \end{tabular}
\end{table}

\subsection{Offline Coordinate vs.\ Pose Metrics, Fork Replays, and Controller Validation}
\label{app:metric_audit}

\Cref{tab:full_quotient_audit} compares offline coordinate-space and physical $\SEthree$ metrics across five high-performing checkpoints (V22, V27, V26, V29, V30) alongside matched $150$-step $z$-space and physical Energy-Score fine-tuning controls (C12p / V31, initialized from V30). Across the five checkpoints preceding pose-based fine-tuning, Kendall rank correlations are $\tau(\zcomp, \PES) = -0.60$ ($p=0.233$; leave-one-out range $[-1.00, -0.33]$), $\tau(\zcomp, \mathrm{ROT}_{29}) = -0.20$ ($p=0.817$), and $\tau(\zcomp, \mathrm{TIP}_{\mathrm{geo}}) = +0.40$ ($p=0.483$). \Cref{tab:fork_variance} details the pre-contact fork replay experiment, and \Cref{tab:horizon_ablation_150} reports the disjoint 150-episode validation split ($\text{seeds} \in [3{,}000{,}000, 3{,}098{,}002]$) used to select PE-RHC before evaluating on the $2{,}500$ shared target states.

\begin{table}[ht]
  \centering
  \caption{\textbf{Coordinate vs.\ Physical $\SEthree$ Metrics Across High-Performing Checkpoints ($384$ Physical / $400$ Perturbed Source Frames).} Bold marks best among V22--V30 (top) and across the two 150-step fine-tuning controls (bottom).}
  \label{tab:full_quotient_audit}
  \vspace{0.04in}
  \scriptsize
  \setlength{\tabcolsep}{2.1pt}
  \renewcommand{\arraystretch}{1.14}
  \begin{tabular}{@{}lcccccccccc@{}}
    \toprule
    \textbf{Checkpoint Variant} & \textbf{$\zcomp$\,\down} & \textbf{$E_0$\,\down} & \textbf{$E_{\Stwo\Sthree}$\,\down} & \textbf{$\PES$\,\down} & \textbf{$\PESprec$\,\down} & \textbf{$\mathrm{TIP}_9$ (mm)\,\down} & \textbf{$\mathrm{TIP}_{\mathrm{geo}}$ (mm)\,\down} & \textbf{$\mathrm{ROT}_9$ ($^\circ$)\,\down} & \textbf{$\mathrm{ROT}_{29}$ ($^\circ$)\,\down} & \textbf{C2R (\%)\,\up} \\
    \midrule
    C10g: Self-Distill.\ (V22) & $1.9690$ & $0.6904$ & $0.8280$ & $0.09230$ & $0.08491$ & $\mathbf{3.434}$ & $\mathbf{3.713}$ & $\mathbf{0.491}$ & $\mathbf{0.588}$ & $78.28$ \\
    \rowcolor{rowhi} \textbf{C11: CCCA $\beta=0.50$ (V27)} & $1.9915$ & $0.6959$ & $\mathbf{0.8204}$ & $\mathbf{0.09165}$ & $\mathbf{0.08302}$ & $3.474$ & $3.764$ & $0.497$ & $0.599$ & $\mathbf{79.08}$ \\
    CCCA $\beta=0.35$ (V26) & $1.9638$ & $0.6888$ & $0.8345$ & $0.09457$ & $0.08835$ & $3.464$ & $3.739$ & $0.509$ & $0.602$ & $78.96$ \\
    CCCA + ODE-40 (V29) & $1.9688$ & $\mathbf{0.6844}$ & $0.8264$ & $0.09411$ & $0.08756$ & $3.469$ & $3.746$ & $0.510$ & $0.605$ & $78.76$ \\
    CCCA Full-Horizon (V30) & $\mathbf{1.9593}$ & $0.6847$ & $0.8282$ & $0.09394$ & $0.08791$ & $3.450$ & $3.732$ & $0.509$ & $0.602$ & $78.52$ \\
    \midrule
    150-Step $z$-Space Control & $\mathbf{1.9086}$ & $0.6866$ & $\mathbf{0.8106}$ & $0.08918$ & $0.08262$ & $3.397$ & $3.694$ & $0.495$ & $0.616$ & --- \\
    C12p: 150-Step Pose Energy (V31) & $1.9261$ & $\mathbf{0.6799}$ & $0.8123$ & $\mathbf{0.08735}$ & $\mathbf{0.08009}$ & $\mathbf{3.377}$ & $\mathbf{3.661}$ & $\mathbf{0.480}$ & $\mathbf{0.596}$ & $78.12$ \\
    \bottomrule
  \end{tabular}
\end{table}

\begin{table}[ht]
  \centering
  \caption{\textbf{Pre-Contact Outcome Variance Decomposition (\Cref{eq:app_totvar}).} Fresh closed-loop replays from shared pre-contact states on disjoint seeds $[1{,}000{,}000, 1{,}048{,}007]$ ($G=4$ initial flow draws per state). The history-matched subset ($n=178$) retains states whose pre-fork execution histories match before the pre-contact chunk; variance share $\hat{\rho}_{\mathrm{act}} = \overline{\hat{V}_{\mathrm{act}}} / \overline{\widehat{\Var}(Y\mid h)}$ normalizes mean action-associated Bernoulli variance on $[0, 0.25]$ by mean total state variance.}
  \label{tab:fork_variance}
  \vspace{0.04in}
  \footnotesize
  \setlength{\tabcolsep}{5.5pt}
  \renewcommand{\arraystretch}{1.13}
  \begin{tabular}{@{}lcc@{}}
    \toprule
    \textbf{Quantity / Replay Estimator} & \textbf{All 300 States} & \textbf{History-Matched Subset ($n=178$)} \\
    \midrule
    Mixed-outcome pre-contact forks replayed ($K_h \in \{1,2,3\}$) & $n_{\mathrm{mix}} = 62$ & $n_{\mathrm{mix}} = 38$ \\
    Fresh replay success of winning draw $\tilde{R}_{i^+}$ & $82.26\%$ ($51/62$) & $\mathbf{94.74\%}$ ($\mathbf{36/38}$) \\
    Fresh replay success of losing draw $\tilde{R}_{i^-}$ & $38.71\%$ ($24/62$) & $\mathbf{21.05\%}$ ($\mathbf{8/38}$) \\
    Discordant replay wins / losses ($b / c$) \& exact McNemar $p$ & $32 / 5$ ($p = 7.4\times 10^{-6}$) & $\mathbf{28 / 0}$ ($\mathbf{p = 7.5\times 10^{-9}}$) \\
    Action-associated variance $\hat{V}_{\mathrm{act}}$ on $[0,0.25]$ (95\% CI) & $0.0244$ ($[0.0142, 0.0347]$) & $\mathbf{0.0431}$ ($\mathbf{[0.0290, 0.0585]}$) \\
    Estimated gain from $G=4$ selection (95\% CI) & $+4.00\pp$ ($[+2.08, +6.00]\pp$) & $\mathbf{+7.30\pp}$ ($\mathbf{[+4.78, +10.25]\pp}$) \\
    Action-associated variance share $\hat{\rho}_{\mathrm{act}}$ & $43.1\%$ & $\mathbf{73.6\%}$ \\
    \bottomrule
  \end{tabular}
\end{table}

\begin{table}[ht]
  \centering
  \caption{\textbf{Disjoint 150-Episode Controller Validation Split (Seeds $[3{,}000{,}000, 3{,}098{,}002]$).} The switching rule was selected on this split ($\Delta \ge +2.00\pp$ and query ratio $\le 1.45\times$ over fixed $L=30$) prior to main evaluation.}
  \label{tab:horizon_ablation_150}
  \vspace{0.04in}
  \footnotesize
  \setlength{\tabcolsep}{2.6pt}
  \renewcommand{\arraystretch}{1.13}
  \begin{tabular}{@{}>{\raggedright\arraybackslash}p{0.28\textwidth}cccccc@{}}
    \toprule
    \textbf{Execution Controller (Same Weights)} & \textbf{Solved ($/150$)} & \textbf{SR (\%)} & \textbf{$\Delta$ vs.\ $L=30$} & \textbf{Mean Queries} & \textbf{Query Ratio} & \textbf{Env Step Ratio} \\
    \midrule
    Fixed Open-Loop Horizon ($L = 30$) & $115$ & $76.67$ & --- & $11.06$ & $1.000\times$ & $1.000\times$ ($318.3$) \\
    Local $3\times 10$ Shortening (no imminent-grasp veto) & $117$ & $78.00$ & $+1.33\pp$ ($17/15$) & $13.31$ & $1.204\times$ & $1.025\times$ ($326.2$) \\
    \rowcolor{rowhi} \textbf{Event-Triggered Horizon Rule (PE-RHC)} & $\mathbf{121}$ & $\mathbf{80.67}$ & $\mathbf{+4.00\pp}$ ($16/10$) & $\mathbf{15.52}$ & $\mathbf{1.403\times}$ & $\mathbf{1.008\times}$ ($320.9$) \\
    \bottomrule
  \end{tabular}
\end{table}

\clearpage
\subsection{Multi-Sample \texorpdfstring{$K=5$}{K=5} \texorpdfstring{$\SEthree$}{SE(3)} Medoid Analysis and Additional Ablations}
\label{app:k5}

\begin{figure}[!htbp]
  \centering
  \includegraphics[width=\textwidth]{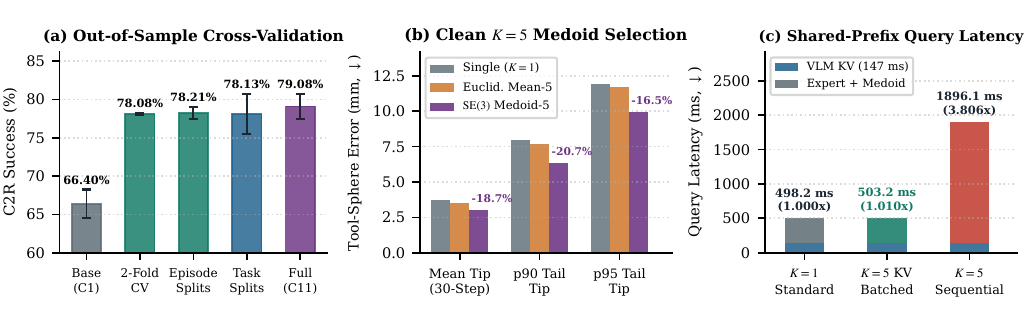}
  \vspace{-0.10in}
  \caption{\textbf{Out-of-Sample Cross-Validation and Multi-Sample $\SEthree$ Medoid Analysis.} \textbf{(a)} Split-half cross-validation accounting for model selection ($78.08\%$ 2-fold even/odd and $78.21\% \pm 0.82\%$ across $2{,}000$ stratified 50/50 episode splits over $29$ episode-indexed variants; $78.13\% \pm 2.59\%$ across $2{,}000$ 25/25 task splits over all $31$ variants; error bars show $\pm 1\text{ SD}$ for split means and 95\% Wilson CIs for fixed points). \textbf{(b)} In offline open-loop evaluation on $384$ held-out clean frames, $K=5$ $\SEthree$ tool-sphere medoid selection reduces mean 30-step tip error by $18.7\%$ and 90th-percentile error by $20.7\%$ ($7.99 \to 6.34\,\mathrm{mm}$), outperforming Euclidean mean pooling. \textbf{(c)} Sharing the VLM prefix KV-cache ($147.0\,\mathrm{ms}$) across five batched Action Expert draws on a single Hygon DCU takes $503.2\,\mathrm{ms}$ vs.\ $498.2\,\mathrm{ms}$ ($1.010\times$) per query. Main C2R benchmarks use single-sample $K=1$ execution.}
  \vspace{-0.08in}
  \label{fig:selection_k5}
\end{figure}

\textbf{Unguided $K=5$ $\SEthree$ Medoid vs.\ Guided Selection (\Cref{fig:selection_k5}b,c).}
Because VLM prefix encoding ($147.02\,\mathrm{ms}$ on a single Hygon DCU in BF16) does not depend on Gaussian flow noise $\varepsilon^{(m)} \sim \N(0,I)$, reusing $c_t$ across $K=5$ batched 10-step Action Expert integrations takes $356.17\,\mathrm{ms}$ vs.\ $351.20\,\mathrm{ms}$ for $K=1$ ($1.010\times$ total query latency vs.\ $3.806\times$ sequential). Selecting the Fr\'echet medoid $m^\star = \arg\min_{m \in \{1,\dots,5\}} \sum_{j=1}^5 D_{\mathcal{P},30}(\hat{A}^{(m)}, \hat{A}^{(j)})$~\cite{kaufman1990finding} preserves $\SEthree$ pose validity (\Cref{prop:app_medoid}), reducing two-sample draw divergence $\mathrm{DIV}_{30}^2 = \frac{1}{2}\E\|\Phi_{30}(\hat{A}^{(1)}) - \Phi_{30}(\hat{A}^{(2)})\|_2^2$ by $74.9\%$ ($0.1023 \to 0.0257$) and cross-chunk $\mathrm{QTC}_{10}$ discrepancy by $10.6\%$ ($3.405 \to 3.044\,\mathrm{mm}$) on the $384$-frame held-out split ($11.7\%$ mean tip and $20.9\%$ p90 reduction on the $384$-frame calibration split, while contracting predictive spread alters two-sample $\PES$ from $0.0884$ to $0.1056$, \Cref{tab:k5_twosplit}). On $350$ disjoint clean closed-loop episodes, unguided $K=5$ medoid reaches $89.71\%$ ($314/350$) versus $89.14\%$ ($312/350$, $+0.57\pp$) for $K=1$, indicating that unguided medoid pooling suppresses large pose outliers while choosing between distinct manipulation strategies on bimodal forks (\Cref{tab:fork_variance}) will benefit from value- or continuation-guided scoring.

\textbf{Additional Ablations and Negative Results.}
Five ablations clarify the boundary conditions of our design:
(1) \emph{Extended 12-Epoch Clean Fine-Tuning (C5 / V07):} $+20\%$ clean training lowers C2R by $1.68\pp$ ($70.28\% \to 68.60\%$).
(2) \emph{1-Step Noisy Counterfactual Regression (CF-FM):} Yields higher counterfactual drift than 10-step Euler MCTD across all eight budget-view settings (\Cref{tab:mctd_vs_cffm}), reflecting single-$\tau$ regression without shared-$\varepsilon$ multi-step teacher trajectory coupling (\Cref{prop:varcollapse}ii).
(3) \emph{Disabling In-Hand Replanning (V21 / V23):} Suppressing $L=10$ replanning once an object is grasped lowers C10 by $0.60\pp$ ($78.00\%$ vs.\ $78.60\%$) and C10g by $0.96\pp$ ($77.32\%$ vs.\ $78.28\%$, $p=0.187$; $-1.76\pp$ vs.\ C11, $p=0.0207$), indicating that precise placement also benefits from pre-release replanning (\texttt{place\_mouse\_pad}, \texttt{place\_object\_scale}).
(4) \emph{Higher Path Weight ($\lambda_{\mathrm{path}}=1.0$ vs.\ $0.5$):} Increases clean-domain error without improving robustness to clutter.
(5) \emph{Single-Draw Pose Energy Fine-Tuning (C12p / V31, $78.12\%$):} Lowering offline $\SEthree$ pose error ($-7.0\%\ \PES$ over V30) does not raise $K=1$ closed-loop accuracy when outcome variance is dominated by multimodal draw selection.

\clearpage
\section{Qualitative Rollout Analysis and Per-Task Results}
\label{app:qualitative}

\subsection{Multi-Camera Closed-Loop Rollouts and Remaining Failure Modes}

\begin{figure}[!htbp]
  \centering
  \includegraphics[width=\textwidth]{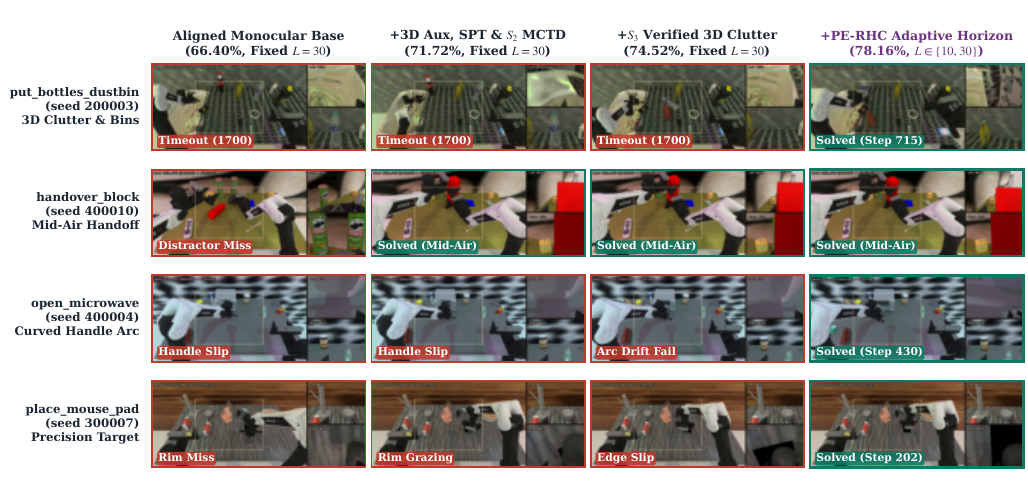}
  \vspace{-0.09in}
  \caption{\textbf{Multi-Camera Closed-Loop Rollouts from Shared Initial States.} Selected illustrative rollouts showing the overhead ZED\_mini view (dashed box: evaluated $280\times 210$ crop) and both wrist views at matched physics steps across C1 ($66.40\%$), C6 ($71.72\%$), C7 ($74.52\%$), and C9 ($78.16\%$). Per-task averages over all 50 seeds appear in \Cref{tab:per_task_p1,tab:per_task_p2}.}
  \vspace{-0.06in}
  \label{fig:qualitative}
\end{figure}

\begin{figure}[!htbp]
  \centering
  \includegraphics[width=\textwidth]{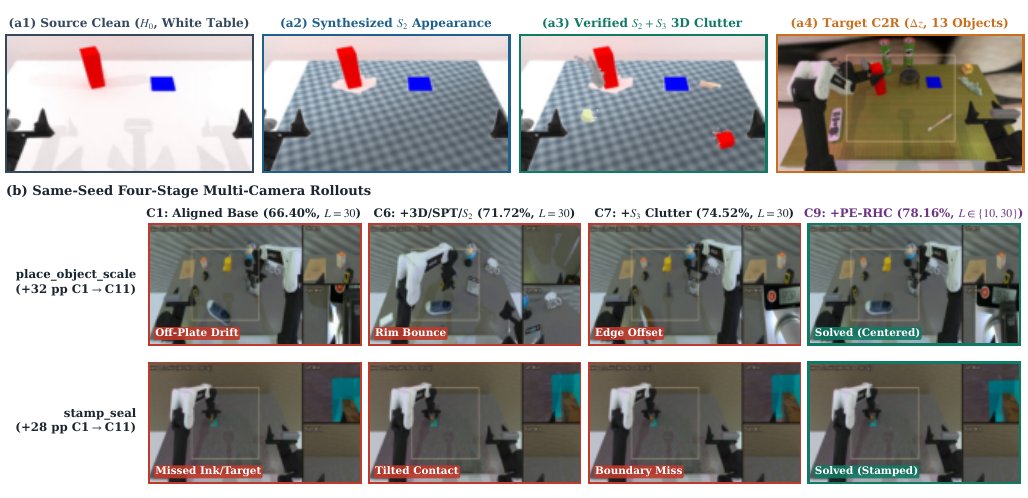}
  \vspace{-0.09in}
  \caption{\textbf{Visual Domain Interventions and Precision-Placement Rollouts.} \textbf{Top (a1--a4):} Clean white-tabletop source view ($\partial_u R = 0$), synthesized $\Stwo$ world-plane reflectance/lighting, joint $\Stwo+\Sthree$ visibility-verified 3D clutter, and unseen target C2R scene. \textbf{Bottom (b):} Rollouts from shared initial states on \texttt{place\_object\_scale} and \texttt{stamp\_seal} ($+32\pp$ and $+28\pp$ C1$\to$C11 task gains).}
  \vspace{-0.06in}
  \label{fig:domain_extra}
\end{figure}

\Cref{fig:qualitative,fig:domain_extra} show frames extracted from synchronized $1080\mathrm{p}$ $30\,\mathrm{FPS}$ three-camera captures comparing four policies from shared initial states alongside synthesized domain interventions:
\begin{itemize}[leftmargin=1.5em,itemsep=2pt]
  \item \textbf{Sequential Grasping in Clutter (\texttt{put\_bottles\_dustbin}, seed 200003; \Cref{fig:qualitative}):} On this seed, surrounded by 13 unseen 3D distractors on a dark woven tablecloth with lowered height, C1 ($66.40\%$), C6 ($71.72\%$), and fixed-$L=30$ C7 ($74.52\%$) accumulate open-loop drift across sequential bottle picks and time out at step $1{,}700$, whereas PE-RHC (C9, $78.16\%$) switches to $L=10$ replanning in anticipation of entering the $3\,\mathrm{cm}$ contact band of each bottle and clears all three bottles in $715$ steps (overall task C1$\to$C11: $34\% \to 62\%$, \Cref{tab:per_task_p2}).
  \item \textbf{Bimanual Mid-Air Transfer (\texttt{handover\_block}, seed 400010; \Cref{fig:qualitative}, \Cref{fig:domain_extra}a1--a4):} When two textured green cans appear in the right wrist camera, baseline C1 misses the red block during handoff, whereas multi-view distillation and SPT (C6, C7, C9) complete mid-air transfer onto the blue pad.
  \item \textbf{Articulated Handle Tracking (\texttt{open\_microwave}, seed 400004; \Cref{fig:qualitative}):} On this illustrative seed, fixed $L=30$ execution loses curved-handle contact at step $495$, whereas PE-RHC replans orientation prior to handle engagement and opens the door at step $430$ (overall task C1$\to$C11: $30\% \to 50\%$, while task-level C7$\to$C9 varies across seeds; \Cref{tab:per_task_p1}).
  \item \textbf{Precision Placement (\texttt{place\_mouse\_pad} in \Cref{fig:qualitative}; \texttt{place\_object\_scale}, \texttt{stamp\_seal} in \Cref{fig:domain_extra}b):} Fixed $L=30$ chunks contact narrow receptacle rims, while PE-RHC shortens the horizon to $L=10$ before object release or stamping ($+30\pp$, $+32\pp$, and $+28\pp$ overall C1$\to$C11 task gains).
\end{itemize}

\textbf{Remaining Failure Modes.}
Inspection of failed C2R episodes for Full \method (C11, $523/2{,}500$ failures, $20.92\%$) alongside its 350-episode clean evaluation ($38/350$ failures, $10.86\%$) highlights four recurring failure modes: (i) \emph{tight sub-centimeter insertion tolerances} (C11 C2R success: \texttt{hanging\_mug} $30\%$, \texttt{place\_dual\_shoes} $44\%$, \texttt{handover\_block} $62\%$); (ii) \emph{single-draw $K=1$ trajectory selection} near symmetric obstacles (\Cref{tab:fork_variance}); (iii) \emph{post-grasp object slip} without tactile feedback on slanted or cylindrical mechanisms (\texttt{turn\_switch} $54\%$, \texttt{put\_object\_cabinet} $50\%$); and (iv) \emph{severe tabletop occlusion} where fewer than $18$ stereo cells remain visible and height transport reverts to $\hat{\delta}_z = 0$.

\subsection{Per-Task Clean2Random Results Across All 50 Tasks}

\Cref{tab:per_task_p1,tab:per_task_p2} report per-task Clean2Random success rates across all 50 RoboTwin 2.0 tasks ($50$ shared initial states per task, $2{,}500$ episodes per model).

\begin{table}[!htbp]
  \centering
  \caption{\textbf{Per-Task Clean2Random Success Rates (Part 1 of 2: \texttt{adjust\_bottle} to \texttt{place\_burger\_fries}).} Each entry is the percentage of $50$ shared initial states solved. Final columns give the Wilson 95\% CI for C11 and its paired change $\Delta$ (pp) over C1.}
  \label{tab:per_task_p1}
  \vspace{0.04in}
  \footnotesize
  \setlength{\tabcolsep}{3.1pt}
  \renewcommand{\arraystretch}{1.14}
  \begin{tabular}{@{}llcccccccccc@{}}
    \toprule
    \textbf{Task Name} & \textbf{Family} & \textbf{C1} & \textbf{C4} & \textbf{C6} & \textbf{C7} & \textbf{C8} & \textbf{C9} & \textbf{C10} & \textbf{C11} & \textbf{C11 95\% CI} & \textbf{$\Delta$ (pp)} \\
    \midrule
    \texttt{adjust\_bottle} & Precision & 90 & 96 & 96 & 94 & 98 & 96 & 96 & \textbf{96} & $[87,99]$ & $+6$ \\
    \texttt{beat\_block\_hammer} & Articulated & 64 & 88 & 84 & 68 & 82 & 70 & 74 & \textbf{70} & $[56,81]$ & $+6$ \\
    \texttt{blocks\_ranking\_rgb} & Sort-Stack & 74 & 76 & 86 & 78 & 82 & 82 & 92 & \textbf{80} & $[67,89]$ & $+6$ \\
    \texttt{blocks\_ranking\_size} & Sort-Stack & 56 & 56 & 58 & 50 & 48 & 62 & 60 & \textbf{64} & $[50,76]$ & $+8$ \\
    \texttt{click\_alarmclock} & Articulated & 90 & 92 & 92 & 94 & 96 & 98 & 100 & \textbf{98} & $[90,100]$ & $+8$ \\
    \texttt{click\_bell} & Articulated & 100 & 100 & 100 & 98 & 100 & 100 & 100 & \textbf{100} & $[93,100]$ & $0$ \\
    \texttt{dump\_bin\_bigbin} & Cluttered & 68 & 80 & 68 & 78 & 78 & 88 & 84 & \textbf{84} & $[71,92]$ & $+16$ \\
    \texttt{grab\_roller} & Coordination & 80 & 92 & 94 & 94 & 96 & 92 & 94 & \textbf{96} & $[87,99]$ & $+16$ \\
    \texttt{handover\_block} & Coordination & 24 & 20 & 28 & 58 & 26 & 40 & 44 & \textbf{62} & $[48,74]$ & $+38$ \\
    \texttt{handover\_mic} & Coordination & 26 & 48 & 58 & 60 & 76 & 82 & 82 & \textbf{78} & $[65,87]$ & $+52$ \\
    \texttt{hanging\_mug} & Precision & 16 & 16 & 16 & 16 & 28 & 24 & 26 & \textbf{30} & $[19,44]$ & $+14$ \\
    \texttt{lift\_pot} & Coordination & 54 & 56 & 40 & 56 & 54 & 62 & 62 & \textbf{66} & $[52,78]$ & $+12$ \\
    \texttt{move\_can\_pot} & Cluttered & 82 & 86 & 82 & 84 & 84 & 86 & 82 & \textbf{84} & $[71,92]$ & $+2$ \\
    \texttt{move\_pillbottle\_pad} & Precision & 84 & 82 & 84 & 80 & 82 & 82 & 82 & \textbf{84} & $[71,92]$ & $0$ \\
    \texttt{move\_playingcard\_away} & Cluttered & 54 & 76 & 74 & 74 & 90 & 96 & 98 & \textbf{94} & $[84,98]$ & $+40$ \\
    \texttt{move\_stapler\_pad} & Precision & 42 & 46 & 54 & 56 & 76 & 70 & 70 & \textbf{66} & $[52,78]$ & $+24$ \\
    \texttt{open\_laptop} & Articulated & 92 & 88 & 92 & 94 & 96 & 98 & 96 & \textbf{96} & $[87,99]$ & $+4$ \\
    \texttt{open\_microwave} & Articulated & 30 & 44 & 34 & 56 & 36 & 48 & 50 & \textbf{50} & $[37,63]$ & $+20$ \\
    \texttt{pick\_diverse\_bottles} & Coordination & 68 & 66 & 64 & 72 & 86 & 80 & 84 & \textbf{78} & $[65,87]$ & $+10$ \\
    \texttt{pick\_dual\_bottles} & Coordination & 90 & 82 & 88 & 94 & 96 & 96 & 100 & \textbf{98} & $[90,100]$ & $+8$ \\
    \texttt{place\_a2b\_left} & Sort-Stack & 54 & 58 & 68 & 70 & 74 & 76 & 74 & \textbf{74} & $[60,84]$ & $+20$ \\
    \texttt{place\_a2b\_right} & Sort-Stack & 70 & 58 & 66 & 66 & 76 & 80 & 80 & \textbf{76} & $[63,86]$ & $+6$ \\
    \texttt{place\_bread\_basket} & Cluttered & 90 & 88 & 88 & 90 & 90 & 86 & 94 & \textbf{88} & $[76,94]$ & $-2$ \\
    \texttt{place\_bread\_skillet} & Cluttered & 82 & 88 & 90 & 88 & 84 & 86 & 92 & \textbf{90} & $[79,96]$ & $+8$ \\
    \texttt{place\_burger\_fries} & Cluttered & 92 & 98 & 94 & 94 & 98 & 96 & 94 & \textbf{94} & $[84,98]$ & $+2$ \\
    \bottomrule
  \end{tabular}
\end{table}

\begin{table}[!htbp]
  \centering
  \caption{\textbf{Per-Task Clean2Random Success Rates (Part 2 of 2: \texttt{place\_can\_basket} to \texttt{turn\_switch}).} Each entry is the percentage of $50$ shared initial states solved. Final columns give the Wilson 95\% CI for C11 and its paired change $\Delta$ (pp) over C1.}
  \label{tab:per_task_p2}
  \vspace{0.04in}
  \footnotesize
  \setlength{\tabcolsep}{3.1pt}
  \renewcommand{\arraystretch}{1.14}
  \begin{tabular}{@{}llcccccccccc@{}}
    \toprule
    \textbf{Task Name} & \textbf{Family} & \textbf{C1} & \textbf{C4} & \textbf{C6} & \textbf{C7} & \textbf{C8} & \textbf{C9} & \textbf{C10} & \textbf{C11} & \textbf{C11 95\% CI} & \textbf{$\Delta$ (pp)} \\
    \midrule
    \texttt{place\_can\_basket} & Cluttered & 78 & 66 & 82 & 80 & 70 & 76 & 72 & \textbf{80} & $[67,89]$ & $+2$ \\
    \texttt{place\_cans\_plasticbox} & Cluttered & 90 & 96 & 98 & 100 & 96 & 98 & 96 & \textbf{100} & $[93,100]$ & $+10$ \\
    \texttt{place\_container\_plate} & Cluttered & 84 & 88 & 90 & 88 & 94 & 94 & 94 & \textbf{90} & $[79,96]$ & $+6$ \\
    \texttt{place\_dual\_shoes} & Coordination & 38 & 46 & 46 & 52 & 44 & 42 & 38 & \textbf{44} & $[31,58]$ & $+6$ \\
    \texttt{place\_empty\_cup} & Precision & 74 & 84 & 94 & 94 & 94 & 90 & 94 & \textbf{90} & $[79,96]$ & $+16$ \\
    \texttt{place\_fan} & Articulated & 64 & 72 & 68 & 76 & 66 & 64 & 64 & \textbf{62} & $[48,74]$ & $-2$ \\
    \texttt{place\_mouse\_pad} & Precision & 42 & 46 & 42 & 48 & 70 & 70 & 74 & \textbf{72} & $[58,83]$ & $+30$ \\
    \texttt{place\_object\_basket} & Cluttered & 56 & 64 & 62 & 60 & 68 & 74 & 70 & \textbf{76} & $[63,86]$ & $+20$ \\
    \texttt{place\_object\_scale} & Precision & 58 & 60 & 58 & 66 & 86 & 82 & 84 & \textbf{90} & $[79,96]$ & $+32$ \\
    \texttt{place\_object\_stand} & Precision & 66 & 74 & 78 & 74 & 86 & 78 & 86 & \textbf{82} & $[69,90]$ & $+16$ \\
    \texttt{place\_phone\_stand} & Precision & 44 & 58 & 64 & 60 & 70 & 74 & 72 & \textbf{74} & $[60,84]$ & $+30$ \\
    \texttt{place\_shoe} & Precision & 70 & 74 & 76 & 88 & 80 & 90 & 90 & \textbf{92} & $[81,97]$ & $+22$ \\
    \texttt{press\_stapler} & Articulated & 98 & 96 & 96 & 90 & 100 & 94 & 94 & \textbf{100} & $[93,100]$ & $+2$ \\
    \texttt{put\_bottles\_dustbin} & Cluttered & 34 & 36 & 40 & 70 & 28 & 64 & 52 & \textbf{62} & $[48,74]$ & $+28$ \\
    \texttt{put\_object\_cabinet} & Articulated & 30 & 36 & 48 & 48 & 46 & 42 & 48 & \textbf{50} & $[37,63]$ & $+20$ \\
    \texttt{rotate\_qrcode} & Precision & 62 & 68 & 66 & 68 & 68 & 70 & 72 & \textbf{72} & $[58,83]$ & $+10$ \\
    \texttt{scan\_object} & Precision & 72 & 76 & 72 & 76 & 68 & 78 & 74 & \textbf{70} & $[56,81]$ & $-2$ \\
    \texttt{shake\_bottle} & Coordination & 98 & 98 & 96 & 100 & 96 & 100 & 98 & \textbf{98} & $[90,100]$ & $0$ \\
    \texttt{shake\_bottle\_horizontally} & Coordination & 98 & 100 & 100 & 100 & 100 & 100 & 100 & \textbf{100} & $[93,100]$ & $+2$ \\
    \texttt{stack\_blocks\_three} & Sort-Stack & 54 & 62 & 60 & 64 & 64 & 70 & 64 & \textbf{70} & $[56,81]$ & $+16$ \\
    \texttt{stack\_blocks\_two} & Sort-Stack & 88 & 92 & 98 & 98 & 98 & 100 & 100 & \textbf{98} & $[90,100]$ & $+10$ \\
    \texttt{stack\_bowls\_three} & Sort-Stack & 70 & 60 & 76 & 62 & 74 & 80 & 74 & \textbf{70} & $[56,81]$ & $0$ \\
    \texttt{stack\_bowls\_two} & Sort-Stack & 86 & 88 & 90 & 90 & 92 & 90 & 94 & \textbf{84} & $[71,92]$ & $-2$ \\
    \texttt{stamp\_seal} & Precision & 50 & 46 & 46 & 58 & 74 & 62 & 68 & \textbf{78} & $[65,87]$ & $+28$ \\
    \texttt{turn\_switch} & Articulated & 44 & 48 & 42 & 54 & 44 & 50 & 48 & \textbf{54} & $[40,67]$ & $+10$ \\
    \midrule
    \textbf{All 50 Tasks (2,500 eps)} & \textbf{Overall} & 66.40 & 70.28 & 71.72 & 74.52 & 76.16 & 78.16 & 78.60 & \textbf{79.08} & $[77.4,80.6]$ & $\mathbf{+12.68}$ \\
    \bottomrule
  \end{tabular}
\end{table}

\clearpage
\section{Task-Family Breakdown, Multi-Sample Analysis, and Reproducibility}
\label{app:reproducibility}

\subsection{Component Gains by Task Family}

\Cref{tab:regime_dissociation} decomposes paired stage gains across the five task families ($2{,}500$ shared target episodes):
\begin{enumerate}[leftmargin=1.6em,itemsep=1.5pt,topsep=2pt]
  \item \textbf{Auxiliary 3D Supervision + Stereo SPT ($\mathrm{C1} \to \mathrm{C4}$)} produces its largest gains on \emph{Articulated Mechanisms} ($+5.78\pp$, $b/c = 53/27$, $p = 0.0049$), \emph{Cluttered Receptacles} ($+5.09\pp$, $b/c = 62/34$, $p = 0.0056$), and \emph{Precision Placement} ($+4.31\pp$, $p = 0.0158$), where table-height shifts $\Delta z \in [-3,0]\,\mathrm{cm}$ directly cause air-grasps or premature table contact, while leaving elevated block-on-block \emph{Sorting \& Stacking} nearly unchanged ($-0.25\pp$, $p = 1.00$).
  \item \textbf{Multi-View $\Stwo+\Sthree$ Euler MCTD ($\mathrm{C4} \to \mathrm{C7}$)} contributes $+8.67\pp$ on \emph{Bimanual Coordination} ($67.56\% \to 76.22\%$, $b/c = 56/17$, $p = 5.3\times 10^{-6}$), where oblique wrist cameras sweep across background clutter during dual-arm rendezvous.
  \item \textbf{Fixed-Weights PE-RHC ($\mathrm{C7} \to \mathrm{C9}$)} contributes $+7.75\pp$ on \emph{Sorting \& Stacking} ($72.25\% \to 80.00\%$, $b/c = 65/34$, $p = 0.0024$) and $+6.77\pp$ on \emph{Precision Placement} ($67.54\% \to 74.31\%$, $b/c = 93/49$, $p = 2.8\times 10^{-4}$), where shortening the pre-contact horizon curbs open-loop drift before grasp or release.
\end{enumerate}

\begin{table}[ht]
  \centering
  \caption{\textbf{Paired Component Gains by Task Family ($N=2{,}500$ Shared Initial States).} Paired gain $\Delta$ (pp), discordant episode wins/losses ($b/c$), and exact two-sided McNemar $p$-value for each stage transition.}
  \label{tab:regime_dissociation}
  \vspace{0.04in}
  \scriptsize
  \setlength{\tabcolsep}{2.6pt}
  \renewcommand{\arraystretch}{1.15}
  \begin{tabular}{@{}>{\raggedright\arraybackslash}p{0.215\textwidth}c>{\centering\arraybackslash}p{0.16\textwidth}>{\centering\arraybackslash}p{0.16\textwidth}>{\centering\arraybackslash}p{0.16\textwidth}>{\centering\arraybackslash}p{0.17\textwidth}@{}}
    \toprule
    \textbf{Task Family} & \textbf{Tasks / Eps} & \textbf{3D + Stereo SPT ($\mathrm{C1}\to\mathrm{C4}$)} & \textbf{$\Stwo+\Sthree$ MCTD ($\mathrm{C4}\to\mathrm{C7}$)} & \textbf{Same-Wt.\ PE-RHC ($\mathrm{C7}\to\mathrm{C9}$)} & \textbf{Net \method ($\mathrm{C1}\to\mathrm{C11}$)} \\
    \midrule
    Precision Placement & $13$ / $650$ & $+4.31\pp$ ($77/49$) $p=0.0158$ & $+4.00\pp$ ($84/58$) $p=0.0355$ & $\mathbf{+6.77\pp}$ ($93/49$) $\mathbf{p=2.8\!\times\! 10^{-4}}$ & $\mathbf{+17.38\pp}$ ($152/39$) $\mathbf{p=5.9\!\times\! 10^{-17}}$ \\
    Bimanual Coordination & $9$ / $450$ & $+3.56\pp$ ($40/24$) $p=0.0599$ & $\mathbf{+8.67\pp}$ ($56/17$) $\mathbf{p=5.3\!\times\! 10^{-6}}$ & $+0.89\pp$ ($41/37$) $p=0.734$ & $\mathbf{+16.00\pp}$ ($94/22$) $\mathbf{p=8.7\!\times\! 10^{-12}}$ \\
    Cluttered Receptacles & $11$ / $550$ & $\mathbf{+5.09\pp}$ ($62/34$) $\mathbf{p=0.0056}$ & $+3.64\pp$ ($54/34$) $p=0.0422$ & $+3.45\pp$ ($58/39$) $p=0.0671$ & $\mathbf{+12.00\pp}$ ($98/32$) $\mathbf{p=5.6\!\times\! 10^{-9}}$ \\
    Sorting \& Stacking & $8$ / $400$ & $-0.25\pp$ ($45/46$) $p=1.000$ & $+3.50\pp$ ($53/39$) $p=0.175$ & $\mathbf{+7.75\pp}$ ($65/34$) $\mathbf{p=0.0024}$ & $\mathbf{+8.00\pp}$ ($69/37$) $\mathbf{p=0.0024}$ \\
    Articulated Mechanisms & $9$ / $450$ & $\mathbf{+5.78\pp}$ ($53/27$) $\mathbf{p=0.0049}$ & $+1.56\pp$ ($43/36$) $p=0.500$ & $-1.56\pp$ ($35/42$) $p=0.494$ & $\mathbf{+7.56\pp}$ ($65/31$) $\mathbf{p=6.7\!\times\! 10^{-4}}$ \\
    \midrule
    \textbf{All 50 RoboTwin 2.0 Tasks} & $\mathbf{50}$ / $\mathbf{2{,}500}$ & $\mathbf{+3.88\pp}$ ($277/180$) $\mathbf{p=6.6\!\times\! 10^{-6}}$ & $\mathbf{+4.24\pp}$ ($290/184$) $\mathbf{p=1.3\!\times\! 10^{-6}}$ & $\mathbf{+3.64\pp}$ ($292/201$) $\mathbf{p=4.8\!\times\! 10^{-5}}$ & $\mathbf{+12.68\pp}$ ($478/161$) $\mathbf{p=2.1\!\times\! 10^{-37}}$ \\
    \bottomrule
  \end{tabular}
\end{table}

\subsection{Two-Split Clean Evaluation of \texorpdfstring{$K=5$}{K=5} \texorpdfstring{$\SEthree$}{SE(3)} Medoid Selection}

\Cref{tab:k5_twosplit} evaluates $K=5$ $\SEthree$ tool-sphere medoid selection (\Cref{prop:app_medoid}) across both the $384$-frame calibration split and the disjoint $384$-frame held-out split, reducing mean 30-step tool-sphere tip error ($-11.7\%$ and $-18.7\%$), 90th-percentile error ($-20.9\%$ and $-20.7\%$), and cross-chunk $\mathrm{QTC}_{10}$ discrepancy ($-8.2\%$ and $-10.6\%$), while outperforming Euclidean averaging ($K=5$ mean) across all physical pose metrics.

\begin{table}[ht]
  \centering
  \caption{\textbf{Offline $K=5$ $\SEthree$ Medoid Selection vs.\ Single Sample ($K=1$) and Euclidean Mean ($K=5$) Across Two Disjoint 384-Frame Clean Splits.} Offline open-loop evaluation ($1.010\times$ query latency on a single Hygon DCU via VLM KV-cache reuse); closed-loop C2R results in \Cref{tab:leaderboard,tab:ablation_lineage} use $K=1$.}
  \label{tab:k5_twosplit}
  \vspace{0.04in}
  \scriptsize
  \setlength{\tabcolsep}{2.3pt}
  \renewcommand{\arraystretch}{1.14}
  \begin{tabular}{@{}>{\raggedright\arraybackslash}p{0.165\textwidth}>{\raggedright\arraybackslash}p{0.195\textwidth}ccccc@{}}
    \toprule
    \textbf{Clean Split} & \textbf{Sample Selector} & \textbf{30-Step Tip\,\down} & \textbf{p90 Error (mm)\,\down} & \textbf{p95 Error (mm)\,\down} & \textbf{Rel.\ vs.\ $K=1$ (p90)} & \textbf{$\mathrm{QTC}_{10}$ Seam} \\
    \midrule
    Calibration ($384$ frames) & Single Sample ($K=1$) & $4.364\,\mathrm{mm}$ & $10.145$ & $15.750$ & $1.000\times$ & $1.000\times$ ($3.950\,\mathrm{mm}$) \\
     & Euclidean Mean ($K=5$) & $4.422\,\mathrm{mm}$ & $10.154$ & $15.608$ & $+0.1\%$ & --- \\
     & \textbf{$\SEthree$ Medoid ($K=5$)} & $\mathbf{3.853\,\mathrm{mm}}$ & $\mathbf{8.021}$ & $\mathbf{14.867}$ & $\mathbf{-20.9\%}$ & $\mathbf{0.918\times}$ ($\mathbf{3.625\,\mathrm{mm}}$) \\
    \midrule
    Held-Out ($384$ frames) & Single Sample ($K=1$) & $3.718\,\mathrm{mm}$ & $7.994$ & $11.946$ & $1.000\times$ & $1.000\times$ ($3.405\,\mathrm{mm}$) \\
     & Euclidean Mean ($K=5$) & $3.532\,\mathrm{mm}$ & $7.699$ & $11.689$ & $-3.7\%$ & --- \\
     & \textbf{$\SEthree$ Medoid ($K=5$)} & $\mathbf{3.021\,\mathrm{mm}}$ & $\mathbf{6.338}$ & $\mathbf{9.976}$ & $\mathbf{-20.7\%}$ & $\mathbf{0.894\times}$ ($\mathbf{3.044\,\mathrm{mm}}$) \\
    \bottomrule
  \end{tabular}
\end{table}

\subsection{Task-Family Groupings and Reproducibility Summary}

\Cref{tab:regime_partition} lists the five task families used in \Cref{fig:per_task,tab:regime_dissociation}, and \Cref{tab:repro_manifest} summarizes data splits, evaluation settings, and compute across our $31$-variant study.

\begin{table}[ht]
  \centering
  \caption{\textbf{Task-Family Grouping of All 50 RoboTwin 2.0 Tasks ($50$ Seeds/Task, $2{,}500$ Episodes Total).}}
  \label{tab:regime_partition}
  \vspace{0.04in}
  \footnotesize
  \setlength{\tabcolsep}{4.2pt}
  \renewcommand{\arraystretch}{1.16}
  \begin{tabular}{@{}>{\raggedright\arraybackslash}p{0.24\textwidth}c>{\raggedright\arraybackslash}p{0.61\textwidth}@{}}
    \toprule
    \textbf{Task Family} & \textbf{Tasks (Eps)} & \textbf{Task List} \\
    \midrule
    Precision Placement & $13$ ($650$) & \texttt{adjust\_bottle}, \texttt{hanging\_mug}, \texttt{move\_pillbottle\_pad}, \texttt{move\_stapler\_pad}, \texttt{place\_empty\_cup}, \texttt{place\_mouse\_pad}, \texttt{place\_object\_scale}, \texttt{place\_object\_stand}, \texttt{place\_phone\_stand}, \texttt{place\_shoe}, \texttt{rotate\_qrcode}, \texttt{scan\_object}, \texttt{stamp\_seal} \\
    Bimanual Coordination & $9$ ($450$) & \texttt{grab\_roller}, \texttt{handover\_block}, \texttt{handover\_mic}, \texttt{lift\_pot}, \texttt{pick\_diverse\_bottles}, \texttt{pick\_dual\_bottles}, \texttt{place\_dual\_shoes}, \texttt{shake\_bottle}, \texttt{shake\_bottle\_horizontally} \\
    Cluttered Receptacles & $11$ ($550$) & \texttt{dump\_bin\_bigbin}, \texttt{move\_can\_pot}, \texttt{move\_playingcard\_away}, \texttt{place\_bread\_basket}, \texttt{place\_bread\_skillet}, \texttt{place\_burger\_fries}, \texttt{place\_can\_basket}, \texttt{place\_cans\_plasticbox}, \texttt{place\_container\_plate}, \texttt{place\_object\_basket}, \texttt{put\_bottles\_dustbin} \\
    Sorting \& Stacking & $8$ ($400$) & \texttt{blocks\_ranking\_rgb}, \texttt{blocks\_ranking\_size}, \texttt{place\_a2b\_left}, \texttt{place\_a2b\_right}, \texttt{stack\_blocks\_three}, \texttt{stack\_blocks\_two}, \texttt{stack\_bowls\_three}, \texttt{stack\_bowls\_two} \\
    Articulated Mechanisms & $9$ ($450$) & \texttt{beat\_block\_hammer}, \texttt{click\_alarmclock}, \texttt{click\_bell}, \texttt{open\_laptop}, \texttt{open\_microwave}, \texttt{place\_fan}, \texttt{press\_stapler}, \texttt{put\_object\_cabinet}, \texttt{turn\_switch} \\
    \bottomrule
  \end{tabular}
\end{table}

\begin{table}[ht]
  \centering
  \caption{\textbf{Training, Evaluation, and Compute Summary Across All 31 Policy Variants ($77{,}500$ Episodes).}}
  \label{tab:repro_manifest}
  \vspace{0.04in}
  \footnotesize
  \setlength{\tabcolsep}{4.5pt}
  \renewcommand{\arraystretch}{1.13}
  \begin{tabular}{@{}>{\raggedright\arraybackslash}p{0.27\textwidth}>{\raggedright\arraybackslash}p{0.68\textwidth}@{}}
    \toprule
    \textbf{Setting} & \textbf{Value} \\
    \midrule
    Simulator \& Benchmark Commit & RoboTwin 2.0 (\texttt{Aloha-AgileX}, 50 tasks), commit \texttt{9e9026ab}, SAPIEN deterministic physics \\
    Source Training Data & $50\times 50 = 2{,}500$ \texttt{demo\_clean} trajectories ($556{,}898$ frames; no target-domain demonstrations) \\
    Action Normalization & Step-wise $(\mu_k,\sigma_k) \in \R^{50\times 20}$ fitted on \texttt{demo\_clean} trajectories \\
    $\Sthree$ 3D Object Assets & $2{,}400$ training + $100$ held-out 3D object assets segmented from $t=0$ frames of \texttt{demo\_clean} \\
    Deployed Checkpoint Format & BF16 SafeTensors ($4.53\mathrm{B}$ params, auxiliary 3D heads omitted) + $6{,}146$-float FP64 ridge weights \\
    Disjoint Seed Splits & Main ($N=2{,}500$): $[100{,}000, 500{,}099] \cup [600{,}001, 600{,}064]$; Fork: $[10^6, 1{,}048{,}007]$; Controller val.: $[3\times 10^6, 3{,}098{,}002]$; Clean: $\ge 5\times 10^6$ \\
    Shared Runtime Settings & $26$ evaluation configuration parameters held identical across all $31$ variants \\
    Rollout Video Archive & Recorded videos for all $77{,}500$ episodes + $1080\mathrm{p}$ $30\,\mathrm{FPS}$ synchronized multi-camera captures \\
    Training \& Eval Compute & Training on $32\times$ Hygon DCU (64GB HBM2) accelerators ($\sim 11\,\mathrm{h}$ base 10-Ep, $\sim 2.6\,\mathrm{h}$ per $5{,}120$-step MCTD/CCCA stage; single-DCU BF16 query latency $498.2\,\mathrm{ms}$); closed-loop evaluation on $8\times$ NVIDIA A800-80GB GPUs ($4$ parallel simulator instances per GPU, $\sim 5.4\,\mathrm{h}$ per $2{,}500$-episode variant; $\sim 1{,}340$ A800 GPU-hours total) \\
    \bottomrule
  \end{tabular}
\end{table}

\end{document}